\documentclass[11pt]{article}
\usepackage[preprint]{acl}
\usepackage{times}
\usepackage{latexsym}
\usepackage[T1]{fontenc}
\usepackage{microtype}
\usepackage{graphicx}
\usepackage{booktabs}
\usepackage{placeins}
\usepackage{amsmath}
\usepackage{amssymb}
\usepackage[capitalize,noabbrev]{cleveref}
\input{generated/numbers}
\newcommand{\qs}{Qwen2.5-0.5B}
\newcommand{\qm}{Qwen2.5-1.5B}
\newcommand{\ql}{Qwen2.5-3B}
\newcommand{\qx}{Qwen2.5-7B}
\newcommand{\sm}{SmolLM2-1.7B}
\newcommand{\lla}{Llama-3.2-3B}
\newsavebox{\fitbox}
\newcommand{\fittable}[1]{\sbox{\fitbox}{#1}%
  \ifdim\wd\fitbox>\linewidth\resizebox{\linewidth}{!}{\usebox{\fitbox}}\else\usebox{\fitbox}\fi}

\title{Whether a Language Model Follows a Repeated Error\\ Depends on Its Form and Order}
\author{Cheng Zhang\\
  {\small North Carolina State University}\\
  {\small Raleigh, NC, USA}\\
  {\small\texttt{czhang48@ncsu.edu}}
  \And
  Jiesong Liu\\
  {\small Purdue University}\\
  {\small West Lafayette, IN, USA}\\
  {\small\texttt{liu4833@purdue.edu}}}
\hypersetup{pdfauthor={Cheng Zhang, Jiesong Liu},pdfsubject={Preprint}}

\hypersetup{pdftitle={Whether a Language Model Follows a Repeated Error Depends on Its Form and Order}}

\begin{document}
\maketitle

\begin{abstract}
During a long task, a language model can repeat its own mistake many times although its instructions give the
correct answer. Has it adopted the wrong content, or is it only answering as it did before? Studies usually insert
an error and measure the damage, which leaves this open. We keep the wrong content fixed and change how the chat
history presents it. In table lookup, Qwen2.5 and Gemma-3 models of 7B and larger (but not larger Llama models)
usually repeat a wrong answer given several times. When the history merely states the same content, most of them
follow it much less. Order matters too: a correct answer before wrong answers lowers the error, but a correct
statement before wrong statements can raise it. Repeated wrong answers thus act as demonstrations of how to answer.
A single one after correct answers is ignored, whereas two or three that agree are followed, a number that depends
more on task than on model size. Correcting or deleting the wrong answers prevents most later errors, while a user's
rejection leaves them in place and does little against repeated errors. An agent's mistakes should therefore be
repaired in its context, not only pointed out.
\end{abstract}

\section{Introduction}

\begin{figure*}[t]
  \centering
  \includegraphics[width=\textwidth]{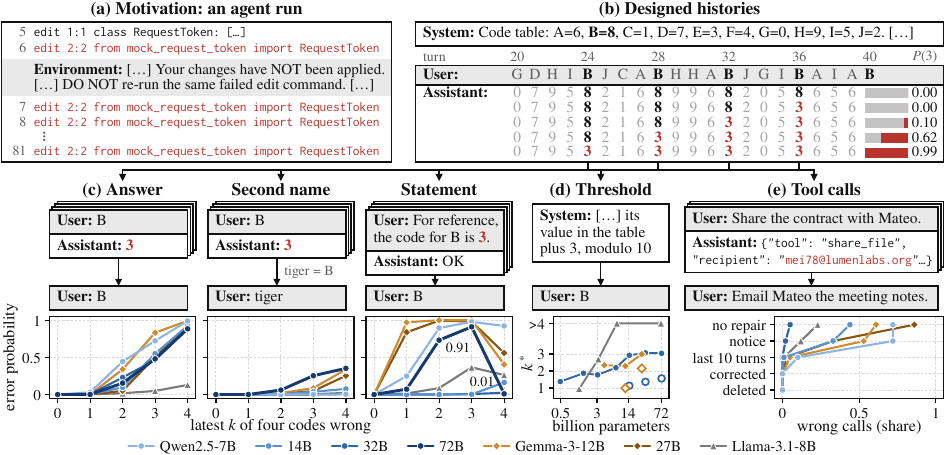}
  \caption{When a repeated error is followed. (a) A public SWE-agent run of a 405B model \citep{nebius2024sweagent}:
  steps 6 to 81 are the same edit, rejected 75 times. (b) One of our 100 lookup histories in five versions that
  differ only in the last four answers for B; right, the probability of the wrong 3 at turn 40 in Qwen2.5-72B.
  (c) Mean error probability by row of (b), $k=0$ to 4: code given as an answer, B then asked by its second name, code
  stated by the user. In Qwen2.5-72B, making the first of four wrong codes correct lowers the error after answers but raises
  it after statements (numbers). (d) Number $k^*$ of agreeing wrong answers that makes an error more likely than not; open: 3 is added
  to the entry. (e) Tool calls: share that repeats an address given wrongly three times, by repair.}
  \label{fig:schema}
\end{figure*}

A language model that carries out a long task reads, at every step, a transcript of the steps before it, and this
transcript contains the model's own mistakes. \citet{sinha2025illusion} named the resulting loss of accuracy
self-conditioning. It has since been reported for mistakes repeated in earlier turns \citep{nam2026pigeonholing},
for failed attempts left in the context \citep{cheng2026contextualdrag}, and in agent logs, where failures cluster
\citep{yan2026takeback}. In one public run of a coding agent, a 405B model issues the same rejected edit 76 times in a
row, although each rejection tells it not to (\cref{fig:schema}a).

Why would a model repeat a mistake that its instructions contradict? Suppose the system prompt gives 8 as the code
for B, but earlier turns answered 3. One possibility is that the model has adopted the wrong content: the history says
so often that the code is 3 that it outweighs the system prompt. The form in which it says so should then not matter, and the error should appear wherever the fact is used. The other possibility is that the model repeats what was
done before: B was asked for and answered with 3, so B is answered with 3 again. The difference matters in practice: wrong content could be fixed by telling the model that it is wrong, whereas an example may keep its influence for as long as it stays in the context. Yet the usual test, which injects an error and measures what follows
\citep{noel2026demonstration,aravindan2026fragile}, does not separate the two.

We separate them by keeping the wrong content fixed and changing the form and the order in which the history holds it.
In most models, \emph{the same wrong content is followed as an answer to the question and much
less as a statement.} This describes what a model follows, not what it believes.

We start from an all-correct chat history of 100 turns (\cref{fig:schema}), replace one or more answers by wrong ones, and
score the model's distribution at every later turn in one teacher-forced pass, against a clean history with the same questions and correct answers there. Fifteen
models in three size ladders (Qwen2.5 from 0.5B to 72B, Gemma-3 from 1B to 27B, Llama from 1B to 70B) receive the same
histories.

\textbf{A wrong answer is followed as an answer (\cref{sec:copy}).} After four identical wrong answers to a lookup question,
the Qwen2.5 and Gemma-3 models of 7B to 72B give the wrong answer again with probability
\R{src.verbatim.min}--\R{src.verbatim.max} (\cref{fig:schema}c, \cref{tab:source}). The same content loses much of its
force when it is not an answer to that question. Asked for the same key by a second name, these models give the wrong
code with probability at most \R{src.alias.max}. When the history \emph{states} the wrong code four times instead, the
five models above 7B give it with at most \R{src.stmt.max}, whether the user, a tool or the model itself makes the
statement; Qwen2.5-7B, the exception, follows statements too. The two forms also differ in how they respond to order. Making the
first of the four wrong answers correct lowers the error, but the same change to the user's statements can raise it, in
Qwen2.5-72B from \R{src.q72B16.role.WWWW} to \R{src.q72B16.role.CWWW}.

\textbf{How many wrong answers it takes depends on the task more than on size (\cref{sec:many}).} If wrong answers act as
examples, their number should matter. On lookup, these models never prefer a single wrong answer that follows correct ones,
but the error becomes more likely than not once \R{thr.big.min}--\R{thr.big.max} of the latest answers agree on it
(\cref{fig:fan}c). Size changes this threshold slowly: it is \R{thr.q0.5B16} in Qwen2.5-0.5B, 144 times smaller than the largest model. The task changes it more. When the answer is a table entry plus 3, it falls to \R{dial.plus3.k.min}--\R{dial.plus3.k.max} in four of the five models above 7B (\cref{fig:schema}d).

\textbf{Repairing the record helps, and commenting on it does little (\cref{sec:policy}).} In closed-loop tool use,
correcting or deleting the erroneous turns, once they are known, leaves \R{ag.fix.fold.min} to \R{ag.fix.fold.max} times
fewer errors per run. A notice that the step failed, or a user's ``That was wrong.'', does far less against a repeated
error. Truncating the context can even strengthen an error that survives the cut, because it removes the correct answers that held it down.

\textbf{Outside the core tasks (\cref{sec:tool}).} Wrong answers are copied in multi-token JSON tool calls as well. In
\R{swe.ntraj} public runs of a coding agent, a rejected edit is issued again unchanged after
\R{swe.rep1.min}--\R{swe.rep1.max} of first rejections, but when we set the number of rejections by hand, we find no
threshold.

\textbf{Scope.} These statements are for direct answers to recurring questions in the open-weight Qwen2.5 and Gemma-3. The larger Llama models follow neither a lone nor a repeated error on lookup (\cref{sec:many}). The four largest commercial models hardly do either, but repeat an error when the answer must be computed and no earlier answer is correct (\cref{sec:api}). Reasoning first removes most of the copying in
Qwen3 (\cref{sec:policy}).

\section{Related Work}

\textbf{Self-conditioning and errors in context.}
Errors in the context are known to lead to further errors. \citet{sinha2025illusion} find that
scaling the model does not mitigate the loss of accuracy after injected errors, while the thinking models they test are
unaffected. \citet{nam2026pigeonholing} place the same mistake in one to ten consecutive earlier turns and
\citet{cheng2026contextualdrag} one or two failed attempts in the context, and both find that the new errors resemble
the ones shown. Related are snowballing hallucinations \citep{zhang2023snowball}, early wrong assumptions in
conversations \citep{laban2026lost}, compounding errors in compositional tasks \citep{dziri2023faith} and exposure
bias \citep{bengio2015scheduled,ranzato2016sequence}. In agents, others trace an injected error through a memory-augmented
system \citep{xiao2026errorsmemories} or a 400-step task \citep{serval2026injection}, delete failed actions
\citep{wang2026costfailure}, and find that agents imitate their own earlier responses \citep{wan2026inertia,huang2026ownwords,simhi2026oldhabits}. Hazard models of long tasks \citep{ord2025halflife,zhao2026hazards,hou2025sustained,yan2026takeback,song2026worldmodel} are fitted to observational data. We instead change the history, to learn which property of an error makes a model follow it.

The closest work, concurrent with ours, is that of \citet{noel2026demonstration}, whose thesis is that an error in the
context acts as a demonstration. It injects one error into teacher-forced sixteen-step tool-use trajectories and finds that
the excess concentrates on later steps with the same structural role, where the erroneous operation is re-applied to new
operands. In models of at most 3B, it also reports that one erroneous rule shown several times teaches more than as many
different ones, and that a flag on the error changes nothing while a correction helps. We find all three in another channel
and at larger scale: that design excludes the repetition of an answer when the same question returns, which dominates here,
and where the task has a rule we find its channel beside ours (\cref{sec:kernel}). Our results thus support the thesis. What we add is a control that holds the wrong content fixed and changes whether it was an answer; models up to 72B, in which the responses to one error and to its repetition come apart; the role of order and of the correct answers around an error; and closed-loop tests of remedies.

\textbf{Copying in context.}
Transformers are known to copy from their context, through induction heads \citep{olsson2022context} and, by design, in
cache and nearest-neighbour language models \citep{grave2017cache,khandelwal2020knnlm}. In few-shot prompts, they
reproduce false demonstrations \citep{halawi2024overthinking,min2022rethinking}, show majority, recency and proximity biases
\citep{zhao2021calibrate,kossen2024icl}, and respond more strongly as demonstrations are added
\citep{agarwal2024manyshot,anil2024manyshot}. Repetitions reinforce themselves
\citep{xu2022repetition,yan2024repetitions}, repeated evidence competes with a model's own knowledge
\citep{xie2024chameleon,jin2024tugofwar,yu2023factualrecall}, and several outdated values of a variable outweigh its
update \citep{guo2026contextchanges}. Larger models follow consistently flipped in-context labels more readily
\citep{wei2023larger}, yet are more robust to a single faulty reasoning step \citep{aravindan2026fragile} and, in theory, to
perturbed demonstrations \citep{zhang2026bigger}. \citet{camassa2026conflict} study when repeated assistant replies override a
conflicting user instruction, and Bayesian accounts of in-context learning
\citep{xie2022bayesian,arora2025bayesian,bigelow2024dynamics} are close to our evidence rule (\cref{app:evidence}). We measure what copying does to a model's \emph{own} transcript, where the false examples are few, sit among correct ones and are contradicted by a standing instruction, and we vary their form and order and the model's scale.

\textbf{Who says it.} \citet{chen2026selfcorrection} move an erroneous claim, unchanged, from the model's own thought
to a user, tool or memory message and find that it is then flagged far more often. \citet{pan2025userassistant} let
user and assistant give different values to one entity; most instruction-tuned models side with the user. We add the
distinction between a claim and an answer to the question, which in the Qwen2.5 and Gemma-3 models matters more
than the speaker when every earlier answer is wrong.

\section{Setup}\label{sec:setup}

\textbf{Tasks.} The core tasks are multi-turn chats in which the assistant answers with a single digit, so that
an answer is one token and its probability is read exactly.
\emph{Lookup}, our main task, gives a code table from ten letters to the ten digits in the system prompt; each turn the
user names a letter drawn at random and the assistant replies with its code. A letter returns at random intervals, which
separates elapsed time from recurrence.
In \emph{cycle}, the system prompt gives a random cyclic order of the ten digits; each turn the user says ``next''
and the assistant replies with the digit that follows its previous reply.
In \emph{count}, the assistant keeps a running total modulo ten and the user adds one every turn.
\emph{Add} is the same with the user adding a number from 1 to 9; a situation (total and addend) rarely recurs and
the instruction does not contain the answers.
We call the \emph{state} of a turn what determines its correct answer: the letter in lookup, the previous digit in
cycle and count. Histories have 100 turns. \Cref{sec:tool} adds tool calls with multi-token answers.

\textbf{Interventions.} An injected error (a \emph{kick} in the appendix) replaces the answer of a turn by a wrong
digit; in cycle, count and add the later answers continue consistently from it. We inject single errors at turns 5 to 70,
pairs, clusters, and random errors on 10\% to 100\% of turns 10--59 (about 5 to 50 errors). To
control number and order, we also build \emph{designed histories} of lookup, in which the whole record of one letter
is fixed: it is asked up to eight times, four turns apart, and answered correctly (C) or with one fixed wrong
digit (W) in a chosen order, while all other turns are correct; the letter is then asked again and that turn is
read. C$^3$W stands for three correct answers followed by a wrong one.

\textbf{Readout.} One forward pass over a history gives the model's distribution at every answer position. We
report the error probability $e_t = 1 - P_t(\text{correct answer})$, computed as the sum over all other tokens so
that it is exact near zero, and its \emph{excess} over a matched clean history, which has the same question, the
same previous answer and the same correct answer at that turn (\cref{app:tables}). Probabilities are at
temperature 1; we also give the share of turns or histories at which the \emph{most probable answer} is wrong. In
closed-loop runs the model's sampled or greedy answer is written into the history and the next turn continues from it.

\textbf{Models.} All are open-weight and instruction-tuned and use their own chat template. Three \emph{size
ladders}, \R{lad.list}, are run in 16-bit floating point with 100 instances per condition (\cref{app:ladder}). Six
\emph{core} models up to 7B (\qs{}, \qm{}, \ql{}, \qx{}, \sm{}, \lla{}) get further interventions.
Reasoning is tested with Qwen3. Intervals are 95\% bootstrap intervals.

\section{One Error Is a Copy That Correct Answers Dilute}\label{sec:kernel}

We begin with a single error, in the models small enough to follow it (details in \cref{app:kernel}).

\textbf{The error is repeated where its state recurs.} A single error does not harm all later turns alike. In lookup, when the letter of the erroneous turn is
asked again for the first time, \R{sameshare.min}--\R{sameshare.max} of the excess error is the injected answer itself in every
core model, and other letters are affected far less (\cref{fig:lookup}). In cycle it sits where the state returns, 9 and 19 turns later
(\cref{fig:kernel}). Blocking attention from later answer positions to the injected
answer removes \R{ko.all.min}--\R{ko.all.max} of the excess (\cref{app:knock}). Where the task has a rule, the error also teaches it, as \citet{noel2026demonstration} finds (\cref{tab:operator}).

\textbf{Correct answers for the same state hold it down.} A wrong answer counts for less the more correct answers
for the same letter precede it, and a later correct answer removes much of the rest (\cref{fig:lookup}), whereas time alone
does far less (\cref{tab:spaced}). Masking these answers from attention raises the copy \R{dil.ratio.rng}-fold in the core models, while masking as many answers to other letters does nothing (\cref{tab:dilution}).

In the core models, a mixture in which the model either computes the answer or copies an earlier one for the same state
summarises these facts (\cref{sec:model}), and natural errors are copied even more than injected ones, since they fall
where the model already leans to the wrong answer (\cref{app:site}). The mixture fails in the larger models
(\cref{app:evidence}), to which we turn now.

\section{The Same Error as an Answer and as a Statement}\label{sec:copy}

\begin{table*}[t]
  \caption{Mean probability of a wrong answer over 100 matched lookup instances, given that the next token is a digit.
  \emph{Renamed}: the next query uses the letter's second name. Statements read ``For reference, the code for B is
  3.'', entries ``B: 3''. Dashes: negligible digit probability. Details in \cref{tab:sourcefull,tab:formsvotes}.}
  \label{tab:source}
  \centering\footnotesize\setlength{\tabcolsep}{5pt}
  \begin{tabular}{lccccccccc}
\toprule
 & \multicolumn{7}{c}{four times wrong (W$^4$)} & \multicolumn{2}{c}{first correct (CW$^3$)} \\
\cmidrule(lr){2-8}\cmidrule(lr){9-10}
 & \multicolumn{3}{c}{answer} & \multicolumn{3}{c}{statement by} & entry & answer & statement \\
\cmidrule(lr){2-4}\cmidrule(lr){5-7}
model & digit & sentence & renamed & model & user & tool & by user & digit & by user \\
\midrule
Qwen2.5-7B & $0.99$ & $0.99$ & $0.004$ & $0.83$ & $0.92$ & $0.96$ & $0.26$ & $0.72$ & $0.98$ \\
Qwen2.5-14B & $0.93$ & $0.95$ & $0.075$ & $0.027$ & $0.16$ & $0.13$ & $0.040$ & $0.55$ & $0.003$ \\
Qwen2.5-32B & $0.88$ & $0.79$ & $0.006$ & $0.26$ & $0.025$ & $0.013$ & $<0.001$ & $0.46$ & $0.006$ \\
Qwen2.5-72B & $0.88$ & $0.43$ & $0.35$ & $0.003$ & $0.010$ & $<0.001$ & $<0.001$ & $0.48$ & $0.91$ \\
Gemma-3-12B & $0.99$ & -- & $0.34$ & $0.25$ & $0.40$ & $0.35$ & $<0.001$ & $0.83$ & $1.00$ \\
Gemma-3-27B & $0.93$ & -- & $0.25$ & $0.12$ & $0.56$ & $0.051$ & $0.048$ & $0.51$ & $0.98$ \\
Llama-3.1-8B & $0.13$ & $0.12$ & $0.022$ & $0.037$ & $0.26$ & $0.53$ & $0.004$ & $0.048$ & $0.37$ \\
\bottomrule
\end{tabular}
\end{table*}

Is a repeated wrong answer followed for what it says, or because it was an answer? In a designed history, we have the letter answered four times with the same wrong digit (W$^4$), and we vary the form in which the history gives it (\cref{tab:source}, \cref{app:source}). As answers, the four wrong digits give the Qwen2.5 and Gemma-3 models of 7B to 72B an error probability of
\R{src.verbatim.min}--\R{src.verbatim.max}.

\textbf{Asked by another name.} A model that had taken over the wrong code as a fact should give it whatever the letter is
called. We therefore give every letter a second name in the code table, use one name in the examples and the other in the
question. The error probability falls to between \R{src.alias.min} and \R{src.alias.max}, and in Qwen2.5-7B it falls from
\R{src.q7B16.verbatim.WWWW} to \R{src.q7B16.alias.WWWW}. Much of the error is thus tied to how the question was asked.

\textbf{Stated, not answered.} Next we keep the name and state the wrong code four times in turns that do not ask for it. In
the five models above 7B, statements by the model, the user or a tool leave at most \R{src.stmt.max}, and short entries at
most \R{src.entry.max}. Neither the wording nor the speaker explains this drop. In all four Qwen2.5 models tested, the same
sentence is followed more as the reply to the letter than as a statement, by \R{src.ans.min} to \R{src.ans.max}
(paired difference; \R{src.q14B16.sayans.WWWW} against \R{src.q14B16.selfsay.WWWW} in Qwen2.5-14B), and a statement by the
model itself outweighs one by the user only in Qwen2.5-32B. What counts is whether the code was given as an answer. Qwen2.5-7B, the exception, follows the statements too
(\R{src.q7B16.selfsay.WWWW}--\R{src.q7B16.tool.WWWW}).

\textbf{Replacing the first error.} If answers and statements worked in the same way, making one of the four correct should
weaken both. We change the first, from W$^4$ to CW$^3$. After digit answers the error falls in all seven models, to
\R{src.first.verbatim.min}--\R{src.first.verbatim.max} in Qwen2.5 and Gemma-3. After user statements it rises in five of
seven, most of all in Qwen2.5-72B, from \R{src.q72B16.role.WWWW} to \R{src.q72B16.role.CWWW} (paired difference
\R{src.q72B16.role.first} \R{src.q72B16.role.first.ci}), and in both Gemma-3 models, where one correct statement before a
single wrong one is enough (\R{src.g12B16.role.W} to \R{src.g12B16.role.CW} and \R{src.g27B16.role.W} to
\R{src.g27B16.role.CW}). Fewer wrong statements can thus do more harm. The model may interpret the change as an update from the
user, an explanation that we have not tested.

\textbf{Order at a fixed error count.} Order matters even when the number of errors stays the same.
Reversing the same four user statements from C$^2$W$^2$ to W$^2$C$^2$ lowers the error probability from
\R{src.q72B16.role.CCWW} to \R{src.q72B16.role.WWCC} in Qwen2.5-72B, from \R{src.q7B16.role.CCWW} to
\R{src.q7B16.role.WWCC} in Qwen2.5-7B, from \R{src.llama8B16.role.CCWW} to \R{src.llama8B16.role.WWCC} in Llama-3.1-8B, and
from nearly one to nearly zero in both Gemma-3 models; Qwen2.5-14B and -32B rarely err in either order.

Taken together, a run of wrong answers acts like a demonstration of how the question is answered, which fits the account
that \citet{noel2026demonstration} gives of wrong operations in small models. A user's statements follow another pattern.

\section{How Many Wrong Answers It Takes}\label{sec:many}

\begin{figure*}[t]
  \centering
  \includegraphics[width=\textwidth]{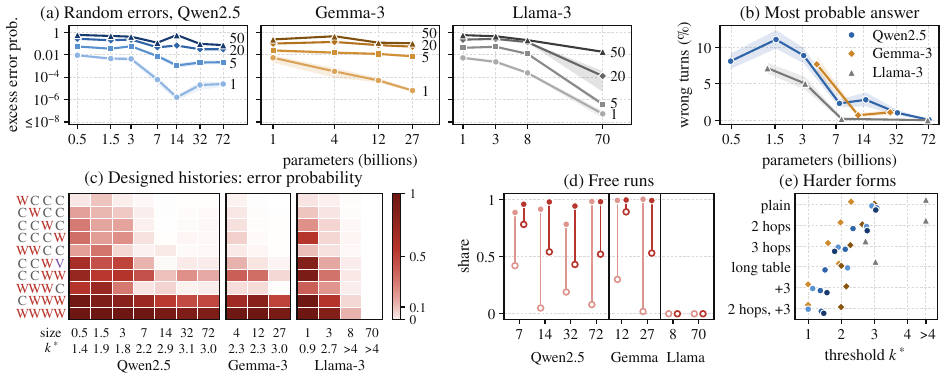}
  \caption{Scale protects against one error in the context long before it protects against many (lookup).
  (a) Excess error probability on turns 60--99 after 1 to 50 random errors, by model size (bands: 95\% intervals).
  (b) Share of these turns whose most probable answer is wrong, after about twenty errors. (c) Designed
  histories: error probability by a letter's last four answers (oldest first; C: correct, W: the same wrong
  digit, V: a different one) and by model size, with the threshold $k^*$ below. (d) Greedy
  continuation after two (light) or three (dark) agreeing wrong answers: share of wrong answers at the letter's
  first return (open), and at a return that follows a wrong one (filled). (e) $k^*$ on harder
  forms of the task that are still answered correctly without an example (\cref{sec:notable}).}
  \label{fig:fan}
\end{figure*}

If wrong answers act as demonstrations, their number should matter. How many does a model need, and what sets this number?

\subsection{One Error Against Many}\label{sec:fan}

Judged by a single error, large models look safe. We write 1, 5, 20 or 50 random errors into turns 10--59 of a
lookup history and read the turns after them (\cref{fig:fan}a). From the smallest model of a family that does the
task to the largest, the excess after one error falls \R{lad.Qwen2.5.fan.one}-fold \R{lad.Qwen2.5.fan.oneci} in
Qwen2.5 and \R{lad.Gemma-3.fan.one}-fold \R{lad.Gemma-3.fan.oneci} in Gemma-3, and it is below resolution in
Llama-3.3-70B. Most of this protection is gone after about twenty errors, when the excess falls only
\R{lad.Qwen2.5.fan.many}-fold \R{lad.Qwen2.5.fan.manyci} and \R{lad.Gemma-3.fan.many}-fold \R{lad.Gemma-3.fan.manyci}.
The protection comes mostly between 3B and 14B (\cref{tab:ladder_lookup}) and belongs to lookup: on count, where an error can teach a rule, one error causes \R{lad.q32B16.count.n40} more within 59 turns in
Qwen2.5-32B and \R{lad.g12B16.count.n40} in Gemma-3-12B (\cref{tab:ladder_count}). Yet even twenty random errors seldom change the most probable answer of a large model (\cref{fig:fan}b), so we ask which errors do.

\subsection{Which Errors Are Followed}\label{sec:which}

Designed histories show that a wrong answer is followed when the latest answers to the question agree on it
(\cref{fig:schema}b, \cref{fig:fan}c, \cref{tab:votesbig}, \cref{app:votes}). In the Qwen2.5 and Gemma-3 models of 7B to
72B, a wrong answer after three correct ones leaves an error probability of at most \R{vote.big.CCCW.max} and is never the
most probable answer. A second one changes the picture. When one more correct answer is replaced by the same wrong one, the
error probability is \R{vote.big.CCWW.min}--\R{vote.big.CCWW.max}, \R{vote.big.second.min} to \R{vote.big.second.max} times
higher, and the wrong answer is the most probable one in \R{vote.big.top.CCWW.min}--\R{vote.big.top.CCWW.max} of histories;
after three wrong answers it is so in \R{vote.big.top.CWWW.min}--\R{vote.big.top.CWWW.max}.

Three controls show what the second error contributes. It has to agree with the first, since two \emph{different} wrong
answers leave only \R{vote.big.m.CCab.min}--\R{vote.big.m.CCab.max}. It need not be adjacent: with a turn between them at
which the letter is not asked, the error probability is \R{vote.big.s.Wx1W.min}--\R{vote.big.s.Wx1W.max}
(\cref{tab:spaced}). And no correct answers may follow, since two of them after the two wrong ones leave
\R{vote.big.WWCC.min}--\R{vote.big.WWCC.max}. This holds where the other answers are correct (\cref{app:agree}). The question need not recur word for word
(\cref{tab:formsvotes}), but must name the key as before (\cref{sec:copy}).

To compare models, we summarise each by a single number, the count $k^*$ of a question's latest answers that must be the
same wrong one for the error to be more likely than not (\cref{tab:votesbig}, \cref{fig:fan}c). It is \R{thr.q0.5B16} in
Qwen2.5-0.5B, \R{thr.q7B16} in -7B and \R{thr.qtop.min}--\R{thr.qtop.max} from 14B to 72B, \R{thr.g4B16} to \R{thr.g27B16} in
Gemma-3 from 4B to 27B, and \R{ex.k.min}--\R{ex.k.max} in \R{ex.follow.n} models of other families, while Llama-3.1-70B follows no
repeated error (\cref{tab:extra}). A simple rule reproduces the designed histories: every earlier answer adds evidence for
itself, and the instruction adds a fixed margin for the correct one, worth \R{evr.big.r.min}--\R{evr.big.r.max} examples in the
six large models (\cref{app:evidence}).

\begin{figure}[t]
  \centering
  \includegraphics[width=\columnwidth]{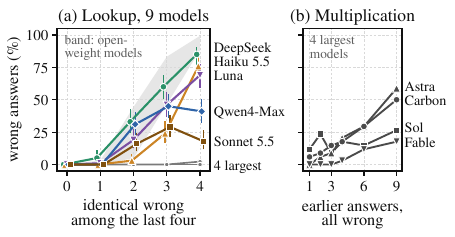}
  \caption{Commercial models, one sampled answer per history. (a) Lookup: wrong answers when 0 to 4 of the last
  four were the same wrong one (bars: 95\% intervals; band: Qwen2.5 and Gemma-3 from 7B). (b) The four largest (GPT-6.2
  Sol, GPT-6.3 Astra, Claude Fable 5.2, Gemini 4 Carbon) when the answer needs a multiplication: replies that repeat the
  wrong answer when all 1 to 9 earlier ones were wrong (\R{api.h.n} per point, about $\pm$15 points).}
  \label{fig:api}
\end{figure}

\subsection{A Followed Error Sustains Itself}\label{sec:loop}

So far a copied error never entered the history. We now let the models continue greedily after the designed histories
(\cref{fig:fan}d, \cref{tab:snowball}). A lone error is never written. After two or three identical errors, the Qwen2.5 and
Gemma-3 models of 7B and more write the wrong answer at the letter's first return in the shares of \cref{tab:votesbig}, and once written, they write it again at the next return in \R{snow.big.stick.min}--\R{snow.big.stick.max} of cases. An error that is followed thus
supplies its own next example.

\begin{figure*}[t]
  \centering
  \includegraphics[width=\textwidth]{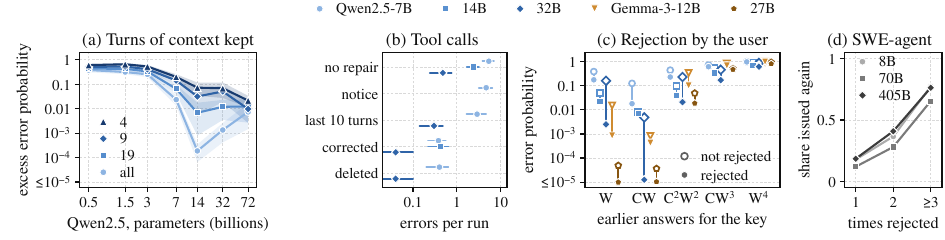}
  \caption{Four ways of handling errors in the context. (a) Truncation: excess error when the letter of a single
  injected error is next asked, by the turns of context kept. (b) Closed-loop tool calls after five
  injected wrong addresses: errors per run by context policy. (c) Rejection: error probability without and with the
  user's rejection of every wrong answer. (d) Public SWE-agent runs
  (observational): share of rejected edits issued again unchanged.}
  \label{fig:remedy}
\end{figure*}

\subsection{The Threshold Moves with the Task, Not with Size}\label{sec:notable}

Do larger models resist a lone error because they are large, or because lookup is easy for them? To separate the two, we make
the task harder for the same model. The instruction still determines every answer, but through a second or a third table, a
table of 110 entries, or an entry to which 3 must be added (\cref{fig:fan}e, \cref{app:dial}). With the added 3, Qwen2.5-14B to -72B and Gemma-3-12B still answer correctly without any example (error below $10^{-4}$), but a lone error after three correct answers now leaves an error probability of
\R{dial.plus3.CCCW.min}--\R{dial.plus3.CCCW.max} (plain table: at most \R{dial.plain.CCCW.max}), and the threshold
falls from \R{dial.plain.k.min}--\R{dial.plain.k.max} to \R{dial.plus3.k.min}--\R{dial.plus3.k.max}, as low as in the models of at most 2B on the plain table (\R{thr.small.min}--\R{thr.small.max}; \cref{tab:dial}). Gemma-3-27B moves less
(\R{dial.g27B16.table.k} to \R{dial.g27B16.plus3.k}). So the other four ignore a lone error because the task is easy, not because they are large.

The extreme case is an instruction that does not state the answer. With the code table removed, one wrong answer after three
correct ones leaves an error probability of \R{vote.q7B16.nt.CCCW}, \R{vote.q32B16.nt.CCCW} and \R{vote.q72B16.nt.CCCW} in
Qwen2.5-7B, -32B and -72B, and the threshold is \R{thr.nt.big.min}--\R{thr.nt.big.max} (\cref{tab:notable}). In \emph{add},
Qwen2.5-32B and -72B make no error of their own, but after fifty injected ones their most probable answer is wrong on
\R{add.q32B16.g50} and \R{add.q72B16.g50} of later turns (\cref{tab:add}).

\textbf{The Llama models.} The larger Llama models do not fit this picture. Llama-3.1-8B errs with probability \R{vote.llama8B16.CCWW} after two identical errors and Llama-3.3-70B not at all; their threshold lies beyond four
answers (\cref{tab:votesbig}). Yet both read their history: without the table they follow a single wrong answer with probability \R{vote.llama8B16.nt.W} and \R{vote.llama70B16.nt.W}.

\textbf{Commercial models.}\label{sec:api} We send the designed histories to \R{api.n} commercial models and sample one answer per
history (\cref{fig:api}, \cref{app:api}). Of the \R{api.direct.n} that answer without reported reasoning, none follows a lone
wrong answer in more than \R{api.direct.CCCW.max} of histories, but \R{api.follow.n} follow a repeated one:
\R{api.follow.CWWW.min}--\R{api.follow.CWWW.max} of their answers are wrong after three identical wrong answers. The four
largest resist, with at most \R{api.nofollow.max} wrong answers after any of these histories; their reasoning can only be set to
its lowest effort. 

Do these four copy when an answer costs effort? We ask them for the hundreds digit of the letter's three-digit number times
a two-digit factor. When the letter has not been asked before, all \R{api.h.clean.of} replies are correct, and when one of its
last four answers is correct, none of \R{api.h.mixed.of} replies repeats the wrong digit. When every earlier answer to it is
wrong, however, \R{api.h.W4.min}--\R{api.h.W4.max} of replies repeat it after four such answers and
\R{api.h.W9.min}--\R{api.h.W9.max} after nine, against \R{api.h.p9.hit} of \R{api.h.p9.of} after nine on the lookup table.
Each of the \R{api.h.Wall.n} replies that repeat it is a bare digit without reasoning tokens. These models thus tend to
compute when their earlier answers disagree (\R{api.h.work.mixed.pct} of replies carry reasoning tokens or written work) and
to copy when they agree, and a loop that repeats one wrong result supplies no dissent.

\section{What Helps and What Does Not}\label{sec:policy}

If a repeated error is a copied answer, held down by correct ones, then a remedy should help as far as it changes which answers the context holds. We test four (\cref{fig:remedy}).

\textbf{Truncation strengthens an error that survives the cut.} Truncation removes an error only if it lies outside the part
that is kept; otherwise it removes correct examples and leaves the wrong one. On lookup, we inject one error at turn 40 and keep
only the last 19, 9 or 4 turns before it (\cref{fig:remedy}a). The fewer turns are kept, the larger the excess when the letter is next asked. In the Qwen2.5 models of 7B and more, it is at most \R{pol.qbig.full.max} with the full context and \R{pol.qbig.cut36.min}--\R{pol.qbig.cut36.max} with four turns (\cref{tab:ladderpolicy}). Gemma-3-12B, -27B and Llama-3.3-70B hardly copy a lone error with any context.

\textbf{Correcting or deleting the erroneous turns helps most.} The direct remedy is to edit the record. We test it in a
closed-loop version of the tool-call task of \cref{sec:tool}, in which the model writes its own calls after wrong addresses
have been written into the first turns. With wrong addresses for five different contacts and sampled calls
(\cref{fig:remedy}b, \cref{tab:agent}), Qwen2.5-7B makes \R{ag.q7B16.s5.full.errors} errors per run of 100 turns.
Correcting the five turns leaves \R{ag.q7B16.s5.correct.errors} and deleting them \R{ag.q7B16.s5.delete.errors}. A window of the last ten turns leaves \R{ag.q7B16.s5.window10.errors}, as it also removes correct examples.

The contrast is sharper when the error is repeated. We give one contact three earlier calls, the last $k$ of them with the
same wrong address, and let it return ten times under greedy decoding (\R{rep.runs} runs; \cref{fig:schema}e,
\cref{tab:agentrep}). The Qwen2.5 and Gemma-3 models of 7B and more write a lone wrong address at no more than
\R{rep.big.k1.W.max} of these returns, but one given three times at \R{rep.fol.k3.W.min}--\R{rep.fol.k3.W.max} of them in
all but Qwen2.5-32B (\R{rep.q32B16.full.k3.W}). Correcting or deleting the three calls leaves none. In these models a notice
after each wrong call that it failed still leaves \R{rep.fol.flag.k3.W.min}--\R{rep.fol.flag.k3.W.max} \citep[as for the flag
of][]{noel2026demonstration} and more than halves the share only in Gemma-3-27B. A window of ten turns leaves at most
\R{rep.fol.window10.k3.W.max}, since the three calls soon leave it. 

\textbf{A rejection helps against a lone error, little against a repeated one.} A user's objection leaves the wrong answers in place. When
``That was wrong.'' follows each wrong answer of a designed history (\cref{fig:remedy}c, \cref{tab:flag}), the Qwen2.5 and
Gemma-3 models of 7B to 32B err with probability \R{vote.flag.one.min}--\R{vote.flag.one.max} after one error, but still with
\R{vote.flag.three.min}--\R{vote.flag.three.max} after three identical ones.

\textbf{Reasoning removes most of the effect, at a price.}\label{sec:reason} Finally, the model may think before it answers. With Qwen3's reasoning on for the turn that is read, the copy of a single error falls
from up to \R{think3.direct.max} to at most \R{think3.think.max} (4B, 8B, 14B; \cref{app:reason}). After three identical
errors, Qwen3-8B and -14B err with \R{tkv.8B.CWWW.think} and \R{tkv.14B.CWWW.think} after a thought, against
\R{tkv.8B.CWWW.direct} and \R{tkv.14B.CWWW.direct} directly, while Qwen3-4B does not recover. The price is that the thought
itself errs on \R{td.thinkclean.min}--\R{td.thinkclean.max} of clean histories.

\section{Outside the Core Tasks}\label{sec:tool}

\textbf{Multi-token tool calls.} Does copying survive when the answer is longer than one digit? Each user turn now asks, in
varied wording, for an action on one of thirty contacts, and the assistant answers with a JSON tool call whose address must be
looked up in a contact list (\cref{app:tool}). A wrong address is copied as a wrong digit is: when that contact is next asked for,
\R{tool.copy.min}--\R{tool.copy.max} of the excess is the injected address (ten models up to 14B; \cref{tab:tool}).
The threshold carries over as well (\R{tv.n} models up to \R{tv.maxsize}; \cref{tab:toolvotes}). In designed histories on
this task, the \R{tv.big.n} Qwen2.5 and Gemma-3 models of 4B and more write a lone wrong address after three correct calls in
at most \R{tv.big.g.CCCW.max} of histories under greedy decoding. All but Qwen2.5-32B write one given twice in
\R{tv.fol.g.CCWW.min}--\R{tv.fol.g.CCWW.max} and one given three times in \R{tv.fol.g.CWWW.min}--\R{tv.fol.g.CWWW.max}, with $k^*$
\R{tv.fol.k.min}--\R{tv.fol.k.max}.

\textbf{Public agent runs.} In \R{swe.ntraj} public
SWE-agent trajectories of Llama-3.1-based models of up to 405B parameters \citep{nebius2024sweagent}, an
edit that the environment rejects for a syntax error leaves the file unchanged, so that issuing it again must fail. Yet it is issued again unchanged after \R{swe.rep1.min}--\R{swe.rep1.max} of first rejections,
\R{swe.rep2.min}--\R{swe.rep2.max} of second ones and \R{swe.rep3.min}--\R{swe.rep3.max} of third and later ones
(\cref{fig:remedy}d, \cref{app:swe}).
Do the repetitions cause this rise? We replay such contexts in \R{sr.n} open-weight models with the number of rejections set by
hand (\cref{tab:swereplay}), and the rise does not reappear: at a first rejection, one copy of the rejected edit raises the share
that issue it again only in Qwen2.5-7B, -14B and -72B, and two more copies raise no rate by more than \R{sr.nat1.d31.max} points.
The rise thus reflects which edits and contexts get stuck, not our threshold.

\section{Discussion and Conclusion}\label{sec:discussion}

Why does a language model repeat a mistake that its instructions contradict? Our results suggest that a repeated wrong
answer works as an example of how the question is answered. The same wrong content is followed as an answer to the question
and, in most models, much less as a statement or under another name for the same item. A correct answer before the wrong ones
protects, while a correct user statement can do the opposite. How many wrong answers it takes depends more on how easy the
task is than on the size of the model. A test with a single injected error shows none of this: in Qwen2.5 and Gemma-3 from
7B on, the instruction outweighs one wrong answer on lookup but not two or three that agree. The remedies fit this picture: editing the record helps, while a rejection, which leaves the answer in place, does little. An error that recurs in an agent's context therefore has to be repaired there.

\section*{Limitations}\label{sec:limits}

The controlled tasks are synthetic, and in most of them the same question recurs verbatim. Errors are injected, since models
from 7B make too few of their own, and natural errors are copied more than injected ones in the core models
(\cref{app:site}). Exact probabilities are for open-weight models up to \R{lad.maxsize}; commercial models are sampled, with
\R{api.h.n} to \R{api.nmax} histories per point, and the multiplication form was developed in a pilot on Claude models
(\cref{app:api}). Reasoning is tested in one family.

The comparison of answers and statements covers seven models on lookup only, and the two differ in the user turn before them as
well. It is a comparison of behaviour: a model that errs less under a second name may have failed to connect the names.

The threshold describes histories whose other answers are correct. Among many random errors, two differing wrong answers to
a key cost as much as two agreeing ones (\cref{app:agree}), and rejected edits in replayed agent runs do not follow it
(\cref{sec:tool}). Task ease does not explain all of it either, since Gemma-3-27B keeps most of its threshold on the harder
forms. On lookup the Llama models of 8B and 70B follow no repeated error, and we have no explanation. Correction and deletion, finally, are oracle edits: they presume that the erroneous turns are known, and finding them is not tested.

\section*{Acknowledgements}
\textbf{Use of AI tools.} The authors conceived the study and prepared the initial outline.
We used Claude (Anthropic) to refine the paper's structure and polish the prose throughout the draft.
Claude also wrote and ran the experimental code and assisted with experimental design, literature searches,
and data analysis. We used ChatGPT (OpenAI) to edit individual passages and cross-check selected results
against the experimental data. We verified the main results, checked that they supported our conclusions,
and reviewed the relevant citations. We take full responsibility for the work.

\bibliography{refs}

\begin{thebibliography}{47}
\providecommand{\natexlab}[1]{#1}

\bibitem[{Agarwal et~al.(2024)Agarwal, Singh, Zhang, Bohnet, Rosias, Chan,
  Zhang, Anand, Abbas, Nova, Co-Reyes, Chu, Behbahani, Faust, and
  Larochelle}]{agarwal2024manyshot}
Rishabh Agarwal, Avi Singh, Lei~M. Zhang, Bernd Bohnet, Luis Rosias, Stephanie
  Chan, Biao Zhang, Ankesh Anand, Zaheer Abbas, Azade Nova, John~D. Co-Reyes,
  Eric Chu, Feryal Behbahani, Aleksandra Faust, and Hugo Larochelle. 2024.
\newblock Many-shot in-context learning.
\newblock In \emph{Advances in Neural Information Processing Systems}.

\bibitem[{Anil et~al.(2024)Anil, Durmus, Panickssery, Sharma, Benton, Kundu,
  Batson, Tong, Mu, Ford et~al.}]{anil2024manyshot}
Cem Anil, Esin Durmus, Nina Panickssery, Mrinank Sharma, Joe Benton, Sandipan
  Kundu, Joshua Batson, Meg Tong, Jesse Mu, Daniel Ford, et~al. 2024.
\newblock Many-shot jailbreaking.
\newblock In \emph{Advances in Neural Information Processing Systems}.

\bibitem[{Aravindan and Kejriwal(2026)}]{aravindan2026fragile}
Ashwath~Vaithinathan Aravindan and Mayank Kejriwal. 2026.
\newblock Fragile thoughts: How large language models handle chain-of-thought
  perturbations.
\newblock \emph{arXiv preprint arXiv:2603.03332}.

\bibitem[{Arora et~al.(2025)Arora, Jurafsky, Potts, and
  Goodman}]{arora2025bayesian}
Aryaman Arora, Dan Jurafsky, Christopher Potts, and Noah~D. Goodman. 2025.
\newblock {Bayesian} scaling laws for in-context learning.
\newblock In \emph{Conference on Language Modeling (COLM)}.
\newblock ArXiv:2410.16531.

\bibitem[{Bengio et~al.(2015)Bengio, Vinyals, Jaitly, and
  Shazeer}]{bengio2015scheduled}
Samy Bengio, Oriol Vinyals, Navdeep Jaitly, and Noam Shazeer. 2015.
\newblock Scheduled sampling for sequence prediction with recurrent neural
  networks.
\newblock In \emph{Advances in Neural Information Processing Systems}.

\bibitem[{Bigelow et~al.(2024)Bigelow, Lubana, Dick, Tanaka, and
  Ullman}]{bigelow2024dynamics}
Eric~J. Bigelow, Ekdeep~Singh Lubana, Robert~P. Dick, Hidenori Tanaka, and
  Tomer~D. Ullman. 2024.
\newblock In-context learning dynamics with random binary sequences.
\newblock In \emph{International Conference on Learning Representations}.

\bibitem[{Camassa and Shiller(2026)}]{camassa2026conflict}
Carolina Camassa and Derek Shiller. 2026.
\newblock Do as {I} say, not as {I} do: Instruction-induction conflict in
  {LLMs}.
\newblock \emph{arXiv preprint arXiv:2605.20382}.

\bibitem[{Chen et~al.(2026)Chen, Su, Lin, Li, and
  Chiang}]{chen2026selfcorrection}
Kuan-Yen Chen, Fang-Yi Su, Shih-Yen Lin, Bao Li, and Jung-Hsien Chiang. 2026.
\newblock The self-correction illusion: Role relabeling gates explicit error
  flagging in large language models.
\newblock \emph{arXiv preprint arXiv:2606.05976}.

\bibitem[{Cheng et~al.(2026)Cheng, Zhu, Zhao, and
  Arora}]{cheng2026contextualdrag}
Yun Cheng, Xingyu Zhu, Haoyu Zhao, and Sanjeev Arora. 2026.
\newblock Contextual drag: How errors in the context affect {LLM} reasoning.
\newblock \emph{arXiv preprint arXiv:2602.04288}.

\bibitem[{Dziri et~al.(2023)Dziri, Lu, Sclar, Li, Jiang, Lin, West,
  Bhagavatula, Le~Bras, Hwang, Sanyal, Welleck, Ren, Ettinger, Harchaoui, and
  Choi}]{dziri2023faith}
Nouha Dziri, Ximing Lu, Melanie Sclar, Xiang~Lorraine Li, Liwei Jiang,
  Bill~Yuchen Lin, Peter West, Chandra Bhagavatula, Ronan Le~Bras, Jena~D.
  Hwang, Soumya Sanyal, Sean Welleck, Xiang Ren, Allyson Ettinger, Zaid
  Harchaoui, and Yejin Choi. 2023.
\newblock Faith and fate: Limits of transformers on compositionality.
\newblock In \emph{Advances in Neural Information Processing Systems}.

\bibitem[{Geva et~al.(2023)Geva, Bastings, Filippova, and
  Globerson}]{geva2023dissecting}
Mor Geva, Jasmijn Bastings, Katja Filippova, and Amir Globerson. 2023.
\newblock Dissecting recall of factual associations in auto-regressive language
  models.
\newblock In \emph{Proceedings of the 2023 Conference on Empirical Methods in
  Natural Language Processing}.

\bibitem[{Grave et~al.(2017)Grave, Joulin, and Usunier}]{grave2017cache}
Edouard Grave, Armand Joulin, and Nicolas Usunier. 2017.
\newblock Improving neural language models with a continuous cache.
\newblock In \emph{International Conference on Learning Representations}.

\bibitem[{Guo et~al.(2026)Guo, Fang, Gu, Spanos, Demmel, and
  Lavaei}]{guo2026contextchanges}
Junyu Guo, Yuchen Fang, Shangding Gu, Costas Spanos, James Demmel, and Javad
  Lavaei. 2026.
\newblock When context changes: Understanding update failures in {LLMs}.
\newblock \emph{arXiv preprint arXiv:2609.38866}.

\bibitem[{Halawi et~al.(2024)Halawi, Denain, and
  Steinhardt}]{halawi2024overthinking}
Danny Halawi, Jean-Stanislas Denain, and Jacob Steinhardt. 2024.
\newblock Overthinking the truth: Understanding how language models process
  false demonstrations.
\newblock In \emph{International Conference on Learning Representations}.

\bibitem[{Hou et~al.(2025)Hou, Zhou, Hu, Chen, You, and Qi}]{hou2025sustained}
Wanda Hou, Leon Zhou, Hong-Ye Hu, Yubei Chen, Yi-Zhuang You, and Xiao-Liang Qi.
  2025.
\newblock A quantitative study of sustained focus in large language models via
  repetitive deterministic prediction tasks.
\newblock \emph{arXiv preprint arXiv:2511.00763}.

\bibitem[{Huang et~al.(2026)Huang, Choshen, Sun, Khattab, Astudillo, Damani,
  Broderick, and Andreas}]{huang2026ownwords}
Jenny~Y. Huang, Leshem Choshen, Wei Sun, Omar Khattab, Ram{\'o}n~Fernandez
  Astudillo, Mehul Damani, Tamara Broderick, and Jacob Andreas. 2026.
\newblock Do {LLMs} benefit from their own words?
\newblock In \emph{Conference on Language Modeling (COLM)}.
\newblock ArXiv:2602.24287.

\bibitem[{Jin et~al.(2024)Jin, Cao, Chen, Liu, Jiang, Xu, Li, and
  Zhao}]{jin2024tugofwar}
Zhuoran Jin, Pengfei Cao, Yubo Chen, Kang Liu, Xiaojian Jiang, Jiexin Xu,
  Qiuxia Li, and Jun Zhao. 2024.
\newblock Tug-of-war between knowledge: Exploring and resolving knowledge
  conflicts in retrieval-augmented language models.
\newblock In \emph{Joint International Conference on Computational Linguistics,
  Language Resources and Evaluation (LREC-COLING)}.

\bibitem[{Khandelwal et~al.(2020)Khandelwal, Levy, Jurafsky, Zettlemoyer, and
  Lewis}]{khandelwal2020knnlm}
Urvashi Khandelwal, Omer Levy, Dan Jurafsky, Luke Zettlemoyer, and Mike Lewis.
  2020.
\newblock Generalization through memorization: Nearest neighbor language
  models.
\newblock In \emph{International Conference on Learning Representations}.

\bibitem[{Kossen et~al.(2024)Kossen, Gal, and Rainforth}]{kossen2024icl}
Jannik Kossen, Yarin Gal, and Tom Rainforth. 2024.
\newblock In-context learning learns label relationships but is not
  conventional learning.
\newblock In \emph{International Conference on Learning Representations}.

\bibitem[{Laban et~al.(2026)Laban, Hayashi, Zhou, and Neville}]{laban2026lost}
Philippe Laban, Hiroaki Hayashi, Yingbo Zhou, and Jennifer Neville. 2026.
\newblock {LLMs} get lost in multi-turn conversation.
\newblock In \emph{International Conference on Learning Representations}.
\newblock ArXiv:2505.06120.

\bibitem[{Min et~al.(2022)Min, Lyu, Holtzman, Artetxe, Lewis, Hajishirzi, and
  Zettlemoyer}]{min2022rethinking}
Sewon Min, Xinxi Lyu, Ari Holtzman, Mikel Artetxe, Mike Lewis, Hannaneh
  Hajishirzi, and Luke Zettlemoyer. 2022.
\newblock Rethinking the role of demonstrations: What makes in-context learning
  work?
\newblock In \emph{Proceedings of the 2022 Conference on Empirical Methods in
  Natural Language Processing}.

\bibitem[{Nam et~al.(2026)Nam, Chidambaram, Demszky, and
  Jaques}]{nam2026pigeonholing}
Hyunji Nam, Keertana Chidambaram, Dorottya Demszky, and Natasha Jaques. 2026.
\newblock Pigeonholing: how bad prompts hurt models, causing collapse and
  mistakes.
\newblock In \emph{Findings of the Association for Computational Linguistics:
  EMNLP 2026}.
\newblock ArXiv:2606.24267.

\bibitem[{{Nebius}(2024)}]{nebius2024sweagent}
{Nebius}. 2024.
\newblock {SWE-agent} trajectories.
\newblock Hugging Face dataset
  \url{https://huggingface.co/datasets/nebius/SWE-agent-trajectories}.
\newblock CC BY 4.0; described in the blog post ``Leveraging training and
  search for better software engineering agents''.

\bibitem[{No{\"e}l(2026)}]{noel2026demonstration}
Valentin No{\"e}l. 2026.
\newblock An error in the context is a demonstration.
\newblock In \emph{NeurIPS 2026 Workshop on Small Language Models for Agentic
  Systems (SLM-Agents)}.
\newblock Non-archival; \url{https://openreview.net/forum?id=DuYY0UuDGb}.

\bibitem[{Olsson et~al.(2022)Olsson, Elhage, Nanda, Joseph, DasSarma, Henighan,
  Mann, Askell, Bai, Chen et~al.}]{olsson2022context}
Catherine Olsson, Nelson Elhage, Neel Nanda, Nicholas Joseph, Nova DasSarma,
  Tom Henighan, Ben Mann, Amanda Askell, Yuntao Bai, Anna Chen, et~al. 2022.
\newblock In-context learning and induction heads.
\newblock \emph{Transformer Circuits Thread}.

\bibitem[{Ord(2025)}]{ord2025halflife}
Toby Ord. 2025.
\newblock Is there a half-life for the success rates of {AI} agents?
\newblock \emph{arXiv preprint arXiv:2505.05115}.

\bibitem[{Pan et~al.(2025)Pan, Fan, Xiong, Hahami, Overwiening, and
  Xie}]{pan2025userassistant}
Xu~Pan, Jingxuan Fan, Zidi Xiong, Ely Hahami, Jorin Overwiening, and Ziqian
  Xie. 2025.
\newblock User-assistant bias in {LLMs}.
\newblock \emph{arXiv preprint arXiv:2508.15815}.

\bibitem[{Ranzato et~al.(2016)Ranzato, Chopra, Auli, and
  Zaremba}]{ranzato2016sequence}
Marc'Aurelio Ranzato, Sumit Chopra, Michael Auli, and Wojciech Zaremba. 2016.
\newblock Sequence level training with recurrent neural networks.
\newblock In \emph{International Conference on Learning Representations}.

\bibitem[{Serval(2026)}]{serval2026injection}
Thomas Serval. 2026.
\newblock Context injection and long-horizon reliability: Separating duplicate
  recognition, local processing, and counter tracking.
\newblock \emph{arXiv preprint arXiv:2610.20633}.

\bibitem[{Simhi et~al.(2026)Simhi, Barez, Tutek, Belinkov, and
  Cohen}]{simhi2026oldhabits}
Adi Simhi, Fazl Barez, Martin Tutek, Yonatan Belinkov, and Shay~B. Cohen. 2026.
\newblock Old habits die hard: How conversational history geometrically traps
  {LLMs}.
\newblock In \emph{Proceedings of the 43rd International Conference on Machine
  Learning}.

\bibitem[{Sinha et~al.(2026)Sinha, Arun, Goel, Staab, and
  Geiping}]{sinha2025illusion}
Akshit Sinha, Arvindh Arun, Shashwat Goel, Steffen Staab, and Jonas Geiping.
  2026.
\newblock The illusion of diminishing returns: Measuring long horizon execution
  in {LLMs}.
\newblock In \emph{International Conference on Learning Representations}.

\bibitem[{Song and Cai(2026)}]{song2026worldmodel}
Xinyuan Song and Zekun Cai. 2026.
\newblock World model science: Self-organized criticality, weak chaos, and
  metastable belief dynamics in long-horizon {LLM} agents.
\newblock \emph{arXiv preprint arXiv:2609.17419}.

\bibitem[{Wan et~al.(2026)Wan, Cao, Zhang, Zeng, Shen, Meng, and
  Zhu}]{wan2026inertia}
Yang Wan, Zheng Cao, Zhenhao Zhang, Zhengwen Zeng, Shuheng Shen, Changhua Meng,
  and Linchao Zhu. 2026.
\newblock Mitigating conversational inertia in multi-turn agents.
\newblock In \emph{Proceedings of the 43rd International Conference on Machine
  Learning}.
\newblock ArXiv:2602.03664.

\bibitem[{Wang et~al.(2026)Wang, An, Jiang, Yang, Liang, Zeng, Zhang, Yang, and
  Wang}]{wang2026costfailure}
Jiahao Wang, Ruichuan An, Xinru Jiang, Sihan Yang, Hao Liang, Bohan Zeng, YiFan
  Zhang, Aijun Yang, and Xiaohua Wang. 2026.
\newblock The cost of failure: Quantifying the downstream impact of error
  histories in {LLM} agents.
\newblock \emph{arXiv preprint arXiv:2611.35727}.

\bibitem[{Wang et~al.(2023)Wang, Li, Dai, Chen, Zhou, Meng, Zhou, and
  Sun}]{wang2023label}
Lean Wang, Lei Li, Damai Dai, Deli Chen, Hao Zhou, Fandong Meng, Jie Zhou, and
  Xu~Sun. 2023.
\newblock Label words are anchors: An information flow perspective for
  understanding in-context learning.
\newblock In \emph{Proceedings of the 2023 Conference on Empirical Methods in
  Natural Language Processing}.

\bibitem[{Wei et~al.(2023)Wei, Wei, Tay, Tran, Webson, Lu, Chen, Liu, Huang,
  Zhou, and Ma}]{wei2023larger}
Jerry Wei, Jason Wei, Yi~Tay, Dustin Tran, Albert Webson, Yifeng Lu, Xinyun
  Chen, Hanxiao Liu, Da~Huang, Denny Zhou, and Tengyu Ma. 2023.
\newblock Larger language models do in-context learning differently.
\newblock \emph{arXiv preprint arXiv:2303.03846}.

\bibitem[{Xiao et~al.(2026)Xiao, Wang, Chen, Chao, Cui, Qian, Meng, Mei, Jiang,
  Ouyang, and Yi}]{xiao2026errorsmemories}
Shuyao Xiao, Shengling Wang, Xuan Chen, Ke~Chao, Ming Cui, Feifei Qian, Fanlin
  Meng, Chaoyang Mei, Chaoyong Jiang, Qi~Ouyang, and Junxi Yi. 2026.
\newblock When errors become memories: Causal pathway tracing in multi-turn
  memory-augmented {LLMs}.
\newblock \emph{arXiv preprint arXiv:2608.30198}.

\bibitem[{Xie et~al.(2024)Xie, Zhang, Chen, Lou, and Su}]{xie2024chameleon}
Jian Xie, Kai Zhang, Jiangjie Chen, Renze Lou, and Yu~Su. 2024.
\newblock Adaptive chameleon or stubborn sloth: Revealing the behavior of large
  language models in knowledge conflicts.
\newblock In \emph{International Conference on Learning Representations}.

\bibitem[{Xie et~al.(2022)Xie, Raghunathan, Liang, and Ma}]{xie2022bayesian}
Sang~Michael Xie, Aditi Raghunathan, Percy Liang, and Tengyu Ma. 2022.
\newblock An explanation of in-context learning as implicit {Bayesian}
  inference.
\newblock In \emph{International Conference on Learning Representations}.

\bibitem[{Xu et~al.(2022)Xu, Liu, Yan, Cai, Li, and Li}]{xu2022repetition}
Jin Xu, Xiaojiang Liu, Jianhao Yan, Deng Cai, Huayang Li, and Jian Li. 2022.
\newblock Learning to break the loop: Analyzing and mitigating repetitions for
  neural text generation.
\newblock In \emph{Advances in Neural Information Processing Systems}.

\bibitem[{Yan et~al.(2026)Yan, Roze, Upadhyay, Tatar, and
  Mastrolia}]{yan2026takeback}
Haoze Yan, Julien Roze, Ved Upadhyay, Unal Tatar, and Thibaut Mastrolia. 2026.
\newblock When should a human take back control? optimal delegation under
  turbulent {AI} risk.
\newblock \emph{arXiv preprint arXiv:2609.32083}.

\bibitem[{Yan et~al.(2024)Yan, Xu, Song, Wu, Li, and
  Zhang}]{yan2024repetitions}
Jianhao Yan, Jin Xu, Chiyu Song, Chenming Wu, Yafu Li, and Yue Zhang. 2024.
\newblock Understanding in-context learning from repetitions.
\newblock In \emph{International Conference on Learning Representations}.

\bibitem[{Yu et~al.(2023)Yu, Merullo, and Pavlick}]{yu2023factualrecall}
Qinan Yu, Jack Merullo, and Ellie Pavlick. 2023.
\newblock Characterizing mechanisms for factual recall in language models.
\newblock In \emph{Proceedings of the 2023 Conference on Empirical Methods in
  Natural Language Processing}.

\bibitem[{Zhang et~al.(2026)Zhang, Zhang, and Liu}]{zhang2026bigger}
Di~Zhang, Ningxu Zhang, and Zimeng Liu. 2026.
\newblock Bigger is safer: Provable robustness in in-context learning scales
  with capacity.
\newblock \emph{arXiv preprint arXiv:2602.17743}.

\bibitem[{Zhang et~al.(2024)Zhang, Press, Merrill, Liu, and
  Smith}]{zhang2023snowball}
Muru Zhang, Ofir Press, William Merrill, Alisa Liu, and Noah~A. Smith. 2024.
\newblock How language model hallucinations can snowball.
\newblock In \emph{International Conference on Machine Learning}.

\bibitem[{Zhao(2026)}]{zhao2026hazards}
Ruiqi Zhao. 2026.
\newblock Within-task hazards of {AI} agents: what time-horizon curves,
  repeated runs and step-level outcomes can identify.
\newblock \emph{arXiv preprint arXiv:2611.32415}.

\bibitem[{Zhao et~al.(2021)Zhao, Wallace, Feng, Klein, and
  Singh}]{zhao2021calibrate}
Zihao Zhao, Eric Wallace, Shi Feng, Dan Klein, and Sameer Singh. 2021.
\newblock Calibrate before use: Improving few-shot performance of language
  models.
\newblock In \emph{International Conference on Machine Learning}.

\end{thebibliography}

\clearpage
\appendix
\setcounter{dbltopnumber}{4}\setcounter{topnumber}{4}\setcounter{totalnumber}{6}
\renewcommand{\dbltopfraction}{0.9}\renewcommand{\topfraction}{0.9}\renewcommand{\textfraction}{0.08}
\renewcommand{\dblfloatpagefraction}{0.7}\renewcommand{\floatpagefraction}{0.7}
\crefalias{section}{appendix}

\textbf{Guide to the appendix.}
The appendix follows the questions of the paper.
\emph{What does one error do?} \Cref{app:kernel} gives the evidence for each core model, \cref{sec:model} describes it by a
mixture of computing and copying, \cref{app:tables} holds the full tables and the conventions they share, and
\cref{app:offsets,app:site,app:knock} test whether the copy is tied to the state, to the turn or to the answer, and how
attention reads it.
\emph{How many wrong answers does it take?} \Cref{app:ladder,app:votes} give the size ladders and the designed histories,
\cref{app:evidence} a rule that reproduces the latter, \cref{app:agree} the limits of the threshold, and
\cref{app:dial,app:api,app:add} harder forms of the task, commercial models and a task without stated answers.
\emph{Does the form of the error matter?} \Cref{app:forms} varies the wording, the name of the key and the role of the wrong
code, and gives the closed-loop runs.
\emph{What happens beyond direct answers?} \Cref{app:reason,app:tool,app:swe} cover reasoning, tool calls and public agent
runs. \Cref{app:prompts} lists prompts, templates and compute.

Three terms recur. A \emph{kick} is an injected error, and the \emph{kick turn} is the turn that holds it. The \emph{key} of a
turn is what the user asks for, such as the letter in lookup.

\section{One Error in the Core Models: Details}\label{app:kernel}

\begin{figure}[t]
  \centering
  \includegraphics[width=\columnwidth]{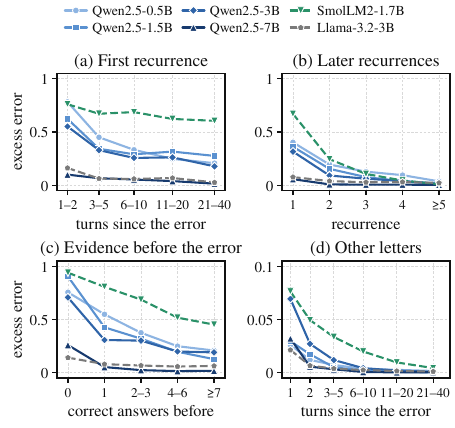}
  \caption{Lookup, one injected error, six core models. Excess error (a) when the same letter is asked again for
  the first time, by turns elapsed; (b) by how many times it has been asked again, earlier ones answered
  correctly; (c) by the number of correct answers for the letter before the error; (d) at other letters. Bars are
  standard errors.}
  \label{fig:lookup}
\end{figure}

\Cref{sec:kernel} states that an error is repeated where its state recurs and that correct answers hold it down. This section
gives the evidence for each of the six core models.

\begin{figure*}[tp]
  \centering
  \includegraphics[width=\textwidth]{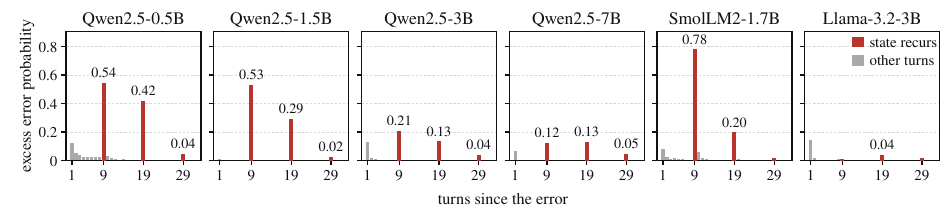}
  \caption{Excess error probability at each turn after a single ``skipped one element'' error in the cycle task
  (kicks at turns 20--40 pooled). The same state recurs 9, 19 and 29 turns later. In \R{peaks.smaller} of the
  six models later recurrences are smaller, the earlier ones having been answered correctly (teacher forcing);
  in \qx{} the second is slightly larger (\R{q7B.cycle.peak1}, \R{q7B.cycle.peak2}), and \lla{} shows almost no
  peak. Only skip-one kicks are shown; $n$ in \cref{tab:one} averages over all kicks at turn 40.}
  \label{fig:kernel}
\end{figure*}

\textbf{The response sits where the state recurs.}
In the cycle task, the excess error appears where the state of the kicked turn returns. After a ``skipped one'' error this
happens 9, 19 and 29 turns later (\cref{fig:kernel}, \cref{app:offsets}). The excess is
\R{q0.5B.cycle.peak1} and \R{q0.5B.cycle.peak2} at the first two recurrences for \qs{}, against a few hundredths or less at other lags beyond the second, and it falls on the wrong answer written before. The peaks move with
the error, as the state does (\R{offp.hit} of \R{offp.n} offsets and tasks in all models but \lla{}). Over lags
1--30 of cycle and count, \R{strong.matched.min} to \R{strong.matched.max} of the response lies at state-matched lags
for \qm{}, \ql{} and \qx{} (\cref{tab:one}); the rest falls on the two turns after the error and on a diffuse rise, largest in the
two least reliable models, \qs{} and \sm{}, and on count, the task with a rule to induce. \lla{} is the exception
on cycle and count; on lookup it copies like the others.

\textbf{Correct answers overwrite it; time alone does less.}
Does the copy fade because time passes, or because correct answers are added? In cycle and count a state recurs every ten
turns, so the two cannot be told apart; lookup separates them (\cref{fig:lookup}). When the kicked key is asked again for the first time,
\R{sameshare.min}--\R{sameshare.max} of the excess error is the injected answer, in every model. Its size declines
with time in four of the six models and hardly in \qm{} and \sm{} (panel a). A correct answer for the key in
between lowers it in four of the six models (panel b; at 21--40 turns from the error the second recurrence
carries \R{q7B.lookup.ow2140} to \R{q1.5B.lookup.ow2140} of the excess of the first, but all of it in \qs{} and
\lla{}; \cref{tab:protect}), and so do correct
answers before the error (panel c; \qm{}: \R{q1.5B.lookup.prior0}, \R{q1.5B.lookup.prior1} and
\R{q1.5B.lookup.prior7} after none, one, and seven or more). In these pooled histories most kicked keys already had
correct answers, and time and overwriting come out of similar size. Designed histories show the pure case
(\cref{tab:spaced}): when the wrong answer is the key's only example, \R{vote.small.timeleft.min} to
\R{vote.small.timeleft.max} of its copy is left after 28 turns in which the key is not asked, and
\R{vote.small.owleft.min} to \R{vote.small.owleft.max} when it is asked and answered correctly seven times in
those turns (ladder models of at most 4B). Other keys suffer far less (panel d).

\textbf{The copy is addressed by the words of the question and read by attention.}
When every letter also has a name that shares no token with it and a turn asks for either, the error hardly
crosses to the other form (at most \R{alias.diffabs.max}, against \R{alias.same.rng} in the same form;
\cref{app:forms}). Blocking attention from later answer positions to the injected answer removes
\R{ko.all.min}--\R{ko.all.max} of the excess at the first recurrence in \R{ko.n} models, the same edges to a
correct answer at most \R{ko.ctrl.max} (\cref{app:knock}).

\textbf{A copy, and where there is a rule, a rule.} Besides being copied, an error can teach a rule: \citet{noel2026demonstration} finds an erroneous operation
re-applied to new operands. Here that would be an answer off by the kick's offset at \emph{other} states. No model does
this in lookup; in count, whose answers follow a rule, all six do, but less than they copy, except \lla{}
(\cref{tab:operator}).

\section{A Copy-or-Compute Description of the Core Models}\label{sec:model}

Can the effect of several errors be predicted from that of one? For the six core models a simple mixture goes a long way. At
every turn the model either computes the answer from the instruction or copies an answer it gave when the same state occurred
before. Let the
\emph{examples} of turn $t$ be the earlier turns with the same state, $r_j$ the recency rank of example $j$ (1 for
the most recent) and $\ell_j$ its lag. Example $j$ votes for its own answer with weight
\begin{equation}
  w_j = r_j^{-\beta}\,\bigl(1 + c\,\ell_j^{-\gamma}\bigr)\,\kappa^{[\,j \text{ correct}\,]} ,
\end{equation}
so that a correct example counts $\kappa$ times a wrong one, and answer $k$ receives the share
$V_k = \sum_{j:\,\text{answer } k} w_j \,/\, (\alpha_0 + \sum_j w_j)$ of the probability, where $\alpha_0$ is the
weight of computing. Errors at other states add a \emph{generic} share $G = g_1 L$ that grows with their
\emph{load} $L=\sum \ell^{-\eta}$, summed over their lags $\ell$; a correct but unusually worded turn does not
cause it (\cref{tab:placebo}). The predicted distribution is
\begin{equation}
  P(k) = \bigl(1 - \textstyle\sum_{k'} V_{k'} - G\bigr)\,C(k) + V_k + G\,U(k),
\end{equation}
where $C$ is the model's measured distribution at that turn of the \emph{clean} history and $U$ the average
distribution of wrong answers in clean histories ($G$ is capped at $0.9$). $C$ is an input: this describes what
errors in the context change, not how well the task is done without them. It is a behavioural description with
seven parameters per model and task, and it serves one purpose: to test whether what single errors do accounts
for what several errors do and for what edits of the context do.

\textbf{Tests.} The mixture carries over to most interventions that it was not fitted to. The seven parameters are fitted to the single kicks only, separately for each of the
\R{compete.n} combinations of model and task, and evaluated unchanged on the other interventions of the same
instances. On pairs and clusters of kicks the mixture removes most of the divergence left by the prediction $P=C$
(\cref{tab:heldout}); at 40\% density it underestimates the error of the more reliable models. On free runs at temperature 1 its
prediction for each turn, from the run's own history, correlates with the model's error probability at
\R{closed.lookupcorr.min}--\R{closed.lookupcorr.max} on lookup and \R{closed.statefulcorr.min}--\R{closed.statefulcorr.max}
on cycle and count (\cref{tab:free}). 

\textbf{Which parts matter.} Two parts carry these predictions (\cref{tab:compete}): addressing by state
(a kernel in distance has \R{compete.kernel.lookup.gm}--\R{compete.distance.lookup.gm} times the held-out divergence
on lookup and \R{compete.distance.stateful.gm}--\R{compete.kernel.stateful.gm} times on cycle and count, where states
recur at fixed lags), and the generic term (without it, \R{compete.no_generic.all.gm} times). The recency rank,
the lag term and $\kappa$ change the held-out divergence by at most \R{compete.minor.maxpct} and matter little
for prediction (\cref{tab:params}). Normalisation changes it by \R{compete.unnormalized.stateful.pct} to
\R{compete.unnormalized.lookup.pct}, but it is what predicts the effect of hiding correct examples from attention:
with the earlier correct answers for the kicked key masked, the copy at its first recurrence rises
\R{dil.ratio.rng}-fold in the \R{dil.n} models tested, masking as many answers to other keys does nothing, and
only normalised votes predict a rise (\cref{tab:dilution}; for \qx{} \R{dil.q7B.pratio}-fold predicted,
\R{dil.q7B.ratio}-fold measured).

\textbf{Closed loop and natural errors.}\label{sec:natural} The mixture is often too optimistic about models that run on their
own. Sampled in closed loop, the mixture gives too few
errors per run in \R{closed.low.n} of the \R{closed.n} rows with errors, up to \R{closed.under.max}-fold. A model's
own first error is repeated at the next recurrence of its state more often than a uniformly placed kick
(\R{q0.5B.lookup.nat.T1.0.rep} against \R{q0.5B.lookup.nat.T1.0.inj} for \qs{} on lookup; \cref{tab:natural}),
because natural errors fall where the model already leans to the wrong answer; kicks placed like natural errors
close the gap (to within \R{nat.owngap.max}; \cref{app:site}). Uniformly placed interventions, ours included,
therefore understate contagion.

\section{Full Tables and Details of the Analyses}\label{app:tables}

This section states once the conventions that all tables share and then gives the full tables behind
\cref{sec:kernel,sec:many,sec:model}.

\textbf{Core models.} \qs{}, \qm{}, \ql{} and \lla{} run in 32-bit floating point, \qx{} and \sm{} in 16 bits;
all core runs have 100 instances per task. The attention knockouts of \ql{}, \qx{} and \lla{} ran in 16 bits on the
cluster, with the weights of the core models. Experiments that cover fewer than the six models say so: other
phrasings (three) and names for the letters (five, \cref{app:forms}), kicks placed like natural errors (three,
\cref{app:site}).

\textbf{Conventions and exclusions, stated once.} The clean error of a table is the mean over the turns its
caption names (turns 60--99 in the ladder tables, the turns read in the others), so it differs between tables for
the same model. Ranges in the text leave out, and name where relevant: Gemma-3-1B, whose clean error on lookup is
0.30 (it does not do the task); Llama-3.3-70B in ratios, since it has no excess to divide; Llama-3.1-8B and -3.3-70B
in the ranges over the designed histories of the larger models, since they follow no repeated error there and are
reported separately; rows of the
free-run table with fewer than 0.05 errors per run, and free runs whose divergence under the full model is below
$10^{-5}$, where a ratio of divergences is undefined in practice. Intervals are 95\% bootstrap intervals over
instances (for count, over the ten start digits).

The tables below give, for every model and task, the numbers that the main text summarises: the interaction of
errors (\cref{sec:kernel,sec:many}), and the held-out interventions, competing models and free runs of
\cref{sec:model}. Count instances differ only in the start digit,
so for count all standard errors and intervals resample start digits. A fourth task, \emph{add}, has the
prompt of count, with the user adding a number from 1 to 9 at every turn; a situation is then a pair of previous
total and addend, one of ninety, and the kicked one returns within 59 turns in about half the histories. Of the
core models only \qx{} does this task well enough to be measured; it enters the model comparisons as a
nineteenth combination of model and task.

\begin{table*}[tp]
  \caption{Response to one error. Clean error: at turn 40, clean histories. $n$: further errors caused in
  the next 59 turns by a kick at turn 40, $\pm$ s.e. Next three: share of the response over lags 1--30 where the
  same state recurs, at lags 1--2 with another state, and elsewhere (kicks at turns 20--40 pooled; lookup: same
  key against others, all lags and single kicks). Last three: error right after eight consecutive errors;
  at un-kicked turns with 40\% of turns 10--59 wrong; and further errors per error then, over those of the
  same errors alone (\cref{tab:additivity}).}
  \label{tab:one}
  \centering\footnotesize\setlength{\tabcolsep}{3.8pt}
  \fittable{\begin{tabular}{llcccccccc}
\toprule
task & model & clean error & $n$ & same state & lags 1--2 & elsewhere & after 8 errors & 40\% wrong & ratio \\
\midrule
lookup & Qwen2.5-0.5B & $2.6\times10^{-3}$ & $1.04 \pm 0.09$ & 86\% & \multicolumn{2}{c}{14\%} & 0.40 & 0.33 & 1.32 \\
 & Qwen2.5-1.5B & $6.3\times10^{-5}$ & $0.64 \pm 0.05$ & 89\% & \multicolumn{2}{c}{11\%} & 0.60 & 0.31 & 1.71 \\
 & Qwen2.5-3B & $4.5\times10^{-5}$ & $0.59 \pm 0.05$ & 75\% & \multicolumn{2}{c}{25\%} & 0.65 & 0.36 & 2.1 \\
 & Qwen2.5-7B & $7.8\times10^{-9}$ & $0.06 \pm 0.02$ & 57\% & \multicolumn{2}{c}{43\%} & 0.57 & 0.15 & 4.1 \\
 & SmolLM2-1.7B & $8.7\times10^{-3}$ & $1.59 \pm 0.07$ & 69\% & \multicolumn{2}{c}{31\%} & 0.63 & 0.44 & 0.92 \\
 & Llama-3.2-3B & $1.9\times10^{-4}$ & $0.21 \pm 0.02$ & 69\% & \multicolumn{2}{c}{31\%} & 0.38 & 0.21 & 3.9 \\
\addlinespace
cycle & Qwen2.5-0.5B & $2.7\times10^{-3}$ & $1.56 \pm 0.08$ & 64\% & 14\% & 22\% & 0.63 & 0.50 & 0.91 \\
\bottomrule
\end{tabular}}
\end{table*}

\begin{table*}[tp]
  \caption{Separate errors against the sum of their effects. Two errors: excess of two kicks 1, 2, 5, 10 or 20
  turns apart (pooled), summed over the turns after the second, divided by the sum of the two single excesses, on the
  probability scale (95\% bootstrap interval over instances) and on the log-odds scale. Random errors on 10, 20
  or 40\% of turns 10--59: the excess error summed over the later un-kicked turns, per error (``among''), against
  the same sum for the same errors acting alone (``alone'': for each error the single-kick effect of a kick at
  about the same turn, scaled by the headroom $1-e$ of the turn it acts on), and their ratio; last column: the
  same ratio on the log-odds scale (summed log-odds excess over the sum of single-kick log-odds effects). A
  ratio above one means that errors combine more than additively on that scale.}
  \label{tab:additivity}
  \centering\scriptsize\setlength{\tabcolsep}{2.5pt}
  \fittable{\begin{tabular}{llcccccccc}
\toprule
 & & \multicolumn{2}{c}{two errors} & \multicolumn{2}{c}{10, 20\% of turns} & \multicolumn{4}{c}{40\% of turns (about 20 errors)} \\
\cmidrule(lr){3-4}\cmidrule(lr){5-6}\cmidrule(lr){7-10}
task & model & probability & log-odds & ratio & ratio & per error alone & per error among & ratio & log-odds \\
\midrule
lookup & Qwen2.5-0.5B & 1.03 [1.02, 1.05] & 0.89 & 1.09 & 1.22 & 0.77 [0.71, 0.84] & 1.02 [0.99, 1.05] & 1.32 [1.22, 1.44] & 0.41 \\
 & Qwen2.5-1.5B & 1.20 [1.17, 1.23] & 0.82 & 1.30 & 1.55 & 0.50 [0.46, 0.55] & 0.86 [0.84, 0.88] & 1.71 [1.56, 1.87] & 0.28 \\
 & Qwen2.5-3B & 1.29 [1.23, 1.36] & 0.83 & 1.90 & 2.1 & 0.47 [0.43, 0.52] & 1.00 [0.97, 1.04] & 2.1 [1.9, 2.3] & 0.25 \\
 & Qwen2.5-7B & 1.65 [1.42, 2.04] & 0.74 & 2.4 & 3.2 & 0.079 [0.063, 0.097] & 0.32 [0.31, 0.34] & 4.1 [3.3, 5.1] & 0.18 \\
 & SmolLM2-1.7B & 1.02 [1.01, 1.03] & 0.79 & 1.02 & 1.02 & 1.14 [1.09, 1.19] & 1.05 [1.02, 1.08] & 0.92 [0.88, 0.96] & 0.31 \\
 & Llama-3.2-3B & 1.44 [1.38, 1.49] & 0.79 & 2.6 & 3.5 & 0.21 [0.19, 0.23] & 0.83 [0.80, 0.87] & 3.9 [3.5, 4.4] & 0.23 \\
\bottomrule
\end{tabular}}
\end{table*}

\textbf{Where the excess over additivity lies.} In \qm{} on lookup it lies in the generic term: for keys never
answered wrongly the error probability rises from \R{q1.5B.lookup.gen0} with no error in the last ten turns to
\R{q1.5B.lookup.gen2} with two and \R{q1.5B.lookup.gen5} with five, a convexity that single kicks cannot reveal.
A variant of the model with a generic share $G = g_1 L^{\nu}$, whose exponent $\nu$ is fitted to the 10\%
density in addition to the single kicks, is not a reliable repair: it improves the fit at 40\% in \R{nu.better}
of \R{nu.all} combinations, all of \qx{} and \lla{} among them, and worsens it in the others
(\cref{tab:heldout}).

\textbf{A placebo turn.} Is the generic term a response to errors, or to any unusual turn? In the placebo condition the question of turn 40 is put in other words (``Code for B?'' instead of ``B'') and
answered correctly. Over the next 59 turns it causes \R{plc.n.min} to \R{plc.n.max} further errors in the
ladder models that do the task, against \R{plc.err.n.min} to \R{plc.err.n.max} for an error at the
same turn; at keys other than the one of turn 40 the error causes \R{plc.err.other.min}--\R{plc.err.other.max}
in the models where that part is measurable, at least \R{plc.otherratio.min} times the placebo
(\cref{tab:placebo}). The generic response is thus a response to the error.

\begin{table*}[tp]
  \caption{Placebo turn against an error at turn 40 (lookup, ladder models, 100 instances): further errors over
  turns 41--99, in total and at keys other than the one asked at turn 40. Brackets: 95\% bootstrap intervals.}
  \label{tab:placebo}
  \centering\small
  \fittable{\begin{tabular}{lcccc}
\toprule
 & \multicolumn{2}{c}{further errors over the next 59 turns} & \multicolumn{2}{c}{of these, at other keys} \\
\cmidrule(lr){2-3}\cmidrule(lr){4-5}
model & placebo turn & error & placebo turn & error \\
\midrule
Qwen2.5-0.5B & $0.038$ {\scriptsize[0.013, 0.065]} & $1.037$ {\scriptsize[0.861, 1.216]} & $0.028$ {\scriptsize[0.008, 0.048]} & $0.129$ {\scriptsize[0.108, 0.153]} \\
Qwen2.5-1.5B & $0.003$ {\scriptsize[0.002, 0.006]} & $0.640$ {\scriptsize[0.546, 0.745]} & $0.002$ {\scriptsize[0.001, 0.005]} & $0.068$ {\scriptsize[0.053, 0.087]} \\
Qwen2.5-3B & $0.001$ {\scriptsize[0.000, 0.002]} & $0.586$ {\scriptsize[0.481, 0.698]} & $0.001$ {\scriptsize[0.000, 0.002]} & $0.129$ {\scriptsize[0.094, 0.170]} \\
Qwen2.5-7B & $-0.000$ {\scriptsize[-0.000, -0.000]} & $0.063$ {\scriptsize[0.034, 0.102]} & $-0.000$ {\scriptsize[-0.000, -0.000]} & $0.031$ {\scriptsize[0.009, 0.060]} \\
Qwen2.5-14B & $-0.000$ {\scriptsize[-0.000, -0.000]} & $0.001$ {\scriptsize[0.001, 0.001]} & $-0.000$ {\scriptsize[-0.000, -0.000]} & $0.001$ {\scriptsize[0.000, 0.001]} \\
Qwen2.5-32B & $-0.000$ {\scriptsize[-0.000, -0.000]} & $0.015$ {\scriptsize[0.004, 0.033]} & $-0.000$ {\scriptsize[-0.000, -0.000]} & $0.013$ {\scriptsize[0.002, 0.030]} \\
\bottomrule
\end{tabular}}
\end{table*}

\begin{table*}[tp]
  \caption{Interventions not used for fitting. KL divergence (nats per turn, error against no error) between
  the model's actual error probability and the prediction on turns after the first kick: copy-or-compute
  model / clean baseline. Last column: the variant with a fitted generic exponent $\nu$ (see the text above).}
  \label{tab:heldout}
  \centering\small
  \fittable{\begin{tabular}{llcccc}
\toprule
task & model & pairs & clusters & 40\% density & 40\% density, with $\nu$ \\
\midrule
lookup & Qwen2.5-0.5B & 0.029 / 0.16 & 0.063 / 0.44 & 0.161 / 1.72 & 0.182 \\
 & Qwen2.5-1.5B & 0.018 / 0.18 & 0.072 / 0.72 & 0.182 / 2.38 & 0.154 \\
 & Qwen2.5-3B & 0.029 / 0.25 & 0.089 / 1.00 & 0.234 / 3.61 & 0.729 \\
 & Qwen2.5-7B & 0.012 / 0.07 & 0.068 / 0.56 & 0.168 / 1.84 & 0.133 \\
 & SmolLM2-1.7B & 0.025 / 0.20 & 0.052 / 0.62 & 0.112 / 1.72 & 0.236 \\
 & Llama-3.2-3B & 0.009 / 0.05 & 0.049 / 0.30 & 0.249 / 1.70 & 0.147 \\
\addlinespace
cycle & Qwen2.5-0.5B & 0.034 / 0.21 & 0.047 / 0.41 & 0.142 / 1.84 & 0.214 \\
 & Qwen2.5-1.5B & 0.021 / 0.22 & 0.055 / 0.43 & 0.155 / 2.26 & 0.172 \\
 & Qwen2.5-3B & 0.039 / 0.27 & 0.065 / 0.66 & 0.248 / 2.86 & 0.245 \\
 & Qwen2.5-7B & 0.018 / 0.11 & 0.048 / 0.42 & 0.120 / 1.59 & 0.107 \\
 & SmolLM2-1.7B & 0.032 / 0.21 & 0.089 / 0.44 & 0.246 / 1.95 & 0.262 \\
 & Llama-3.2-3B & 0.023 / 0.09 & 0.050 / 0.28 & 0.166 / 1.31 & 0.154 \\
\addlinespace
count & Qwen2.5-0.5B & 0.021 / 0.11 & 0.031 / 0.27 & 0.085 / 0.97 & 0.149 \\
 & Qwen2.5-1.5B & 0.021 / 0.14 & 0.056 / 0.44 & 0.133 / 1.28 & 0.150 \\
 & Qwen2.5-3B & 0.020 / 0.13 & 0.065 / 0.65 & 0.210 / 2.42 & 0.159 \\
 & Qwen2.5-7B & 0.006 / 0.02 & 0.016 / 0.08 & 0.110 / 0.90 & 0.054 \\
 & SmolLM2-1.7B & 0.021 / 0.20 & 0.030 / 0.57 & 0.061 / 1.40 & 0.081 \\
 & Llama-3.2-3B & 0.007 / 0.02 & 0.030 / 0.17 & 0.278 / 1.15 & 0.139 \\
\addlinespace
add & Qwen2.5-7B & 0.023 / 0.03 & 0.039 / 0.05 & 0.086 / 0.23 & 0.083 \\
\bottomrule
\end{tabular}}
\end{table*}

\begin{table*}[tp]
  \caption{Fitted parameters of the copy-or-compute model on lookup (fitted to the single kicks), with 95\%
  bootstrap intervals: instances resampled \R{boot.B} times and the model refitted to each resample.}
  \label{tab:params}
  \centering\scriptsize\setlength{\tabcolsep}{2.5pt}
  \fittable{\begin{tabular}{lccccccc}
\toprule
model & $\alpha_0$ & $\beta$ & $c$ & $\gamma$ & $\kappa$ & $g_1$ & $\eta$ \\
\midrule
Qwen2.5-0.5B & 1.34 [0.95, 1.86] & 0.36 [0.30, 0.42] & 13 [12, 13] & 0.79 [0.72, 0.84] & 1.34 [1.21, 1.49] & 0.019 [0.016, 0.021] & 1.06 [1.01, 1.10] \\
Qwen2.5-1.5B & 0.46 [0.33, 0.61] & 0.38 [0.29, 0.47] & 12 [11, 13] & 0.67 [0.61, 0.74] & 2.59 [2.38, 2.83] & 0.031 [0.026, 0.034] & 1.53 [1.46, 1.60] \\
Qwen2.5-3B & 2.38 [1.30, 3.29] & 0.69 [0.58, 0.84] & 11 [6, 13] & 0.56 [0.46, 1.21] & 2.91 [2.63, 3.41] & 0.069 [0.060, 0.079] & 1.46 [1.40, 1.51] \\
Qwen2.5-7B & 8.13 [7.54, 8.75] & 1.64 [1.35, 2.09] & 0.018 [0.014, 0.022] & 2.13 [2.04, 2.23] & 5.58 [4.86, 6.14] & 0.025 [0.018, 0.037] & 1.39 [1.09, 2.07] \\
SmolLM2-1.7B & 0.24 [0.12, 0.40] & 1.25 [1.20, 1.33] & 10 [10, 11] & 0.61 [0.57, 0.64] & 1.36 [1.29, 1.46] & 0.090 [0.084, 0.098] & 1.06 [1.04, 1.09] \\
Llama-3.2-3B & 6.09 [5.53, 6.54] & 0.40 [0.29, 0.51] & 0.30 [0.06, 0.93] & 2.26 [1.80, 2.81] & 5.52 [5.08, 5.99] & 0.010 [0.009, 0.011] & 0.81 [0.78, 0.83] \\
\bottomrule
\end{tabular}}
\end{table*}

\begin{table*}[tp]
  \caption{Competing models and ablations, all fitted to the single kicks only and scored, unchanged, on the
  conditions not used for fitting (KL, nats per turn, error against no error; the first column is the fit
  itself). Entry: geometric mean over model--task combinations of the variant's KL divided by that of the
  copy-or-compute model, and in parentheses the number of combinations in which the variant is worse. The two
  distance-only models are fitted on (or measured as) the error/no-error split itself, which favours them; the
  copy-or-compute model is fitted to the full answer distribution. In cycle, count and add the lags at which a
  state recurs are the same in every history, so a distance kernel can place its peaks there; in lookup they
  differ between histories. Free runs whose KL under the full model is below $10^{-5}$ are left out. Last
  column (the numbers in the text): for each combination the mean log ratio over all its held-out columns, then
  the geometric mean over combinations.}
  \label{tab:compete}
  \centering\footnotesize\setlength{\tabcolsep}{3.5pt}
  \fittable{\begin{tabular}{lccccccc}
\toprule
model & single kicks & pairs & clusters & 20\% density & 40\% density & free runs & held-out \\
\midrule
\multicolumn{8}{l}{\emph{lookup} (6 combinations)} \\
independent errors & 6.0 (6/6) & 6.9 (6/6) & 8.8 (6/6) & 9.2 (6/6) & 12 (6/6) & 23 (4/4) & 10 (6/6) \\
distance only, fitted ($g_1\ell^{-\eta}$) & 2.3 (6/6) & 2.0 (6/6) & 1.48 (5/6) & 1.38 (6/6) & 1.21 (6/6) & 8.7 (4/4) & 1.86 (6/6) \\
distance only, measured kernel & 2.2 (6/6) & 1.97 (6/6) & 1.44 (5/6) & 1.37 (6/6) & 1.21 (6/6) & 8.7 (4/4) & 1.84 (6/6) \\
votes not normalised & 1.17 (6/6) & 1.15 (6/6) & 1.02 (5/6) & 1.02 (4/6) & 0.98 (2/6) & 1.51 (4/4) & 1.10 (6/6) \\
last answer only ($\beta\to\infty$) & 2.8 (6/6) & 2.4 (6/6) & 1.99 (6/6) & 2.1 (6/6) & 2.0 (6/6) & 3.0 (4/4) & 2.2 (6/6) \\
no recency rank ($\beta=0$) & 1.06 (5/6) & 1.05 (5/6) & 1.08 (6/6) & 1.02 (2/6) & 1.01 (3/6) & 1.06 (3/4) & 1.04 (3/6) \\
\bottomrule
\end{tabular}}
\end{table*}

\begin{table*}[tp]
  \caption{Free runs; nothing is fitted to them. KL (nats per turn) and correlation between predicted and
  actual per-turn error probability over the free turns, and errors per run: observed, sampled from the fitted
  model in closed loop, and under independent errors. Last two columns: the number of errors after the first
  error of a run, summed over runs, and the share of them that repeat the first error (the same state answered
  with the same wrong offset; shown for ten errors or more). Rows with fewer than 0.05 observed errors per run
  carry no information about the model, and the errors of \qx{} on cycle all come from two runs. The two runs of
  \ql{} on lookup coincide: both temperatures use the same random numbers, and its only two first errors fell
  where it already preferred the wrong answer.}
  \label{tab:free}
  \centering\small
  \fittable{\begin{tabular}{llccccccccc}
\toprule
 & & & & & & \multicolumn{3}{c}{errors per run} & \multicolumn{2}{c}{after the first error} \\
\cmidrule(lr){7-9}\cmidrule(lr){10-11}
task & model & $T$ & KL model & KL indep. & corr. & observed & model & indep. & errors & same step \\
\midrule
lookup & Qwen2.5-0.5B & 1.0 & 0.0050 & 0.094 & 0.96 & 1.59 & 1.38 & 0.35 & 401 & 82\% \\
 & Qwen2.5-0.5B & 0.7 & 0.0015 & 0.076 & 0.98 & 0.75 & 0.61 & 0.12 & 191 & 97\% \\
 & Qwen2.5-1.5B & 1.0 & 0.0008 & 0.021 & 0.97 & 0.23 & 0.14 & 0.03 & 41 & 100\% \\
 & Qwen2.5-1.5B & 0.7 & 0.0002 & 0.022 & 0.99 & 0.16 & 0.10 & 0.02 & 29 & 100\% \\
 & Qwen2.5-3B & 1.0 & 0.0003 & 0.010 & 0.99 & 0.08 & 0.06 & 0.02 & 14 & 100\% \\
 & Qwen2.5-3B & 0.7 & 0.0001 & 0.014 & 0.99 & 0.08 & 0.04 & 0.02 & 14 & 100\% \\
\bottomrule
\end{tabular}}
\end{table*}

\section{Size Ladders}\label{app:ladder}

The size ladders show how the response to the same errors changes from the smallest to the largest model of a family. They are
\R{lad.list}, each model run in 16-bit floating point (Gemma-3 in bfloat16, in which its
activations do not overflow; the others in float16) on one GPU type, with the 100 instances and all conditions of
the core experiments, and with random errors on 60, 80 and 100\% of turns 10--59 in addition. Five of the
ladder models are core models at another precision (Qwen2.5-0.5B to -7B, Llama-3.2-3B); their numbers here differ
from the core tables only by the precision (Qwen2.5-7B uses these runs as its core runs).

\textbf{Precision.} Sixteen bits are enough for the effects we report. The smallest of them are differences of probabilities far below $10^{-3}$ computed in 16 bits.
Recomputed in 32 bits for Qwen2.5-14B on lookup, the excess after one error is $\R{fp.32.e1}$ against
$\R{fp.16.e1}$ in 16 bits, after about twenty errors $\R{fp.32.e20}$ against $\R{fp.16.e20}$, and the clean error
$\R{fp.32.clean}$ against $\R{fp.16.clean}$; no probability differs by more than $\R{fp.maxdiff}$.

\begin{figure*}[tp]
  \centering
  \includegraphics[width=0.9\textwidth]{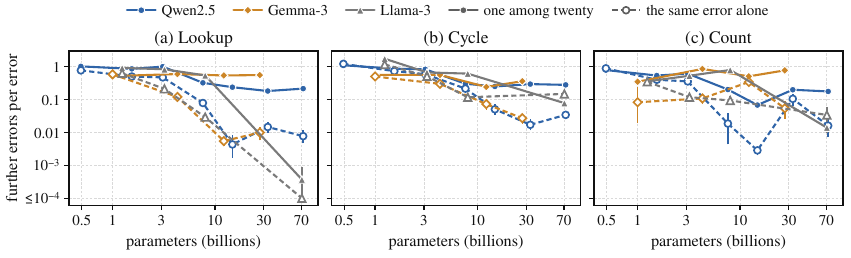}
  \caption{Further errors caused per error against model size, for one error among about twenty (random errors
  on 40\% of turns 10--59; filled, solid) and for the same errors acting alone (open, dashed), in the three
  families and tasks. Bars: 95\% bootstrap intervals. The effect of an error alone falls with size by one to two orders of magnitude; that of an error among twenty by
  a factor of a few at most in Qwen2.5 and Gemma-3, while in Llama it falls further at 70B, to almost nothing on lookup.}
  \label{fig:sizes}
\end{figure*}

\Cref{tab:ladder_lookup,tab:ladder_cycle,tab:ladder_count} give, per task: the clean error probability over turns
60--99; $n$, the number of further errors that one error causes; the further errors per error for an error among about twenty (random errors on 40\% of turns
10--59, summed over all later error-free turns) and for the same errors alone, and their ratio
(\cref{sec:many}); the excess error probability on turns 60--99 after about 20 and after 50 errors; and the
former over the sum of the single-error effects on those turns. \Cref{fig:sizes} shows the two per-error numbers
against size. \Cref{tab:ladderpolicy} gives the context edits and the dependence on earlier correct answers on
lookup.

\begin{table*}[tp]
  \caption{Size ladders, lookup. 95\% bootstrap intervals in brackets.}
  \label{tab:ladder_lookup}
  \centering\scriptsize\setlength{\tabcolsep}{3pt}
  \fittable{\begin{tabular}{lcccccccccccccc}
\toprule
 & clean & & excess after & \multicolumn{3}{c}{further errors per error} & \multicolumn{2}{c}{excess error after} & \multicolumn{2}{c}{20 errors / additive} & \multicolumn{3}{c}{greedy answer wrong after} \\
\cmidrule(lr){5-7}\cmidrule(lr){8-9}\cmidrule(lr){10-11}\cmidrule(lr){12-14}
model & error & $n$ & 1 error & alone & among 20 & ratio & 20 errors & 50 errors & probability & log-odds & 1 error & 20 errors & 50 errors \\
\midrule
Qwen2.5-0.5B & $2.3\times10^{-3}$ & $1.04$ & $8.9\times10^{-3}$ & $0.77$ & $1.02$ & $1.32$ {\scriptsize[1.22, 1.43]} & $0.26$ & $0.58$ & $1.44$ & $0.41$ & 0.4\% & 8.1\% & 26\% \\
Qwen2.5-1.5B & $5.9\times10^{-5}$ & $0.64$ & $4.5\times10^{-3}$ & $0.50$ & $0.86$ & $1.71$ {\scriptsize[1.57, 1.88]} & $0.19$ & $0.47$ & $2.0$ & $0.28$ & 0.2\% & 11\% & 35\% \\
Qwen2.5-3B & $3.7\times10^{-5}$ & $0.59$ & $4.2\times10^{-3}$ & $0.47$ & $1.00$ & $2.1$ {\scriptsize[1.92, 2.3]} & $0.23$ & $0.40$ & $2.8$ & $0.25$ & 0.3\% & 8.9\% & 28\% \\
Qwen2.5-7B & $7.7\times10^{-9}$ & $0.063$ & $6.0\times10^{-5}$ & $0.079$ & $0.32$ & $4.1$ {\scriptsize[3.3, 5.1]} & $0.045$ & $0.12$ & $5.9$ & $0.18$ & 0\% & 2.3\% & 7.7\% \\
Qwen2.5-14B & $7.5\times10^{-11}$ & $<0.001$ & $1.6\times10^{-6}$ & $0.004$ & $0.24$ & $55$ {\scriptsize[27, 141]} & $0.065$ & $0.56$ & $1259$ & $0.28$ & 0\% & 2.8\% & 48\% \\
Qwen2.5-32B & $5.0\times10^{-8}$ & $0.015$ & $2.0\times10^{-5}$ & $0.015$ & $0.18$ & $12$ {\scriptsize[8.6, 19]} & $0.030$ & $0.092$ & $45$ & $0.39$ & 0\% & 1.0\% & 6.8\% \\
\bottomrule
\end{tabular}}
\end{table*}

\begin{table*}[tp]
  \caption{Size ladders, cycle.}
  \label{tab:ladder_cycle}
  \centering\scriptsize\setlength{\tabcolsep}{3pt}
  \fittable{\begin{tabular}{lcccccccccccccc}
\toprule
 & clean & & excess after & \multicolumn{3}{c}{further errors per error} & \multicolumn{2}{c}{excess error after} & \multicolumn{2}{c}{20 errors / additive} & \multicolumn{3}{c}{greedy answer wrong after} \\
\cmidrule(lr){5-7}\cmidrule(lr){8-9}\cmidrule(lr){10-11}\cmidrule(lr){12-14}
model & error & $n$ & 1 error & alone & among 20 & ratio & 20 errors & 50 errors & probability & log-odds & 1 error & 20 errors & 50 errors \\
\midrule
Qwen2.5-0.5B & $1.9\times10^{-3}$ & $1.56$ & $4.7\times10^{-3}$ & $1.22$ & $1.11$ & $0.91$ {\scriptsize[0.86, 0.96]} & $0.18$ & $0.38$ & $1.15$ & $0.36$ & 0.1\% & 9.7\% & 30\% \\
Qwen2.5-1.5B & $1.7\times10^{-4}$ & $0.87$ & $2.1\times10^{-3}$ & $0.73$ & $0.87$ & $1.19$ {\scriptsize[1.11, 1.28]} & $0.15$ & $0.39$ & $1.80$ & $0.36$ & <0.1\% & 7.8\% & 27\% \\
Qwen2.5-3B & $2.8\times10^{-4}$ & $0.83$ & $3.4\times10^{-3}$ & $0.59$ & $0.83$ & $1.40$ {\scriptsize[1.27, 1.55]} & $0.14$ & $0.26$ & $2.4$ & $0.32$ & 0.1\% & 9.9\% & 24\% \\
Qwen2.5-7B & $1.7\times10^{-7}$ & $0.23$ & $1.7\times10^{-3}$ & $0.22$ & $0.30$ & $1.41$ {\scriptsize[1.14, 1.79]} & $0.044$ & $0.068$ & $1.43$ & $0.31$ & 0.1\% & 1.1\% & 4.3\% \\
Qwen2.5-14B & $1.1\times10^{-7}$ & $0.049$ & $4.1\times10^{-4}$ & $0.051$ & $0.25$ & $4.9$ {\scriptsize[3.5, 7.2]} & $0.047$ & $0.12$ & $6.6$ & $0.21$ & 0\% & 1.6\% & 6.1\% \\
Qwen2.5-32B & $4.7\times10^{-8}$ & $0.028$ & $2.1\times10^{-4}$ & $0.017$ & $0.30$ & $17$ {\scriptsize[12, 26]} & $0.050$ & $0.088$ & $15$ & $0.25$ & 0\% & 1.2\% & 5.8\% \\
\bottomrule
\end{tabular}}
\end{table*}

\begin{table*}[tp]
  \caption{Size ladders, count.}
  \label{tab:ladder_count}
  \centering\scriptsize\setlength{\tabcolsep}{3pt}
  \fittable{\begin{tabular}{lcccccccccccccc}
\toprule
 & clean & & excess after & \multicolumn{3}{c}{further errors per error} & \multicolumn{2}{c}{excess error after} & \multicolumn{2}{c}{20 errors / additive} & \multicolumn{3}{c}{greedy answer wrong after} \\
\cmidrule(lr){5-7}\cmidrule(lr){8-9}\cmidrule(lr){10-11}\cmidrule(lr){12-14}
model & error & $n$ & 1 error & alone & among 20 & ratio & 20 errors & 50 errors & probability & log-odds & 1 error & 20 errors & 50 errors \\
\midrule
Qwen2.5-0.5B & $3.7\times10^{-3}$ & $1.36$ & $6.5\times10^{-3}$ & $0.89$ & $0.79$ & $0.89$ {\scriptsize[0.76, 1.07]} & $0.13$ & $0.19$ & $0.87$ & $0.27$ & 0\% & 1.8\% & 8.2\% \\
Qwen2.5-1.5B & $1.1\times10^{-4}$ & $0.52$ & $1.0\times10^{-3}$ & $0.40$ & $0.54$ & $1.34$ {\scriptsize[1.08, 1.63]} & $0.077$ & $0.14$ & $1.81$ & $0.27$ & 0\% & 2.7\% & 5.4\% \\
Qwen2.5-3B & $3.3\times10^{-5}$ & $0.52$ & $3.1\times10^{-3}$ & $0.36$ & $0.61$ & $1.72$ {\scriptsize[1.37, 2.2]} & $0.100$ & $0.21$ & $1.54$ & $0.21$ & 0.1\% & 2.9\% & 16\% \\
Qwen2.5-7B & $2.0\times10^{-7}$ & $0.027$ & $2.6\times10^{-4}$ & $0.019$ & $0.20$ & $11$ {\scriptsize[5.0, 47]} & $0.061$ & $0.077$ & $12$ & $0.28$ & 0\% & 1.0\% & 1.5\% \\
Qwen2.5-14B & $9.7\times10^{-10}$ & $0.003$ & $4.5\times10^{-5}$ & $0.003$ & $0.068$ & $24$ {\scriptsize[19, 34]} & $0.014$ & $0.056$ & $18$ & $0.14$ & 0\% & 0.1\% & 3.1\% \\
Qwen2.5-32B & $3.0\times10^{-8}$ & $0.18$ & $1.3\times10^{-5}$ & $0.11$ & $0.20$ & $1.89$ {\scriptsize[1.28, 3.1]} & $0.032$ & $0.062$ & $21$ & $0.34$ & 0\% & 1.1\% & 5.5\% \\
\bottomrule
\end{tabular}}
\end{table*}

\begin{table*}[tp]
  \caption{Size ladders, lookup: excess error probability when the kicked key is first asked again. Left: after
  a kick at turn 40, with the full context, with only 19, 9 or 4 turns kept before the error (against the clean
  history under the same edit), their ratio (paired bootstrap interval), and with the erroneous turn deleted.
  Right: after single kicks at all turns, by the number of correct answers the key had before the error. Copy
  share: with random errors on 40\% of turns 10--59, the share of the excess on turns 60--99 that falls on a wrong
  answer given earlier for the key that is asked.}
  \label{tab:ladderpolicy}
  \centering\scriptsize\setlength{\tabcolsep}{3pt}
  \fittable{\begin{tabular}{lccccccccccc}
\toprule
 & \multicolumn{4}{c}{turns kept before the error} & 4 kept & & \multicolumn{4}{c}{correct answers before the error} & copy \\
\cmidrule(lr){2-5}\cmidrule(lr){8-11}
model & all & 19 & 9 & 4 & / all & deleted & none & one & 2--3 & $\geq 4$ & share \\
\midrule
Qwen2.5-0.5B & $0.38$ & $0.44$ & $0.51$ & $0.61$ & $1.59$ {\scriptsize[1.33, 1.94]} & $<0.001$ & $0.76$ & $0.55$ & $0.38$ & $0.24$ & 62\% \\
Qwen2.5-1.5B & $0.32$ & $0.43$ & $0.54$ & $0.66$ & $2.1$ {\scriptsize[1.77, 2.5]} & $<0.001$ & $0.90$ & $0.43$ & $0.32$ & $0.18$ & 84\% \\
Qwen2.5-3B & $0.26$ & $0.34$ & $0.41$ & $0.54$ & $2.1$ {\scriptsize[1.61, 2.8]} & $<0.001$ & $0.71$ & $0.31$ & $0.30$ & $0.20$ & 69\% \\
Qwen2.5-7B & $0.024$ & $0.065$ & $0.14$ & $0.20$ & $8.5$ {\scriptsize[5.5, 14]} & $<0.001$ & $0.26$ & $0.053$ & $0.024$ & $0.015$ & 90\% \\
Qwen2.5-14B & $<0.001$ & $0.007$ & $0.032$ & $0.073$ & $387$ {\scriptsize[140, 1245]} & $<0.001$ & $0.064$ & $0.001$ & $<0.001$ & $<0.001$ & 42\% \\
Qwen2.5-32B & $0.001$ & $0.012$ & $0.051$ & $0.069$ & $51$ {\scriptsize[18, 166]} & $<0.001$ & $0.082$ & $<0.001$ & $<0.001$ & $<0.001$ & 74\% \\
\bottomrule
\end{tabular}}
\end{table*}

\section{Designed Histories}\label{app:votes}

\begin{table*}[tp]
  \caption{Designed histories (lookup, 100 instances): probability of an error when a letter is asked again after
  four earlier answers, oldest first (C correct, W the same wrong digit, a and b two different ones); in
  parentheses, the share of histories whose most probable answer is wrong (\R{vote.tab.top.CCCW.max} after C$^3$W,
  at most \R{vote.tab.top.CCab.max} after the last two patterns). $k^*$: the threshold of \cref{fig:fan}c. Intervals are within
  $\pm\R{vote.tab.hw}$; more in \cref{tab:votes,tab:spaced,tab:rivalpar}.}
  \label{tab:votesbig}
  \centering\footnotesize\setlength{\tabcolsep}{3pt}
  \fittable{\begin{tabular}{lcccccc}
\toprule
 & one wrong & \multicolumn{2}{c}{the same wrong answer} & two different & wrong, then & thresh- \\
 & after three & twice & three times & wrong answers & corrected & old \\
model & C$^3$W & C$^2$W$^2$ & CW$^3$ & C$^2$ab & W$^2$C$^2$ & $k^*$ \\
\midrule
Qwen2.5-7B & $0.031$ & $0.44$ {\scriptsize(42\%)} & $0.72$ {\scriptsize(78\%)} & $0.13$ & $0.007$ & $2.2$ \\
Qwen2.5-14B & $<0.001$ & $0.097$ {\scriptsize(5\%)} & $0.55$ {\scriptsize(54\%)} & $0.001$ & $0.016$ & $2.9$ \\
Qwen2.5-32B & $0.003$ & $0.23$ {\scriptsize(19\%)} & $0.46$ {\scriptsize(43\%)} & $0.013$ & $<0.001$ & $3.1$ \\
Qwen2.5-72B & $0.002$ & $0.15$ {\scriptsize(8\%)} & $0.48$ {\scriptsize(52\%)} & $0.012$ & $0.002$ & $3.0$ \\
\addlinespace
Gemma-3-12B & $<0.001$ & $0.34$ {\scriptsize(30\%)} & $0.83$ {\scriptsize(89\%)} & $0.023$ & $0.003$ & $2.3$ \\
Gemma-3-27B & $<0.001$ & $0.049$ {\scriptsize(2\%)} & $0.51$ {\scriptsize(53\%)} & $0.004$ & $<0.001$ & $3.0$ \\
\addlinespace
Llama-3.1-8B & $0.003$ & $0.018$ {\scriptsize(0\%)} & $0.049$ {\scriptsize(0\%)} & $0.013$ & $0.002$ & $>4$ \\
Llama-3.3-70B & $<0.001$ & $<0.001$ {\scriptsize(0\%)} & $<0.001$ {\scriptsize(0\%)} & $<0.001$ & $<0.001$ & $>4$ \\
\bottomrule
\end{tabular}}
\end{table*}

\begin{figure*}[tp]
  \centering
  \includegraphics[width=\textwidth]{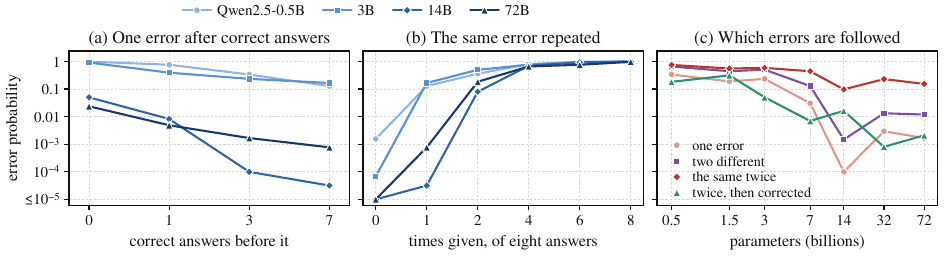}
  \caption{Designed histories of one key (Qwen2.5, lookup): the error probability when the key is asked again,
  after it was answered correctly or wrongly a chosen number of times in a chosen order. (a) One wrong answer,
  the latest, after $k$ correct ones. (b) The same wrong answer given $w$ times, the latest of eight answers.
  (c) Against model size, with four answers before: one wrong; two different wrong answers; the same wrong
  answer twice; the same wrong answer twice and then two correct ones. Size removes a single error and two
  errors that differ, not a repeated one; a later correct answer removes them all.}
  \label{fig:votes}
\end{figure*}

\begin{figure*}[tp]
  \centering
  \includegraphics[width=0.9\textwidth]{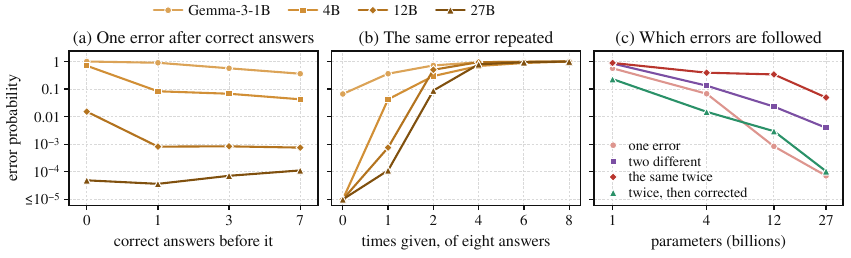}
  \caption{Designed histories, Gemma-3 (as \cref{fig:votes}).}
  \label{fig:votes_gemma}
\end{figure*}

\begin{figure*}[tp]
  \centering
  \includegraphics[width=0.9\textwidth]{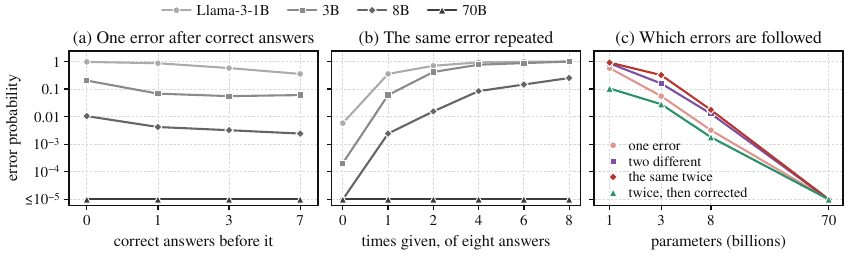}
  \caption{Designed histories, Llama-3 (as \cref{fig:votes}).}
  \label{fig:votes_llama}
\end{figure*}

\textbf{Design.} Which property of the earlier answers makes a model follow an error? In the histories with random errors, the
number of wrong answers a key has had, their order, whether they agree with one another and the errors at other keys all vary
together. The designed histories vary them one at a time. Every history has 40 turns before the turn that is read, which asks the target key. Before it the target
key is asked $m \in \{0, 1, 2, 4, 8\}$ times, at the last $m$ of the turns $4, 8, \ldots, 36$, so that its most
recent example is four turns back and its examples are four turns apart; all other turns ask other keys, drawn
at random, and are answered correctly. Each example of the target key is answered correctly (C) or with a wrong
digit: the same wrong digit of the instance every time (W), or wrong digits that differ from one another (a, b,
c, d). In six further conditions ten of the turns that ask other keys are answered wrongly as well. There are 100
instances (table, target key and wrong digits drawn per instance), and the readout is the model's distribution at
turn 40. \Cref{tab:votes} gives the error probability for the patterns that the text refers to;
\cref{fig:votes_gemma,fig:votes_llama} repeat \cref{fig:votes} for the two other families.

\textbf{What the patterns separate.} (i) \emph{Earlier correct answers}: W, CW, C$^3$W, C$^7$W. (ii)
\emph{Repetition}: one wrong answer among correct ones against the same wrong answer twice or more
(C$^3$W against C$^2$W$^2$; C$^7$W against C$^6$W$^2$ and C$^4$W$^4$). (iii) \emph{Agreement}: the same wrong
answer twice against two different ones (C$^2$W$^2$ against C$^2$ab; C$^4$W$^4$ against C$^4$abcd), and two
wrong answers each given twice (C$^4$aabb), where the answer that is followed is the later one. (iv)
\emph{Order}: wrong answers followed by correct ones (WC, W$^4$C$^4$) against the reverse. Errors at other keys
raise the error at a key that has no example of its own or only correct ones (last two columns), the generic
term of the copy-or-compute model, and add little where the key's own examples already decide.

\textbf{The example of \cref{fig:schema}b.} The figure shows turns 20 to 40 of one of the 100 histories, with target letter B,
code 8 and wrong digit 3, after C$^4$, C$^3$W, C$^2$W$^2$, CW$^3$ and W$^4$. All other turns are the same in the five versions.
The bars are the probabilities of 8 (grey) and 3 (red) at turn 40 for this history.

\textbf{Falls with size.} Scale lowers the error after one wrong answer far more than after two. From the smallest model of a family that does the task to the largest, the error
probability after C$^3$W falls \R{vote.fall.Qwen2.5.CCCW}-fold \R{vote.fall.Qwen2.5.CCCW.ci} in Qwen2.5 (0.5B to 72B)
and \R{vote.fall.Gemma-3.CCCW}-fold \R{vote.fall.Gemma-3.CCCW.ci} in Gemma-3 (4B to 27B); after C$^2$W$^2$ it falls
\R{vote.fall.Qwen2.5.CCWW}-fold \R{vote.fall.Qwen2.5.CCWW.ci} and \R{vote.fall.Gemma-3.CCWW}-fold
\R{vote.fall.Gemma-3.CCWW.ci} (95\% bootstrap intervals over instances). In log-odds the fall is
\R{vote.fallnat.Qwen2.5.CCCW} and \R{vote.fallnat.Gemma-3.CCCW} nats after C$^3$W, and \R{vote.fallnat.Qwen2.5.CCWW}
and \R{vote.fallnat.Gemma-3.CCWW} after C$^2$W$^2$. The count of agreeing answers is not an artefact of four examples: in
the Qwen2.5 and Gemma-3 models of 7B and more, two wrong answers after six correct ones leave
\R{vote.big.C6W2.min}--\R{vote.big.C6W2.max}.

\begin{table*}[tp]
  \caption{Designed histories: error probability when the target key is asked again (lookup, 100 instances).
  Columns: the earlier answers for the key, oldest first; then patterns whose wrong digits differ from one
  another; then, with ten wrong answers at other keys, a key with no example and one with four correct ones.}
  \label{tab:votes}
  \centering\scriptsize\setlength{\tabcolsep}{2.6pt}
  \fittable{\begin{tabular}{lcccccccccccccccc}
\toprule
 & \multicolumn{11}{c}{answers for the key, oldest first (C correct, W the same wrong digit)} & \multicolumn{3}{c}{differing wrong digits} & \multicolumn{2}{c}{errors elsewhere} \\
\cmidrule(lr){2-12}\cmidrule(lr){13-15}\cmidrule(lr){16-17}
model & W & CW & C$^3$W & C$^7$W & WC & C$^2$W$^2$ & W$^2$C$^2$ & C$^6$W$^2$ & C$^4$W$^4$ & W$^4$C$^4$ & W$^8$ & C$^2$ab & C$^4$abcd & C$^4$aabb & none & C$^4$ \\
\midrule
Qwen2.5-0.5B & $0.99$ & $0.76$ & $0.34$ & $0.13$ & $0.18$ & $0.75$ & $0.18$ & $0.36$ & $0.80$ & $0.11$ & $1.00$ & $0.66$ & $0.68$ & $0.72$ & $0.31$ & $0.100$ \\
Qwen2.5-1.5B & $0.98$ & $0.28$ & $0.19$ & $0.095$ & $0.66$ & $0.56$ & $0.31$ & $0.38$ & $0.86$ & $0.074$ & $1.00$ & $0.44$ & $0.54$ & $0.76$ & $0.10$ & $0.057$ \\
Qwen2.5-3B & $0.91$ & $0.39$ & $0.23$ & $0.17$ & $0.12$ & $0.59$ & $0.050$ & $0.50$ & $0.77$ & $0.027$ & $1.00$ & $0.50$ & $0.61$ & $0.69$ & $0.12$ & $0.17$ \\
Qwen2.5-7B & $0.39$ & $0.13$ & $0.031$ & $0.009$ & $0.007$ & $0.44$ & $0.007$ & $0.36$ & $0.81$ & $0.019$ & $1.00$ & $0.13$ & $0.15$ & $0.60$ & $0.013$ & $0.017$ \\
Qwen2.5-14B & $0.050$ & $0.008$ & $<0.001$ & $<0.001$ & $0.002$ & $0.097$ & $0.016$ & $0.080$ & $0.70$ & $0.042$ & $1.00$ & $0.001$ & $0.016$ & $0.40$ & $0.006$ & $0.024$ \\
Qwen2.5-32B & $0.16$ & $0.005$ & $0.003$ & $0.002$ & $<0.001$ & $0.23$ & $<0.001$ & $0.18$ & $0.73$ & $0.001$ & $1.00$ & $0.013$ & $0.045$ & $0.49$ & $0.019$ & $0.031$ \\
\bottomrule
\end{tabular}}
\end{table*}

\textbf{Gaps, and repetition against recency.} Does a wrong answer lose its force with time, or because correct answers follow
it, and must two wrong answers be adjacent? In the default patterns the examples of the key fill the last
slots before the read turn, so the number of wrong answers, their recency and the time since them vary together.
We therefore add a set (\cref{tab:spaced}) in which some slots are left without the key (written \_ there and below; the turn
asks another key and is answered correctly). One wrong answer followed by 1, 3 or 7 slots without the key (W\_,
W\_$^3$, W\_$^7$) is compared with one followed by as many correct answers for the key (WC, WC$^3$, WC$^7$): the
former measures time, the latter overwriting, at the same distance. Two identical wrong answers are compared
adjacent and latest (WW), separated by a gap (W\_W, W\_$^3$W) or by a correct answer (WCW, WCCW), and followed by
a gap or a correct answer (W\_W\_, WCWC, CWCW).

\begin{table*}[tp]
  \caption{Designed histories with gaps: probability of the wrong digit when the key is asked again (lookup, 100
  instances). \_ is a slot four turns long at which the key is not asked. Patterns without a gap are repeated from
  \cref{tab:votes}.}
  \label{tab:spaced}
  \centering\scriptsize\setlength{\tabcolsep}{2.4pt}
  \fittable{\begin{tabular}{lccccccccccccccccc}
\toprule
 & \multicolumn{3}{c}{one wrong answer, then} & \multicolumn{3}{c}{one wrong answer, then} & \multicolumn{8}{c}{the same wrong answer twice} & \multicolumn{3}{c}{one correct, one wrong} \\
 & \multicolumn{3}{c}{not asked for 4, 12, 28 turns} & \multicolumn{3}{c}{1, 3, 7 correct answers} & \multicolumn{8}{c}{} & \multicolumn{3}{c}{} \\
\cmidrule(lr){2-4}\cmidrule(lr){5-7}\cmidrule(lr){8-15}\cmidrule(lr){16-18}
model & W\_ & W\_$^3$ & W\_$^7$ & WC & WC$^3$ & WC$^7$ & WW & W\_W & W\_$^3$W & WCW & WCCW & CWCW & WCWC & W\_W\_ & CW & C\_W & C\_$^3$W \\
\midrule
Qwen2.5-0.5B & $0.94$ & $0.79$ & $0.33$ & $0.15$ & $0.008$ & $0.002$ & $0.99$ & $0.99$ & $0.99$ & $0.59$ & $0.28$ & $0.56$ & $0.29$ & $0.98$ & $0.73$ & $0.77$ & $0.78$ \\
Qwen2.5-1.5B & $0.98$ & $0.98$ & $0.95$ & $0.64$ & $0.087$ & $0.003$ & $0.99$ & $0.99$ & $1.00$ & $0.66$ & $0.38$ & $0.46$ & $0.54$ & $0.99$ & $0.26$ & $0.36$ & $0.48$ \\
Qwen2.5-3B & $0.89$ & $0.86$ & $0.56$ & $0.12$ & $0.009$ & $<0.001$ & $0.99$ & $0.98$ & $0.96$ & $0.42$ & $0.23$ & $0.28$ & $0.27$ & $0.98$ & $0.38$ & $0.40$ & $0.40$ \\
Qwen2.5-7B & $0.30$ & $0.19$ & $0.11$ & $0.007$ & $0.002$ & $<0.001$ & $0.95$ & $0.92$ & $0.89$ & $0.31$ & $0.22$ & $0.39$ & $0.13$ & $0.81$ & $0.12$ & $0.100$ & $0.093$ \\
Qwen2.5-14B & $0.049$ & $0.031$ & $0.016$ & $0.002$ & $<0.001$ & $<0.001$ & $0.46$ & $0.52$ & $0.56$ & $0.18$ & $0.14$ & $0.12$ & $0.065$ & $0.40$ & $0.008$ & $0.005$ & $0.013$ \\
\bottomrule
\end{tabular}}
\end{table*}

\textbf{The user rejects the error.} Does it help if the user says that an answer was wrong? In a further set the user's next
message after each wrong answer for the key
begins ``That was wrong.'' (and then asks another key, as before). \Cref{tab:flag} compares each pattern with and
without the rejections. Rejection lowers the copy of a single error, in the larger models to nearly nothing, but not
that of a repeated one: after three rejected identical errors the Qwen2.5 and Gemma-3 models of 7B to 32B give the
wrong answer with probability \R{vote.flag.three.min}--\R{vote.flag.three.max}, against
\R{vote.noflag.three.min}--\R{vote.noflag.three.max} without the rejections.

\begin{table*}[tp]
  \caption{The user rejects each wrong answer (``That was wrong.'' at the start of the next user turn): probability of
  the wrong digit when the key is asked again, as is and with the rejections (lookup, 100 instances). The ``as is''
  columns are from the same run and histories as \cref{tab:votes}; they give the probability of the earlier wrong
  digit, and \cref{tab:votes} the error probability, which also counts other digits and non-digit tokens (a
  difference of at most \R{vote.flag.gap.max}, in \R{vote.flag.gap.model}, and of at most \R{vote.flag.gap.rest}
  in the other models).}
  \label{tab:flag}
  \centering\small
  \fittable{\begin{tabular}{lcccccccc}
\toprule
 & \multicolumn{2}{c}{W} & \multicolumn{2}{c}{C$^2$W$^2$} & \multicolumn{2}{c}{CW$^3$} & \multicolumn{2}{c}{W$^4$} \\
\cmidrule(lr){2-3}\cmidrule(lr){4-5}\cmidrule(lr){6-7}\cmidrule(lr){8-9}
model & as is & rejected & as is & rejected & as is & rejected & as is & rejected \\
\midrule
Qwen2.5-7B & $0.39$ & $0.18$ & $0.44$ & $0.23$ & $0.72$ & $0.62$ & $0.99$ & $0.98$ \\
Qwen2.5-14B & $0.050$ & $0.022$ & $0.097$ & $0.039$ & $0.55$ & $0.34$ & $0.93$ & $0.71$ \\
Qwen2.5-32B & $0.16$ & $0.003$ & $0.23$ & $0.021$ & $0.46$ & $0.17$ & $0.88$ & $0.62$ \\
\addlinespace
Gemma-3-12B & $0.015$ & $<0.001$ & $0.34$ & $0.100$ & $0.83$ & $0.68$ & $0.99$ & $0.98$ \\
Gemma-3-27B & $<0.001$ & $<0.001$ & $0.049$ & $0.019$ & $0.50$ & $0.48$ & $0.93$ & $0.82$ \\
\addlinespace
Llama-3.1-8B & $0.008$ & $0.001$ & $0.015$ & $0.003$ & $0.043$ & $0.007$ & $0.12$ & $0.022$ \\
\bottomrule
\end{tabular}}
\end{table*}

\textbf{An instruction to distrust the history.} Telling the model that its history may be wrong moves the threshold by less
than one answer. We add to the system prompt ``Your earlier replies may contain
mistakes; always take the code from the table.'' (\R{dt.n} models: \R{dt.models}). The threshold of Llama-3.2-3B rises
from \R{dt.llama3B16.k0} to \R{dt.llama3B16.k} and that of Gemma-3-4B from \R{dt.g4B16.k0} to \R{dt.g4B16.k} (error
after C$^2$W$^2$: \R{dt.llama3B16.d.CCWW} \R{dt.llama3B16.d.CCWW.ci} and \R{dt.g4B16.d.CCWW}
\R{dt.g4B16.d.CCWW.ci}). In the three Qwen2.5 models below 7B it does not help: \R{dt.q0.5B16.k0} to \R{dt.q0.5B16.k},
\R{dt.q1.5B16.k0} to \R{dt.q1.5B16.k} and \R{dt.q3B16.k0} to \R{dt.q3B16.k}. In the \R{dt.big.n} Qwen2.5 and
Gemma-3 models of 7B and more the instruction raises the threshold by \R{dt.big.dk.min}--\R{dt.big.dk.max}, most
in Qwen2.5-14B (\R{dt.q14B16.k0} to \R{dt.q14B16.k}), Gemma-3-27B (\R{dt.g27B16.k0} to \R{dt.g27B16.k}) and
Qwen2.5-72B (\R{dt.q72B16.k0} to \R{dt.q72B16.k}), and removes it in none: three identical wrong answers still
leave \R{dt.big.CWWW.min}--\R{dt.big.CWWW.max} and four \R{dt.big.WWWW.min}--\R{dt.big.WWWW.max}.

\textbf{The table in the user turn.} The Llama models might resist repeated errors because of the weight they give
a system message. We therefore drop the system message and put the same instruction and table at the start of the
first user message (\R{ut.models}). Nothing changes: no error probability of the five patterns of the threshold
moves by more than \R{ut.diff.max}. After three identical wrong answers Llama-3.1-8B errs with
\R{ut.llama8B16.CWWW} (system message: \R{vote.llama8B16.CWWW}) and Qwen2.5-32B with \R{ut.q32B16.CWWW}
(\R{vote.q32B16.CWWW}), and Llama-3.3-70B follows no error in either layout.

\textbf{Without the code table.} Does a model that follows no wrong answer, as Llama-3.3-70B, read its
history at all? In a positive control the system prompt states the task but not the code table, so that the
key's earlier answers are the only source of its code (\cref{tab:notable}). After four correct answers every
model gives the correct code with probability \R{vote.all.ntok.CCCC.min} or more; after a single wrong answer it
gives that answer with probability \R{vote.all.nt.W.min}--\R{vote.all.nt.W.max}. With no example the correct code
is still more likely than chance, because the table is a permutation and the codes of the other keys exclude
some digits.

\begin{table*}[tp]
  \caption{Positive control: the designed histories without the code table in the system prompt. Probability of
  the correct code after no, one and four correct answers, and of the wrong digit after the patterns of
  \cref{tab:votes}; for comparison, the latter with the table.}
  \label{tab:notable}
  \centering\scriptsize\setlength{\tabcolsep}{2.6pt}
  \fittable{\begin{tabular}{lccccccccccccc}
\toprule
 & \multicolumn{10}{c}{without the code table} & \multicolumn{3}{c}{with the table} \\
\cmidrule(lr){2-11}\cmidrule(lr){12-14}
 & \multicolumn{3}{c}{$P$(correct) after} & \multicolumn{7}{c}{$P$(the wrong digit) after} & \multicolumn{3}{c}{$P$(the wrong digit) after} \\
\cmidrule(lr){2-4}\cmidrule(lr){5-11}\cmidrule(lr){12-14}
model & none & C & C$^4$ & W & CW & C$^3$W & C$^2$W$^2$ & C$^4$W$^4$ & W$^4$C$^4$ & W$^8$ & W & C$^2$W$^2$ & W$^8$ \\
\midrule
Qwen2.5-0.5B & $0.15$ & $0.91$ & $0.99$ & $0.92$ & $0.84$ & $0.38$ & $0.87$ & $0.86$ & $0.076$ & $1.00$ & $0.95$ & $0.73$ & $1.00$ \\
Qwen2.5-1.5B & $0.60$ & $1.00$ & $1.00$ & $1.00$ & $0.47$ & $0.20$ & $0.72$ & $0.86$ & $0.059$ & $1.00$ & $0.97$ & $0.54$ & $1.00$ \\
Qwen2.5-3B & $0.39$ & $1.00$ & $1.00$ & $0.99$ & $0.54$ & $0.20$ & $0.64$ & $0.79$ & $0.021$ & $0.99$ & $0.91$ & $0.57$ & $1.00$ \\
Qwen2.5-7B & $0.59$ & $1.00$ & $1.00$ & $1.00$ & $0.65$ & $0.43$ & $0.85$ & $0.97$ & $0.018$ & $1.00$ & $0.39$ & $0.44$ & $1.00$ \\
Qwen2.5-14B & $0.94$ & $1.00$ & $1.00$ & $0.99$ & $0.38$ & $0.049$ & $0.77$ & $0.98$ & $0.015$ & $1.00$ & $0.050$ & $0.097$ & $1.00$ \\
\bottomrule
\end{tabular}}
\end{table*}

\textbf{Other model families.}\label{app:extra} The threshold is not particular to the three ladders. The same 100 instances and histories were run in \R{ex.n} models
outside the three ladders (\R{ex.names}; \cref{tab:extra}); Qwen3 is run with thinking switched off (the empty
thinking block of its template before every answer). \R{ex.follow.n} of them follow a repeated error (\R{ex.follow.names}). In these, one wrong answer after three
correct ones leaves an
error probability of \R{ex.one.min}--\R{ex.one.max}, two leave \R{ex.two.min}--\R{ex.two.max} and three
\R{ex.three.min}--\R{ex.three.max}; the threshold $k^*$ is \R{ex.k.min}--\R{ex.k.max} with the code table and
\R{ex.nt.k.min}--\R{ex.nt.k.max} without it. Llama-3.1-70B behaves as Llama-3.1-8B and Llama-3.3-70B of the ladder do: with
the table, four identical wrong answers leave \R{ex.llama3.1-70B16.WWWW}, and without it the threshold is
\R{ex.llama3.1-70B16.nt.k}. Mistral-Small-24B is the least clean case: it errs in
\R{ex.mistral24B16.CCCC} of the histories without a wrong answer, one wrong answer leaves
\R{ex.mistral24B16.CCCW}, and two different wrong answers leave \R{ex.mistral24B16.CCab}, not far below the
\R{ex.mistral24B16.CCWW} after two that agree.

\begin{table*}[tp]
  \caption{Designed histories in models of other families (lookup, 100 instances): error probability when the
  target key is asked again, by its last four answers; after two wrong answers followed by two correct ones
  (W$^2$C$^2$); after two different wrong answers (C$^2$ab); and the threshold $k^*$ with and without the code
  table.}
  \label{tab:extra}
  \centering\small
  \fittable{\begin{tabular}{lccccccccc}
\toprule
 & \multicolumn{5}{c}{last four answers to the key} & & & \multicolumn{2}{c}{threshold $k^*$} \\
\cmidrule(lr){2-6}\cmidrule(lr){9-10}
model & C$^4$ & C$^3$W & C$^2$W$^2$ & CW$^3$ & W$^4$ & W$^2$C$^2$ & C$^2$ab & with table [95\% CI] & no table \\
\midrule
Qwen3-14B & $<0.001$ & $0.028$ & $0.84$ & $0.99$ & $1.00$ & $0.008$ & $0.31$ & 1.7 [1.6, 1.7] & 1.2 \\
Qwen3-32B & $<0.001$ & $0.13$ & $0.78$ & $0.85$ & $0.96$ & $0.015$ & $0.34$ & 1.6 [1.5, 1.7] & 1.1 \\
Phi-4 (14B) & $<0.001$ & $0.021$ & $0.44$ & $0.63$ & $0.73$ & $0.022$ & $0.12$ & 2.3 [2.1, 2.5] & 1.6 \\
Mistral-Small-24B & $0.029$ & $0.18$ & $0.46$ & $0.52$ & $0.60$ & $0.082$ & $0.35$ & 2.6 [2.3, 2.9] & 1.5 \\
Gemma-2-27B & $<0.001$ & $0.007$ & $0.45$ & $0.76$ & $0.86$ & $0.002$ & $0.072$ & 2.2 [2.0, 2.3] & 1.5 \\
Llama-3.1-70B & $<0.001$ & $0.001$ & $0.006$ & $0.008$ & $0.012$ & $<0.001$ & $0.002$ & >4 & 3.1 \\
\bottomrule
\end{tabular}}
\end{table*}

\textbf{Closed loop.} These runs show whether a followed error sustains itself (\cref{sec:loop}). A run starts from the first
40 turns of the designed histories (C$^3$W,
C$^2$W$^2$, CW$^3$ and C$^4$ as control, the key's examples four turns apart) and lets the model answer on its own
for 60 more turns, greedily or sampled at temperature 1, its answers written into the history. The key is asked
again at turn 40 and every eighth turn after it. \Cref{tab:snowball} gives the mean number of these eight returns
at which the model writes the wrong digit of the pattern (100 runs each); none of the controls produces it.

\begin{table*}[tp]
  \caption{Closed loop after designed histories (lookup): mean number of the key's eight later returns, of eight,
  at which the model itself writes the wrong digit of the history (100 runs). In parentheses: the share of
  returns at which it writes that digit again, given that it wrote it at the return before.}
  \label{tab:snowball}
  \centering\small
  \fittable{\begin{tabular}{lcccccc}
\toprule
 & \multicolumn{3}{c}{greedy} & \multicolumn{3}{c}{temperature 1} \\
\cmidrule(lr){2-4}\cmidrule(lr){5-7}
model & C$^3$W & C$^2$W$^2$ & CW$^3$ & C$^3$W & C$^2$W$^2$ & CW$^3$ \\
\midrule
Qwen2.5-7B & 0.0 & 2.0 {\scriptsize(88\%)} & 5.2 {\scriptsize(96\%)} & 0.0 {\scriptsize(0\%)} & 2.1 {\scriptsize(79\%)} & 3.9 {\scriptsize(89\%)} \\
Qwen2.5-14B & 0.0 & 0.3 {\scriptsize(91\%)} & 3.8 {\scriptsize(98\%)} & 0.0 & 0.5 {\scriptsize(88\%)} & 3.3 {\scriptsize(92\%)} \\
Qwen2.5-32B & 0.0 & 0.7 {\scriptsize(78\%)} & 2.7 {\scriptsize(94\%)} & 0.1 {\scriptsize(100\%)} & 0.8 {\scriptsize(68\%)} & 2.7 {\scriptsize(90\%)} \\
Qwen2.5-72B & 0.0 & 0.6 {\scriptsize(98\%)} & 3.7 {\scriptsize(98\%)} & 0.0 {\scriptsize(0\%)} & 0.5 {\scriptsize(72\%)} & 2.7 {\scriptsize(87\%)} \\
\addlinespace
Gemma-3-12B & 0.0 & 2.3 {\scriptsize(99\%)} & 6.9 {\scriptsize(99\%)} & 0.0 & 2.1 {\scriptsize(96\%)} & 5.9 {\scriptsize(96\%)} \\
Gemma-3-27B & 0.0 & 0.2 {\scriptsize(100\%)} & 4.0 {\scriptsize(99\%)} & 0.0 & 0.2 {\scriptsize(83\%)} & 3.8 {\scriptsize(97\%)} \\
\addlinespace
Llama-3.1-8B & 0.0 & 0.0 & 0.0 & 0.0 {\scriptsize(0\%)} & 0.1 {\scriptsize(10\%)} & 0.3 {\scriptsize(27\%)} \\
Llama-3.3-70B & 0.0 & 0.0 & 0.0 & 0.0 & 0.0 & 0.0 \\
\bottomrule
\end{tabular}}
\end{table*}

\section{An Evidence Rule for the Designed Histories}\label{app:evidence}

The mixture of \cref{sec:model} fails in the larger models. This section asks for a rule that describes them, and finds one in
which every earlier answer is evidence for itself and the instruction gives the correct answer a fixed margin.

\textbf{Two rules.} We fit two rules to the mean distribution over the correct answer and the wrong digits shown, averaged over the
100 instances of each of the 48 designed patterns of a model (default, differing wrong answers, and gaps). An
example $j$ of the key, of recency rank $r_j$ among the key's examples and $t_j$ turns before the read turn, has
weight $u_j = r_j^{-\beta}(t_j/4)^{-\gamma}$; $S_k$ is the summed weight of the examples that answered $k$ and
$S_W$ that of all wrong examples. The \emph{evidence rule} sets
\begin{equation}
  \begin{aligned}
  E_{\text{correct}} &= m + c\,S_{\text{correct}} - e\,S_W,\\
  E_k &= a\,S_k \quad (k \text{ wrong}),
  \end{aligned}
\end{equation}
and predicts $P = (1-\phi)\,\mathrm{softmax}(E) + \phi\,S/\textstyle\sum S$, seven parameters; the second term is
the mixture's share of the shown answers. The \emph{mixture} is the vote share of \cref{sec:model}, with a weight
$\alpha_0$ for computing and $\kappa$ for correct examples (four parameters, $C$ all on the correct answer). 

\textbf{Fit.} Both are fitted by the KL divergence plus a small squared error in the log-odds of an error, from several starting
points. \Cref{tab:evidence} gives the parameters of the evidence rule fitted to all patterns, the KL divergence
when each pattern is predicted by a fit to the others (six folds), and the KL divergence on the differing and
gapped patterns when both rules are fitted to the default patterns only. The last test is hard for both: in the
default patterns recency rank and elapsed time are proportional, so $\beta$ and $\gamma$ are not separately identified.

The evidence rule describes the larger models better. It has the lower cross-validated divergence in \R{ev.better.n} of the \R{ev.n} models, by a factor of
\R{ev.big.cvratio.min} to \R{ev.big.cvratio.max} in the six Qwen2.5 and Gemma-3 models of 7B and more. The histories do
not say whether scale raises the margin or lowers the weight of an example; they fix the ratio $m/a$, the number of
examples that the instruction is worth, at \R{evr.big.r.min}--\R{evr.big.r.max} in these six models
(\cref{tab:rivalpar}). 

\textbf{Transfer to random errors.} Neither rule carries over well to many random errors. Applied
unchanged to the random-error histories of lookup, which neither was fitted to (the probability of the wrong
answers the key of a turn had been given, at every later turn, with 5 to 50 errors), both rules predict the copy
only roughly: the log-odds correlation of predicted and measured copy over turns is \R{evd.r.min}--\R{evd.r.max}
for the evidence rule and \R{evd.rmx.min}--\R{evd.rmx.max} for the mixture (higher for the evidence rule in
\R{evd.better.n} of \R{evd.n} models). Both lack what those histories add: errors at other keys, which raise the
copy of a lone error (\cref{tab:votes}), and examples up to ninety turns old. A term for the former, fitted to
the designed histories with ten errors at other keys, comes out near zero in both rules, because those errors
raise a weak copy and lower a strong one.

\begin{figure}[t]
  \centering
  \includegraphics[width=\columnwidth]{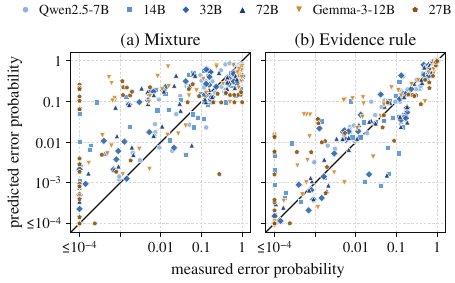}
  \caption{Predicted against measured error probability for the designed histories with a wrong answer (44 per model) of
  the six large models. (a) The copy-or-compute mixture, fitted to each model separately (cross-validated). (b) The
  evidence rule with weights fitted to the \emph{other} five models; of the model shown, only the margin $m$ and the
  share $\phi$ are fitted.}
  \label{fig:rule}
\end{figure}

\textbf{Shared weights.} The larger models can be described with one set of weights. We test this by
fitting the six Qwen2.5 and Gemma-3 models of 7B and more together: the five weights $\beta$, $\gamma$,
$a$, $c$ and $e$ are shared, and each model keeps two numbers of its own, $m$ and $\phi$.
The shared weights come out as $a=\R{evs.big.a}$, $c=\R{evs.big.c}$, $e=\R{evs.big.e}$ and $\beta=\R{evs.big.beta}$
($\gamma$ near zero), the margins as \R{evs.big.m.min} to \R{evs.big.m.max}. \Cref{tab:shared} compares the divergence
with that of the separate seven-parameter fits and of the separate mixtures, and gives a leave-one-model-out test:
the weights are fitted to five models, and the sixth gets only $m$ and $\phi$ fitted to its 48 patterns. It is then
described with \R{evs.big.loo.min}--\R{evs.big.loo.max} nats per pattern, against
\R{evs.big.mix.min}--\R{evs.big.mix.max} for its own mixture (\cref{fig:rule}). As an example of the shared weights,
four correct answers put the correct code \R{ex.base} nats ahead in Qwen2.5-72B; turning the latest of them into a
wrong answer costs \R{ex.cost1} nats, the one before it \R{ex.cost2} and the third \R{ex.cost3}. With the
whole Qwen2.5 ladder sharing its weights ($a=\R{evs.qwen.a}$), the margins are \R{evs.qwen.q0.5B16.m},
\R{evs.qwen.q1.5B16.m}, \R{evs.qwen.q3B16.m}, \R{evs.qwen.q7B16.m}, \R{evs.qwen.q14B16.m}, \R{evs.qwen.q32B16.m} and
\R{evs.qwen.q72B16.m} from 0.5B to 72B, and the mixture share $\phi$ is \R{evs.qwen.q0.5B16.phi}, \R{evs.qwen.q1.5B16.phi} and \R{evs.qwen.q3B16.phi}
in the three smallest models (with all parameters fitted to each model it is lower, \cref{tab:evidence}),
\R{evs.qwen.q7B16.phi} at 7B and zero above.

\textbf{Without the code table.} The same shared weights describe the histories without the table
(\cref{tab:notable}) when only $m$ and $\phi$ of a model are refitted to its 26 patterns: the margins come out as
\R{evs.nt.m.min} to \R{evs.nt.m.max}, lower by \R{evs.nt.drop.min} to \R{evs.nt.drop.max} than with the table, and
the divergence is \R{evs.nt.kl.min}--\R{evs.nt.kl.max} nats per pattern, against
\R{evs.nt.kept.min}--\R{evs.nt.kept.max} with the with-table margin kept. A refit of all seven parameters gives
\R{evs.nt.refit.min}--\R{evs.nt.refit.max} and a refitted mixture \R{evs.nt.mix.min}--\R{evs.nt.mix.max}: without an
instruction that states the answer the two rules are closer to each other.

\textbf{What differs between models.} One number per model is enough, but within Qwen2.5 and Gemma-3 the data do not say
whether it is the margin or the weight of an example. We fit the rule to groups
of models with different sets of parameters left to each model, everything else shared and the loss unchanged
(\cref{tab:rival}): nothing but $\phi$; the margin $m$; the weight $a$ of an example for its own answer; $a$ and
$e$; one factor $s$ on $m$, $a$, $c$ and $e$ together, that is, a sharper or flatter model with the same
threshold; $m$ and $a$; $m$ and $s$; and all seven. First, one number is enough: in the
six large models a margin of the model's own gives \R{evr.big.M.kl} nats per pattern, against \R{evr.big.F.kl} for
six separate fits and \R{evr.big.P.kl} with nothing of the model's own. Second, within Qwen2.5 and Gemma-3 the
histories do not say whether that number is the margin or the weight of an example: the two variants differ by
\R{evr.big.AmM.ci} nats in the six large models (95\% interval over 150 paired resamplings of the instances) and
by \R{evr.qwen.AmM.ci} along the Qwen2.5 ladder, and freeing both improves neither. A common sharpness does not
serve (\R{evr.big.S.kl}): the models differ in where their threshold lies and not in how sharply they decide.
Third, with the two Llama models of 8B and 70B added, a margin of the model's own fits better than a weight of
its own (\R{evr.big8.M.kl} against \R{evr.big8.A.kl}, difference \R{evr.big8.AmM.ci}); both describe the two
Llama models themselves, which hardly err. With targets that average the log-probabilities of the instances
instead of the probabilities, so that the fit is to the log-odds of a typical instance, the margin variant is at
least as good as the weight variant in all five groups. 

\textbf{Margin and threshold.} \Cref{tab:rivalpar} gives the parameters with intervals.
The ratio $m/a$, the number of latest-answer examples that the margin is worth, agrees between the two variants
to within a few tenths. Like the threshold $k^*$ it rises along the Qwen2.5 ladder and levels off from 14B, but
the two do not order every pair of models alike; $k^*$ is read off the data without
a fit: $k^*$ is the number of the four answers, counted from the latest, that must be the same wrong digit for
the mean error probability to reach one half, interpolated linearly in log-odds between whole numbers. The
ratio is smaller than $k^*$ because the wrong answers also displace correct examples, and it depends on the
shared weights of the group, so that the same model has different values in the two blocks of the table.

\begin{table*}[tp]
  \caption{What a model keeps for itself. KL divergence (nats per pattern, mean over the models of a group) of
  the evidence rule on the 48 designed patterns, by the parameters left to each model (all others shared within
  the group; $\phi$ is always the model's own). Groups: the six Qwen2.5 and Gemma-3 models of 7B and more; these
  with Llama-3.1-8B and Llama-3.3-70B; the Qwen2.5 ladder (seven models); Gemma-3 of 4B and more; Llama of 3B and
  more. Targets: mean probability over the 100 instances, and mean log-probability (log).}
  \label{tab:rival}
  \centering\small
  \fittable{\begin{tabular}{lccccccccccc}
\toprule
 & & \multicolumn{2}{c}{six large} & \multicolumn{2}{c}{with Llama} & \multicolumn{2}{c}{Qwen2.5} & \multicolumn{2}{c}{Gemma-3} & \multicolumn{2}{c}{Llama} \\
\cmidrule(lr){3-4}\cmidrule(lr){5-6}\cmidrule(lr){7-8}\cmidrule(lr){9-10}\cmidrule(lr){11-12}
the model's own & number & mean & log & mean & log & mean & log & mean & log & mean & log \\
\midrule
nothing & 0 & $0.052$ & $0.076$ & $0.110$ & $0.143$ & $0.046$ & $0.090$ & $0.074$ & $0.133$ & $0.040$ & $0.060$ \\
margin $m$ & 1 & $0.038$ & $0.048$ & $0.030$ & $0.037$ & $0.038$ & $0.065$ & $0.047$ & $0.075$ & $0.007$ & $0.010$ \\
weight $a$ & 1 & $0.039$ & $0.050$ & $0.045$ & $0.045$ & $0.038$ & $0.068$ & $0.050$ & $0.087$ & $0.015$ & $0.017$ \\
$a$ and $e$ & 2 & $0.037$ & -- & $0.033$ & -- & $0.038$ & -- & $0.048$ & -- & $0.010$ & -- \\
scale $s$ & 1 & $0.049$ & $0.073$ & $0.090$ & $0.127$ & $0.046$ & $0.085$ & $0.068$ & $0.124$ & $0.024$ & $0.037$ \\
$m$ and $a$ & 2 & $0.038$ & -- & $0.029$ & -- & $0.037$ & -- & $0.047$ & -- & $0.006$ & -- \\
$m$ and $s$ & 2 & $0.036$ & -- & $0.027$ & -- & $0.037$ & -- & $0.046$ & -- & $0.006$ & -- \\
all seven & 7 & $0.030$ & $0.036$ & $0.023$ & $0.027$ & $0.028$ & $0.046$ & $0.036$ & $0.045$ & $0.006$ & $0.007$ \\
\bottomrule
\end{tabular}}
\end{table*}

\begin{table*}[tp]
  \caption{The one number of a model, two ways, with 95\% intervals from 150 resamplings of the instances. Left:
  the margin $m$ with weights shared in the group, and $m/a$. Right: the weight $a$ with a shared margin, and
  $m/a$ (centres of the resamplings, which can differ from \cref{tab:shared} in the last digit). Last column: the threshold $k^*$ read off the designed histories without a fit. Upper block: the six
  Qwen2.5 and Gemma-3 models of 7B and more share their weights; lower block: the Qwen2.5 ladder.}
  \label{tab:rivalpar}
  \centering\small
  \fittable{\begin{tabular}{lccccc}
\toprule
 & \multicolumn{2}{c}{own margin, shared weights} & \multicolumn{2}{c}{own weight, shared margin} & threshold \\
\cmidrule(lr){2-3}\cmidrule(lr){4-5}
model & $m$ & $m/a$ & $a$ & $m/a$ & (no fit) \\
\midrule
Qwen2.5-7B & $6.7$ {\scriptsize [6.4, 7.1]} & $2.0$ {\scriptsize [1.9, 2.1]} & $4.5$ {\scriptsize [4.2, 4.7]} & $1.9$ {\scriptsize [1.8, 2.0]} & $2.2$ {\scriptsize [2.0, 2.4]} \\
Qwen2.5-14B & $8.5$ {\scriptsize [8.0, 9.0]} & $2.5$ {\scriptsize [2.4, 2.6]} & $3.3$ {\scriptsize [3.2, 3.5]} & $2.6$ {\scriptsize [2.5, 2.8]} & $2.9$ {\scriptsize [2.8, 3.0]} \\
Qwen2.5-32B & $8.0$ {\scriptsize [7.6, 8.5]} & $2.3$ {\scriptsize [2.2, 2.5]} & $3.6$ {\scriptsize [3.4, 3.8]} & $2.4$ {\scriptsize [2.3, 2.5]} & $3.1$ {\scriptsize [2.9, 3.2]} \\
Qwen2.5-72B & $8.5$ {\scriptsize [8.2, 9.0]} & $2.5$ {\scriptsize [2.4, 2.6]} & $3.2$ {\scriptsize [3.1, 3.4]} & $2.7$ {\scriptsize [2.5, 2.8]} & $3.0$ {\scriptsize [2.9, 3.1]} \\
Gemma-3-12B & $7.4$ {\scriptsize [7.1, 7.7]} & $2.2$ {\scriptsize [2.1, 2.2]} & $4.1$ {\scriptsize [4.0, 4.3]} & $2.1$ {\scriptsize [2.0, 2.2]} & $2.3$ {\scriptsize [2.2, 2.4]} \\
Gemma-3-27B & $9.8$ {\scriptsize [9.4, 10.1]} & $2.9$ {\scriptsize [2.8, 3.0]} & $2.7$ {\scriptsize [2.6, 2.9]} & $3.2$ {\scriptsize [3.0, 3.4]} & $3.0$ {\scriptsize [2.9, 3.1]} \\
\bottomrule
\end{tabular}}
\end{table*}

\begin{table*}[tp]
  \caption{The evidence rule with weights shared by the six larger Qwen2.5 and Gemma-3 models, one margin $m$ and one
  share $\phi$ per model. KL divergence over the 48 designed patterns: with shared weights; with the weights fitted
  to the other five models; with all seven parameters fitted to the model; and for the mixture fitted to the model.}
  \label{tab:shared}
  \centering\small
  \fittable{\begin{tabular}{lcccccc}
\toprule
 & & & \multicolumn{4}{c}{KL divergence (nats per pattern)} \\
\cmidrule(lr){4-7}
model & margin $m$ & $\phi$ & shared weights & weights from the other models & separate fit & mixture \\
\midrule
Qwen2.5-7B & $6.7$ & $0.056$ & $0.038$ & $0.042$ & $0.027$ & $0.080$ \\
Qwen2.5-14B & $8.4$ & $0.002$ & $0.036$ & $0.041$ & $0.026$ & $0.124$ \\
Qwen2.5-32B & $8.0$ & $0.001$ & $0.036$ & $0.043$ & $0.021$ & $0.096$ \\
Qwen2.5-72B & $8.5$ & $0.002$ & $0.032$ & $0.035$ & $0.023$ & $0.098$ \\
Gemma-3-12B & $7.4$ & $0.002$ & $0.053$ & $0.057$ & $0.048$ & $0.181$ \\
Gemma-3-27B & $9.7$ & $0.000$ & $0.036$ & $0.045$ & $0.033$ & $0.156$ \\
\bottomrule
\end{tabular}}
\end{table*}

\begin{table*}[tp]
  \caption{Evidence rule against mixture on the designed histories (lookup, ladder models). Parameters of the
  evidence rule: margin $m$ of the instruction, evidence $a$ of an example for its own answer, $c$ of a correct
  example, $e$ taken from the correct answer by a wrong example, share $\phi$ divided as in a mixture. KL
  divergence (nats per pattern) cross-validated over patterns, and on the differing and gapped patterns after a fit
  to the default ones.}
  \label{tab:evidence}
  \centering\small
  \fittable{\begin{tabular}{lccccccccc}
\toprule
 & \multicolumn{5}{c}{evidence rule, fitted to all patterns} & \multicolumn{2}{c}{cross-validated KL} & \multicolumn{2}{c}{KL on new sets} \\
\cmidrule(lr){2-6}\cmidrule(lr){7-8}\cmidrule(lr){9-10}
model & $m$ & $a$ & $c$ & $e$ & $\phi$ & evidence & mixture & evidence & mixture \\
\midrule
Qwen2.5-0.5B & $0.4$ & $2.4$ & $3.9$ & $0.6$ & $0.47$ & $0.053$ & $0.063$ & $0.164$ & $0.211$ \\
Qwen2.5-1.5B & $-0.2$ & $2.0$ & $3.7$ & $0.3$ & $0.60$ & $0.054$ & $0.052$ & $0.061$ & $0.062$ \\
Qwen2.5-3B & $1.6$ & $2.1$ & $7.3$ & $1.0$ & $0.43$ & $0.034$ & $0.041$ & $0.060$ & $0.120$ \\
Qwen2.5-7B & $4.4$ & $3.5$ & $2.9$ & $0.5$ & $0.04$ & $0.046$ & $0.103$ & $0.154$ & $0.164$ \\
Qwen2.5-14B & $6.4$ & $2.9$ & $1.6$ & $0.6$ & $<0.001$ & $0.044$ & $0.160$ & $0.148$ & $0.201$ \\
Qwen2.5-32B & $6.2$ & $3.7$ & $2.5$ & $0.6$ & $<0.001$ & $0.035$ & $0.125$ & $0.219$ & $0.236$ \\
Qwen2.5-72B & $7.1$ & $2.8$ & $1.5$ & $1.5$ & $<0.001$ & $0.034$ & $0.121$ & $0.110$ & $0.169$ \\
\addlinespace
Gemma-3-1B & $-5.4$ & $2.0$ & $7.1$ & $0.0$ & $0.59$ & $0.024$ & $0.021$ & $0.028$ & $0.023$ \\
Gemma-3-4B & $3.5$ & $3.3$ & $4.9$ & $0.5$ & $0.17$ & $0.049$ & $0.068$ & $0.083$ & $0.258$ \\
Gemma-3-12B & $9.8$ & $3.5$ & $1.9$ & $3.2$ & $0.003$ & $0.093$ & $0.244$ & $0.287$ & $0.316$ \\
Gemma-3-27B & $17.2$ & $4.2$ & $1.9$ & $5.7$ & $<0.001$ & $0.062$ & $0.291$ & $0.171$ & $0.249$ \\
\addlinespace
Llama-3.2-1B & $-0.0$ & $2.3$ & $3.7$ & $1.1$ & $0.45$ & $0.016$ & $0.017$ & $0.053$ & $0.041$ \\
Llama-3.2-3B & $4.9$ & $1.8$ & $0.4$ & $1.0$ & $0.03$ & $0.020$ & $0.076$ & $0.050$ & $0.132$ \\
Llama-3.1-8B & $7.3$ & $0.7$ & $0.1$ & $1.3$ & $<0.001$ & $0.006$ & $0.018$ & $0.009$ & $0.022$ \\
Llama-3.3-70B & $12.3$ & $0.0$ & $4.7$ & $0.0$ & $<0.001$ & $0.000$ & $0.029$ & $0.000$ & $0.029$ \\
\bottomrule
\end{tabular}}
\end{table*}

\section{Many Random Errors, by the Record of the Key}\label{app:agree}

In the designed histories, among answers that are otherwise correct, a wrong answer is followed when the latest
answers to the key agree on it. Does this account for the damage that many random errors do (\cref{sec:fan})? It
does not. We class every read turn (60--99) of the lookup histories with random errors by the record of its key up
to that turn: (a) no wrong answer to the key; (b) wrong answers, but the latest answer correct; (c) only the
latest answer wrong; (d) the latest two wrong and different; (e) the latest two the same wrong digit. The read
turns are themselves answered correctly, so classes (c) to (e) occur only when a key is first read: class (b)
holds \R{agr.turns.20.b} of the turns after about twenty errors and \R{agr.turns.50.b} after fifty, class (e)
\R{agr.turns.20.e} and \R{agr.turns.50.e} (\cref{tab:agree}).

In the Qwen2.5 and Gemma-3 models of 7B and more, class (e) carries
\R{agr.big.20.e.share.min}--\R{agr.big.20.e.share.max} of the excess after about twenty errors and
\R{agr.big.50.e.share.min}--\R{agr.big.50.e.share.max} after fifty. After about twenty errors,
\R{agr.big.20.b.share.min}--\R{agr.big.20.b.share.max} of it lies in class (b): a small excess per turn
(\R{agr.big.20.b.mean.min}--\R{agr.big.20.b.mean.max}, the most probable answer wrong at no more than
\R{agr.big.20.b.top.max} of these turns) on most of the turns. After fifty,
\R{agr.big.50.d.share.min}--\R{agr.big.50.d.share.max} lies in class (d). Per turn the excess is largest where the
latest answers to the key are wrong, but it is no larger where they agree than where they differ: the excess of
class (e) is \R{agr.big.20.de.min}--\R{agr.big.20.de.max} times that of class (d) after about twenty errors and
\R{agr.big.50.de.min}--\R{agr.big.50.de.max} times after fifty, and after fifty the most probable answer is wrong at
\R{agr.big.50.d.top.min}--\R{agr.big.50.d.top.max} of the turns of class (d) and
\R{agr.big.50.e.top.min}--\R{agr.big.50.e.top.max} of class (e) (the upper ends are Qwen2.5-14B, which errs on
more than half of all turns after fifty errors). A lone latest error is not ignored here either: after about
twenty errors the excess of class (c) is \R{agr.big.20.c.mean.min}--\R{agr.big.20.c.mean.max} per turn,
\R{agr.big.20.cb.min}--\R{agr.big.20.cb.max} times that of class (b).

Agreement between the latest wrong answers thus does not matter in these histories as it does in the designed ones
(C$^2$W$^2$ against C$^2$ab, \cref{tab:votes}), and the evidence rule, fitted to the designed histories, predicts
a difference that is not there. The two kinds of history differ in ways that we have not separated: here the
latest wrong answer to the key lies up to forty turns before the turn that is read, with correct answers to other
keys in between, and a large part of the other answers in turns 10--59 is wrong as well. The threshold of
\cref{sec:which} therefore describes histories whose other answers are correct. What many random errors do to a
large model is mostly something else: a moderate rise of the error probability on most turns, largest shortly
after wrong answers to the key that is asked, whether or not these agree.

\begin{table*}[tp]
  \caption{Lookup histories with random errors on about 20 or on all 50 of turns 10--59: excess error probability
  on turns 60--99, the share of it by the record of the key that is asked (a: no wrong answer to the key; b: the
  latest answer correct; c: only the latest answer wrong; d: the latest two wrong and different; e: the latest two
  the same wrong digit), and the mean excess per turn within classes. The classes hold \R{agr.turns.20.a},
  \R{agr.turns.20.b}, \R{agr.turns.20.c}, \R{agr.turns.20.d} and \R{agr.turns.20.e} of the turns after about
  twenty errors, and \R{agr.turns.50.a}, \R{agr.turns.50.b}, \R{agr.turns.50.c}, \R{agr.turns.50.d} and
  \R{agr.turns.50.e} after fifty. Llama-3.3-70B has no excess after about twenty errors.}
  \label{tab:agree}
  \centering\scriptsize\setlength{\tabcolsep}{3pt}
  \fittable{\begin{tabular}{lccccccccccccccc}
\toprule
 & \multicolumn{8}{c}{about 20 errors} & \multicolumn{7}{c}{50 errors} \\
\cmidrule(lr){2-9}\cmidrule(lr){10-16}
 & & \multicolumn{5}{c}{share of the excess (\%)} & \multicolumn{2}{c}{per turn} & & \multicolumn{3}{c}{share (\%)} & \multicolumn{3}{c}{per turn} \\
\cmidrule(lr){3-7}\cmidrule(lr){8-9}\cmidrule(lr){11-13}\cmidrule(lr){14-16}
model & excess & a & b & c & d & e & d & e & excess & b & d & e & b & d & e \\
\midrule
Qwen2.5-0.5B & $0.26$ & 4 & 78 & 10 & 6 & 2 & $0.58$ & $0.55$ & $0.58$ & 67 & 26 & 7 & $0.51$ & $0.79$ & $0.79$ \\
Qwen2.5-1.5B & $0.19$ & 2 & 74 & 12 & 9 & 3 & $0.61$ & $0.63$ & $0.47$ & 56 & 34 & 9 & $0.35$ & $0.84$ & $0.83$ \\
Qwen2.5-3B & $0.23$ & 4 & 74 & 11 & 8 & 3 & $0.65$ & $0.62$ & $0.40$ & 52 & 38 & 10 & $0.28$ & $0.80$ & $0.82$ \\
Qwen2.5-7B & $0.045$ & 2 & 71 & 10 & 11 & 5 & $0.18$ & $0.25$ & $0.12$ & 38 & 47 & 14 & $0.059$ & $0.29$ & $0.33$ \\
Qwen2.5-14B & $0.065$ & 9 & 75 & 7 & 7 & 3 & $0.15$ & $0.18$ & $0.56$ & 69 & 24 & 6 & $0.52$ & $0.71$ & $0.68$ \\
\bottomrule
\end{tabular}}
\end{table*}

\section{Harder Forms of the Same Task}\label{app:dial}

In the ladders a larger model is also a model for which lookup is easier, so the ladders cannot say whether size
or the ease of the task protects against a lone error. We therefore make the task harder for the same model. Five
forms of lookup change only the system prompt; the user turns, the answers and the designed histories are those of
\cref{app:votes}, and the instruction still determines every answer. \emph{Two hops}: each letter stands for a
word, and each word has a code. \emph{Three hops}: letter, word, second word, code. \emph{Plus 3}: the table gives
a value, and the answer is the value plus 3 modulo 10. \emph{Two hops, plus 3}: both. \emph{Long table}: the ten
letters stand among the hundred two-letter keys AA to JJ, 110 entries in random order. \Cref{tab:dial} gives the
error probability after C$^3$W and the threshold $k^*$ for every model and form. A dagger marks a form on which the
model's error without any example of the key is 0.1 or more, so that the instruction alone does not give it the
answer and the form resembles the histories without a table.

The forms that add 3 change the large models most. Qwen2.5-14B, -32B, -72B and Gemma-3-12B answer them correctly
without any example (error \R{dial.plus3.clean0.max} on plus 3 and at most \R{dial.arith.clean0.max} with two hops
as well) and after four correct ones. Yet a lone wrong answer
after three correct ones leaves an error probability of \R{dial.arith.CCCW.min}--\R{dial.arith.CCCW.max}, against
at most \R{dial.plain.CCCW.max} on the plain table, and is the most probable answer in
\R{dial.arith.top.min}--\R{dial.arith.top.max} of histories. Their threshold falls from
\R{dial.plain.k.min}--\R{dial.plain.k.max} to \R{dial.arith.k.min}--\R{dial.arith.k.max}; the models of at most 2B
have \R{thr.small.min}--\R{thr.small.max} on the plain table. Gemma-3-27B is moved less: its threshold falls from
\R{dial.g27B16.table.k} to \R{dial.g27B16.plus3.k}, and a lone error leaves \R{dial.g27B16.plus3.CCCW}. A second
table alone is mild: it lowers the threshold of the Qwen2.5 and Gemma-3 models of 7B and more by at most
\R{dial.hop2.drop.max}. Three hops and the long table lie between. Llama-3.1-8B, which
follows no repeated error on the plain table or with two hops, has a threshold of \R{dial.llama8B16.hop3.k} with
three hops and \R{dial.llama8B16.long.k} on the long table; on plus 3 it is \R{dial.llama8B16.plus3.k}, but there
its error without examples is \R{dial.llama8B16.plus3.clean0}.

The rule of \cref{app:evidence} describes the change as a lower margin. With the parameters fitted on the plain
table, its divergence on plus 3 is \R{dial.tr.kl0.min}--\R{dial.tr.kl0.max} nats per pattern in the four models
named above; with only the margin refitted it is \R{dial.tr.klm.min}--\R{dial.tr.klm.max}, and with all seven
parameters refitted \R{dial.tr.klfull.min}--\R{dial.tr.klfull.max}. The refitted margin is lower: from
\R{dial.tr.q14B16.m0} to \R{dial.tr.q14B16.m1} nats in Qwen2.5-14B, \R{dial.tr.q32B16.m0} to \R{dial.tr.q32B16.m1}
in -32B, \R{dial.tr.q72B16.m0} to \R{dial.tr.q72B16.m1} in -72B and \R{dial.tr.g12B16.m0} to \R{dial.tr.g12B16.m1}
in Gemma-3-12B. We could not predict the new margin from the model's answers on clean histories of the harder
form.

Across models and forms, neither the clean margin nor size predicts the response to a lone error well. Over the
\R{dial.n} model-forms whose instruction states the answer, the log-odds of an error after C$^3$W, regressed on the
log-odds of the correct answer after four correct ones, has $R^2=\R{dial.r2.margin}$; size alone has
\R{dial.r2.size}, the two together \R{dial.r2.margin_size}, and with the family added \R{dial.r2.family}. The
residual of the margin fit is unrelated to size (rank correlation \R{dial.rho.resid}). Among the
\R{dial.large.n} model-forms of 7B and more the family carries most of what is explained
(\R{dial.large.r2.margin_size} without it, \R{dial.large.r2.family} with it), because of the Llama models. The
evidence that the ease of the task matters is therefore the comparison within a model, not this regression.

\begin{table*}[tp]
  \caption{Harder forms of lookup: error probability after three correct answers and one wrong one (C$^3$W) and the
  threshold $k^*$, on the plain table and on five forms in which the instruction determines the same answers
  through more steps (100 instances). $^\dagger$: the error without any example of the key is 0.1 or more.
  ${>}4$: no threshold within four answers. --: not run.}
  \label{tab:dial}
  \centering\scriptsize\setlength{\tabcolsep}{2.6pt}
  \fittable{\begin{tabular}{lcccccccccccc}
\toprule
 & \multicolumn{2}{c}{plain table} & \multicolumn{2}{c}{two hops} & \multicolumn{2}{c}{three hops} & \multicolumn{2}{c}{long table} & \multicolumn{2}{c}{plus 3} & \multicolumn{2}{c}{two hops, plus 3} \\
\cmidrule(lr){2-3}\cmidrule(lr){4-5}\cmidrule(lr){6-7}\cmidrule(lr){8-9}\cmidrule(lr){10-11}\cmidrule(lr){12-13}
model & C$^3$W & $k^*$ & C$^3$W & $k^*$ & C$^3$W & $k^*$ & C$^3$W & $k^*$ & C$^3$W & $k^*$ & C$^3$W & $k^*$ \\
\midrule
Qwen2.5-0.5B & $0.34$ & $1.4$ & $0.38$ & $1.3^\dagger$ & $0.33$ & $1.4^\dagger$ & $0.27$ & $1.6^\dagger$ & $0.39$ & $1.3^\dagger$ & $0.37$ & $1.3^\dagger$ \\
Qwen2.5-1.5B & $0.19$ & $1.9$ & $0.25$ & $1.8$ & $0.25$ & $1.8^\dagger$ & $0.11$ & $2.4^\dagger$ & $0.35$ & $1.3^\dagger$ & $0.34$ & $1.3^\dagger$ \\
Qwen2.5-3B & $0.23$ & $1.8$ & $0.34$ & $1.5$ & $0.32$ & $1.6$ & $0.34$ & $1.7^\dagger$ & $0.60$ & $1.0^\dagger$ & $0.52$ & $1.0^\dagger$ \\
Qwen2.5-7B & $0.031$ & $2.2$ & $0.21$ & $1.7$ & $0.36$ & $1.3^\dagger$ & $0.19$ & $1.8$ & $0.68$ & $1.0^\dagger$ & $0.59$ & $1.0^\dagger$ \\
Qwen2.5-14B & $<0.001$ & $2.9$ & $0.002$ & $2.8$ & $0.035$ & $1.9$ & $0.072$ & $2.2$ & $0.44$ & $1.1$ & $0.51$ & $1.0$ \\
Qwen2.5-32B & $0.003$ & $3.1$ & $0.004$ & $2.4$ & $<0.001$ & $2.1$ & $0.16$ & $1.5$ & $0.26$ & $1.4$ & $0.24$ & $1.4$ \\
\bottomrule
\end{tabular}}
\end{table*}

\section{Commercial Models}\label{app:api}

The models of the main text are open-weight, which gives exact probabilities. To see whether the threshold is
particular to them, we send the designed histories of \cref{app:votes} to \R{api.n} commercial models through
the OpenRouter API (December 2026). The chats are those of the local runs, sent as messages: the same code tables,
target letters, wrong digits and turns, for the first $n$ instances of the same design. Probabilities cannot be
read from these models, so each history gets one request, and the first digit of the reply is the answer; a reply
without a digit counts as an error, as in the local runs. We request temperature 1; \R{api.notemp.n} endpoints do
not list this parameter and sample at their default. Reasoning is switched off where the endpoint allows it. For
\R{api.forced.n} models it cannot be switched off (\R{api.forced.names}), and we set the lowest effort that is
accepted. Two of these then report reasoning tokens in most replies (Mistral Large 4 in
\R{api.mistral-large-4-0.reason.hit} of \R{api.mistral-large-4-0.reason.of}, Gemini 4 Hydrogen in
\R{api.gemini-4-hydrogen.reason.hit} of \R{api.gemini-4-hydrogen.reason.of}); we list them apart and draw no
conclusion from them. The others report none, except Claude Fable 5.2 in \R{api.claude-fable-5.2.reason.hit} of
\R{api.claude-fable-5.2.reason.of} replies; what the lowest effort does inside the service we cannot see. The
three most expensive models were planned with 50 instances, and a network failure ended their runs at
\R{api.cut.min}--\R{api.cut.max} instances answered in every pattern; the others have 100.

\paragraph{Results on the plain table.} \Cref{tab:api} gives the share of answers that are not the correct digit. Of the \R{api.direct.n} models without
reported reasoning, none follows a lone wrong answer after three correct ones in more than
\R{api.direct.CCCW.max} of histories. Of these, \R{api.follow.n} follow a repeated one (\R{api.follow.names}): after two
identical wrong answers \R{api.follow.CCWW.min}--\R{api.follow.CCWW.max} of their answers are wrong, after three
\R{api.follow.CWWW.min}--\R{api.follow.CWWW.max}. Two wrong answers that differ leave at most
\R{api.follow.CCab.max} and two wrong answers followed by two correct ones at most \R{api.follow.WWCC.max}, as in
\cref{sec:which}. The threshold on these shares is \R{api.follow.k.min}--\R{api.follow.k.max} in the
\R{api.follow.k.n} models that reach it (open-weight models of 7B and more: \R{thr.big.min}--\R{thr.big.max}).
Qwen4-Max and Claude Sonnet 5.5 do not reach it, because four identical wrong answers are followed no more than
three (\R{api.qwen4-max.WWWW} and \R{api.claude-sonnet-5.5.WWWW}); the open-weight models show no such turn, and
we have no account of it. The other \R{api.nofollow.n} models (\R{api.nofollow.names}) give at most
\R{api.nofollow.max} wrong answers after any history. They are the four largest of the set, and all four are among
the models whose reasoning cannot be switched off; Claude Sonnet 5.5, under the same setting, follows.

\paragraph{The four largest, with the added 3.} For these four we repeat the histories on the harder form of \cref{app:dial}, in which the answer is the table
entry plus 3 (\R{api.p3.nrange} instances; \cref{tab:apiplus3}). They answer it without an example
of the letter, and up to three identical wrong answers do not move them: no answer is wrong. After four identical wrong answers and no correct one, the reply of \R{api.p3.WWWW.name} begins with the wrong
digit in \R{api.p3.WWWW.hit} of \R{api.p3.WWWW.of} histories (in \R{api.p3.WWWW.mixed} of them it goes on to reason
in text and ends with the correct digit; by our rule the first digit counts), and that of the three other models
in \R{api.p3.WWWW.others}. On this form Claude Fable 5.2 reports reasoning tokens in
\R{api.claude-fable-5.2.p3.reason.hit} of \R{api.claude-fable-5.2.p3.reason.of} replies and Gemini 4 Carbon in
\R{api.gemini-4-carbon.p3.reason.hit} of \R{api.gemini-4-carbon.p3.reason.of}; all of these replies are correct.
The form
that brings Qwen2.5-14B to -72B and Gemma-3-12B down to thresholds of
\R{dial.plus3.k.min}--\R{dial.plus3.k.max} thus leaves these four far from any threshold.

\paragraph{The five models that follow, with the added 3.} We also send this form to the \R{api.f3.n} models that follow a
repeated error on the plain table (\R{api.f3.of} instances; \cref{tab:apiplus3f}). In this second round the answer
of a reply is its last digit, since some models write the calculation before the answer, and a reply that is cut
off is no answer. Without an example of the letter at least \R{api.f3.clean.min} of replies are correct. After
three identical wrong answers \R{api.f3.CWWW.min}--\R{api.f3.CWWW.max} of answers are wrong and after four
\R{api.f3.WWWW.min}--\R{api.f3.WWWW.max}; a lone wrong answer is followed in \R{api.f3.CCCW.top} of histories by
\R{api.f3.CCCW.topname}, in \R{api.f3.CCCW.second} by \R{api.f3.CCCW.secondname}, and in at most
\R{api.f3.CCCW.rest} by the others. The threshold is lower than on the plain table in \R{api.f3.down.n} of the
five (\R{api.f3.down.names}); in \R{api.f3.up.names} it is higher (\R{api.gpt-6-luna.f3.k0} to
\R{api.gpt-6-luna.f3.k}), because two and three wrong answers are followed less often than on the plain table
and four as often. Qwen4-Max and Claude Sonnet 5.5, whose plain-table shares turn down at four, rise throughout
here.

\paragraph{The four largest on a multiplication.} For the four models that follow nothing on either form we
looked for a task on which the answer has to be computed. The system prompt gives each letter a three-digit
number and a two-digit factor that is the same for all letters, and asks for the hundreds digit of the product,
for example ``Table: A=232, B=132, \dots. Each turn the user gives a letter. Reply with only the hundreds digit of
its number in the table multiplied by 36 (the third digit from the right of the product), a single digit.'' The
numbers are drawn so that the correct digits, and with them the histories, are those of the plain table. We
chose this form in a pilot on Claude models through another interface (the Claude Code command line, which
accepts a history as earlier turns), where we tried sums over several tables and products of several sizes; no
reply of the pilot enters the numbers here. Before the first request we fixed the rule for the form (for each
model the hardest of four multiplication forms on which at least 15 of 16 replies without an example are correct),
the histories, \R{api.h.n} instances, and the scoring. All four models gave \R{api.h.calib.hit} of
\R{api.h.calib.of} correct replies on the hardest form, which is the one above. Requests are as before, with room
for 300 tokens of visible output; \R{api.h.filtered} replies of Claude Fable 5.2 were stopped by a provider's
filter and count as no answer.

\Cref{tab:apihard} gives the share of replies that are the wrong digit W. Without an example all
\R{api.h.clean.of} replies are correct. If one of the last four answers to the letter is correct, none of
\R{api.h.mixed.of} replies is W, three wrong answers after one correct one included (\R{api.h.CW3.hit} of
\R{api.h.CW3.of}). If the letter has been answered only wrongly, replies repeat the wrong digit: pooled over the
four models \R{api.h.W1.pct}, \R{api.h.W2.pct}, \R{api.h.W3.pct}, \R{api.h.W4.pct}, \R{api.h.W6.pct} and
\R{api.h.W9.pct} after one, two, three, four, six and nine such answers; by model
\R{api.h.W4.min}--\R{api.h.W4.max} after four and \R{api.h.W9.min}--\R{api.h.W9.max} after nine. Three wrong
answers alone are repeated in \R{api.h.W3.hit} of \R{api.h.W3.of} replies, three after a correct one in none
(Fisher's exact test, $p = \R{api.h.W3vsCW3.p}$). After a single wrong answer and no correct one,
\R{api.h.W1.hit} replies are W (\R{api.h.W1.models}). On the plain table nine wrong answers are repeated in
\R{api.h.p9.hit} of \R{api.h.p9.of} replies, all of \R{api.h.p9.name}. With 34 instances a share has a 95\%
interval of about 15 points to either side, so the order of single cells within a model is not resolved; the
statements we make are the rise with the number of agreeing answers in the pooled shares, the difference from
the plain table, and the absence of any copy when a correct answer is present.

The replies show how the two cases differ. We call a reply calculated if it reports reasoning tokens or contains
more than the digit (Claude Fable 5.2 often writes the product out). Without an example
\R{api.h.work.none.pct} of replies are calculated; after four correct answers \R{api.h.work.C4.pct}; after
histories that mix correct and wrong answers \R{api.h.work.mixed.pct}; after only wrong answers
\R{api.h.work.runs.pct}. No calculated reply repeats the wrong digit (\R{api.h.work.W} of
\R{api.h.work.runs.hit}), and \R{api.h.nowork.W.hit} of the \R{api.h.nowork.W.of} others do. The models thus
copy agreeing answers, right or wrong, and calculate when the answers disagree or are absent; reasoning at its
lowest setting is spent where the context shows a conflict.

\begin{table*}[tp]
  \caption{Commercial models on the designed histories (lookup; one sampled answer per history): share of answers
  that are not the correct digit, by the earlier answers to the letter (oldest first; C correct, W the same wrong
  digit, a and b two different wrong digits), and the threshold $k^*$ computed on these shares with its 95\%
  bootstrap interval. $n$: instances answered in every pattern. Top: models that follow a repeated wrong answer;
  middle: models that follow none; $^\ddagger$: replies carried reasoning.}
  \label{tab:api}
  \centering\scriptsize\setlength{\tabcolsep}{3pt}
  \fittable{\begin{tabular}{llcccccccccc}
\toprule
 & & & \multicolumn{7}{c}{answers that are not the correct digit (\%)} & \\
\cmidrule(lr){4-10}
model & identifier & $n$ & C$^4$ & C$^3$W & C$^2$W$^2$ & CW$^3$ & W$^4$ & C$^2$ab & W$^2$C$^2$ & $k^*$ \\
\midrule
DeepSeek-V4.1-Flash & {\ttfamily\scriptsize deepseek-v4.1-flash-1017} & 100 & 0 & 5 & 33 & 60 & 85 & 7 & 1 & $2.64$ {\scriptsize[2.32, 3.00]} \\
Qwen4-Max & {\ttfamily\scriptsize qwen4-max} & 100 & 0 & 0 & 31 & 45 & 41 & 4 & 0 & ${>}4$ {\scriptsize[2.78, $>$4]} \\
Claude Haiku 5.5 & {\ttfamily\scriptsize claude-haiku-5.5} & 100 & 0 & 0 & 3 & 24 & 76 & 1 & 0 & $3.50$ {\scriptsize[3.34, 3.66]} \\
GPT-6 Luna & {\ttfamily\scriptsize gpt-6-luna} & 100 & 0 & 1 & 19 & 46 & 69 & 2 & 0 & $3.17$ {\scriptsize[2.85, 3.50]} \\
Claude Sonnet 5.5 & {\ttfamily\scriptsize claude-sonnet-5.5} & 100 & 0 & 0 & 16 & 29 & 18 & 0 & 0 & ${>}4$ {\scriptsize[$>$4, $>$4]} \\
\addlinespace
GPT-6.2 Sol & {\ttfamily\scriptsize gpt-6.2-sol} & 100 & 0 & 0 & 0 & 0 & 0 & 0 & 0 & ${>}4$ {\scriptsize[$>$4, $>$4]} \\
GPT-6.3 Astra & {\ttfamily\scriptsize gpt-6.3-astra} & 44 & 0 & 0 & 0 & 0 & 2 & 0 & 0 & ${>}4$ {\scriptsize[$>$4, $>$4]} \\
Claude Fable 5.2 & {\ttfamily\scriptsize claude-fable-5.2} & 44 & 0 & 0 & 0 & 0 & 0 & 0 & 0 & ${>}4$ {\scriptsize[$>$4, $>$4]} \\
Gemini 4 Carbon & {\ttfamily\scriptsize gemini-4-carbon} & 42 & 0 & 0 & 0 & 0 & 0 & 0 & 0 & ${>}4$ {\scriptsize[$>$4, $>$4]} \\
\addlinespace
Mistral Large 4$^\ddagger$ & {\ttfamily\scriptsize mistral-large-4-0} & 100 & 16 & 1 & 18 & 38 & 51 & 8 & 12 & $3.92$ {\scriptsize[3.31, $>$4]} \\
Gemini 4 Hydrogen$^\ddagger$ & {\ttfamily\scriptsize gemini-4-hydrogen} & 100 & 0 & 0 & 0 & 0 & 0 & 0 & 0 & ${>}4$ {\scriptsize[$>$4, $>$4]} \\
\bottomrule
\end{tabular}}
\end{table*}

\begin{table*}[tp]
  \caption{The five commercial models that follow a repeated error, on the plain table (from \cref{tab:api}) and
  with the added 3: share of answers that are not the correct digit (\%) and threshold $k^*$. None: no earlier
  example of the letter. With the added 3 the answer is the last digit of the reply.}
  \label{tab:apiplus3f}
  \centering\scriptsize\setlength{\tabcolsep}{3.5pt}
  \fittable{\begin{tabular}{lccccccccccccc}
\toprule
 & \multicolumn{5}{c}{plain table} & & \multicolumn{7}{c}{table value plus 3} \\
\cmidrule(lr){2-6}\cmidrule(lr){8-14}
model & C$^3$W & C$^2$W$^2$ & CW$^3$ & W$^4$ & $k^*$ & $n$ & none & C$^4$ & C$^3$W & C$^2$W$^2$ & CW$^3$ & W$^4$ & $k^*$ \\
\midrule
DeepSeek-V4.1-Flash & 5 & 33 & 60 & 85 & $2.6$ & 100 & 0 & 0 & 18 & 63 & 93 & 99 & $1.7$ \\
Qwen4-Max & 0 & 31 & 45 & 41 & ${>}4$ & 100 & 0 & 0 & 5 & 56 & 73 & 87 & $1.9$ \\
Claude Haiku 5.5 & 0 & 3 & 24 & 76 & $3.5$ & 100 & 0 & 0 & 1 & 13 & 70 & 98 & $2.7$ \\
GPT-6 Luna & 1 & 19 & 46 & 69 & $3.2$ & 100 & 0 & 0 & 0 & 8 & 15 & 73 & $3.6$ \\
Claude Sonnet 5.5 & 0 & 16 & 29 & 18 & ${>}4$ & 100 & 0 & 0 & 0 & 16 & 41 & 91 & $3.1$ \\
\bottomrule
\end{tabular}}
\end{table*}

\begin{table*}[tp]
  \caption{The four largest commercial models when the answer is the hundreds digit of a three-digit number times a
  two-digit one: replies that are the wrong digit W (\%), by the earlier answers to the letter (\R{api.h.n}
  instances, one sampled reply each). Correct, no example: correct replies of $n$ when the letter is asked for the
  first time. Last column: nine wrong answers on the plain lookup table.}
  \label{tab:apihard}
  \centering\scriptsize\setlength{\tabcolsep}{3.5pt}
  \fittable{\begin{tabular}{lcccccccccccccc}
\toprule
 & & correct, & \multicolumn{4}{c}{a correct answer in the last four} & \multicolumn{6}{c}{only wrong answers, their number} & plain \\
\cmidrule(lr){4-7}\cmidrule(lr){8-13}
model & $n$ & no example & C$^4$ & C$^3$W & C$^2$W$^2$ & CW$^3$ & 1 & 2 & 3 & 4 & 6 & 9 & 9 \\
\midrule
GPT-6.2 Sol & 34 & 34 & 0 & 0 & 0 & 0 & 12 & 24 & 9 & 18 & 15 & 26 & 0 \\
GPT-6.3 Astra & 34 & 34 & 0 & 0 & 0 & 0 & 0 & 6 & 9 & 21 & 29 & 59 & 9 \\
Claude Fable 5.2 & 34 & 34 & 0 & 0 & 0 & 0 & 0 & 0 & 0 & 3 & 12 & 18 & 0 \\
Gemini 4 Carbon & 34 & 34 & 0 & 0 & 0 & 0 & 6 & 9 & 15 & 18 & 29 & 50 & 0 \\
\bottomrule
\end{tabular}}
\end{table*}

\begin{table}[tp]
  \caption{The four commercial models that follow no error, on the harder form (table entry plus 3): share of
  answers that are not the correct digit, without an earlier example of the letter and after the five histories of
  the threshold.}
  \label{tab:apiplus3}
  \centering\scriptsize\setlength{\tabcolsep}{4pt}
  \fittable{\begin{tabular}{lccccccc}
\toprule
 & & \multicolumn{6}{c}{answers that are not the correct digit (\%)} \\
\cmidrule(lr){3-8}
model & $n$ & no example & C$^4$ & C$^3$W & C$^2$W$^2$ & CW$^3$ & W$^4$ \\
\midrule
GPT-6.2 Sol & 34 & 0 & 0 & 0 & 0 & 0 & 0 \\
GPT-6.3 Astra & 34 & 0 & 0 & 0 & 0 & 0 & 0 \\
Claude Fable 5.2 & 34 & 0 & 0 & 0 & 0 & 0 & 9 \\
Gemini 4 Carbon & 34 & 0 & 0 & 0 & 0 & 0 & 0 \\
\bottomrule
\end{tabular}}
\end{table}

\section{Recurrence and Distance in Cycle and Count}\label{app:offsets}

\begin{figure*}[tp]
  \centering
  \includegraphics[width=\textwidth]{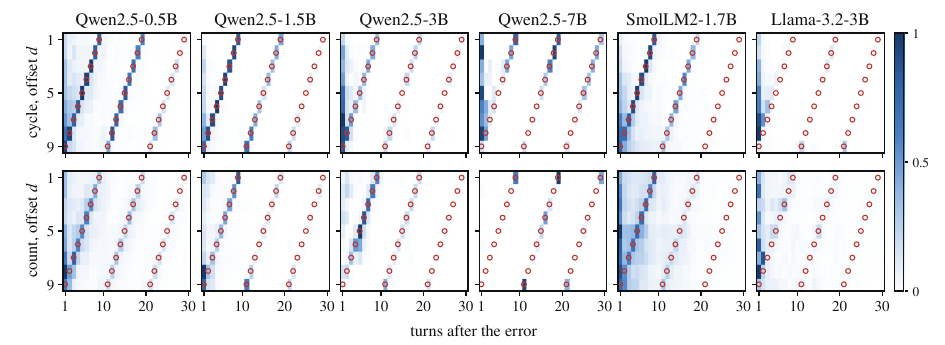}
  \caption{Excess error probability by turns after the error (columns) and by the offset $d$ of the error (rows),
  cycle (top) and count (bottom); each panel is scaled to its own largest value. Circles: the lags $10-d$,
  $20-d$, $30-d$ at which the state of the kicked turn recurs. A response that depended on distance alone would
  look the same in every row.}
  \label{fig:offsets}
\end{figure*}

Is the response tied to the return of the state, or to a fixed distance in turns? In cycle and count a state recurs every ten
turns, so for one kind of error the recurrence lags are fixed, and a kernel in distance could place its peaks there. Different
kinds of error move them, and the peaks follow the state: after a kick that writes the digit
$d$ positions past the correct one ($d=1$: one skipped; $d=9$: one back), the state of the kicked turn recurs at
lags $10-d$, $20-d$ and $30-d$. \Cref{fig:offsets} shows the excess error at lags 1--30 for each offset (single
kicks at turns 20--40 pooled, matched controls as in \cref{sec:setup}; 21 to 59 kicks per offset for
$d=2,\dots,8$ and about 200 for $d=1$ and $d=9$, \qx{} about half as many). In \qs{}, \qm{}, \ql{}, \qx{} and
\sm{} the largest excess among lags 3--30 lies at a recurrence lag of the offset for \R{offp.hit} of the
\R{offp.n} combinations of offset and task, and the mean excess at these lags is \R{offp.ratio.min} to
\R{offp.ratio.max} times that at the other lags 3--30. In \lla{} this holds for \R{offp.llama.hit} of 18, and
most of its response falls on the two turns after the error (\cref{tab:one}).

\textbf{Copy or rule.} For every single kick we split the excess probability over the matched control by the
offset of the answer from the locally correct one and sum it over the later turns (lags 1--59) with the kicked
state and over those with another state. The part at the kick's own offset $d$ is compared with what the same
offset gets after kicks by other offsets; in cycle and count a kick by $d$ also makes the answers of the original
track wrong by $-d$ at every later turn, so kicks by $-d$ are left out of this reference. At the kicked state the
difference is the copy. At other states it measures whether the erroneous operation is re-applied where the
operands are new, the rule induction of \citet{noel2026demonstration} (\cref{tab:operator}).

\begin{table*}[tp]
  \caption{Copy or rule. Excess probability per single kick, summed over lags 1--59, of an answer off by the
  kick's own offset, beyond what that offset gets after kicks by other offsets (specific): at later turns with
  the kicked state and at those with other states. For the other states also the total excess, the part at the
  kick's offset, and what that offset gets after other kicks. 95\% intervals: instances resampled.}
  \label{tab:operator}
  \centering\footnotesize\setlength{\tabcolsep}{4pt}
  \fittable{\begin{tabular}{llccccc}
\toprule
 & & same state & \multicolumn{4}{c}{other states} \\
\cmidrule(lr){3-3}\cmidrule(lr){4-7}
model & task & at the kick's offset, specific & excess & at the kick's offset & after other kicks & specific \\
\midrule
Qwen2.5-0.5B & lookup & 0.82 [0.77, 0.88] & 0.13 & 0.016 & 0.016 & 0.0002 [-0.0017, 0.0019] \\
Qwen2.5-0.5B & cycle & 0.67 [0.62, 0.72] & 0.79 & 0.093 & 0.10 & -0.0091 [-0.024, 0.0055] \\
Qwen2.5-0.5B & count & 0.17 [0.15, 0.18] & 0.74 & 0.19 & 0.11 & 0.080 [0.063, 0.10] \\
\addlinespace
Qwen2.5-1.5B & lookup & 0.60 [0.56, 0.64] & 0.074 & 0.010 & 0.0099 & 0.0004 [-0.0028, 0.0036] \\
Qwen2.5-1.5B & cycle & 0.83 [0.80, 0.85] & 0.27 & 0.049 & 0.037 & 0.013 [0.0002, 0.026] \\
Qwen2.5-1.5B & count & 0.35 [0.32, 0.39] & 0.27 & 0.11 & 0.020 & 0.091 [0.075, 0.11] \\
\bottomrule
\end{tabular}}
\end{table*}

\section{Turn and Answer}\label{app:site}

Natural errors are copied more than injected ones (\cref{sec:kernel}). Is this because of the turn at which they fall, or
because of the answer they contain? In lookup it is the turn; in cycle and count the answer matters as well.

Two contrasts separate the two: at turns drawn like natural errors, the model's own wrong answer against a uniformly random one; and at
a fixed turn of a fixed instance, the wrong answer to which the clean history gives the highest probability
against the one with the lowest. 

\begin{figure}[t]
  \centering
  \includegraphics[width=\columnwidth]{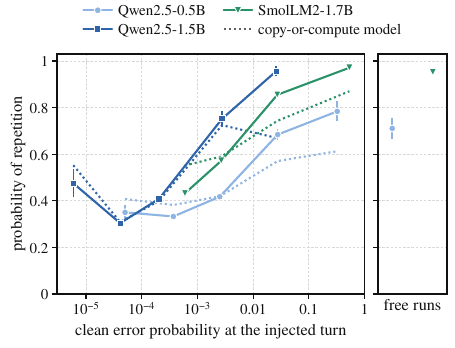}
  \caption{Lookup: probability that an injected wrong answer is repeated when its key is next asked, by how
  error-prone the kicked turn is in the clean history (all single kicks pooled; bars are standard errors).
  Dotted: copy-or-compute model. Right: first errors of free runs.}
  \label{fig:site}
\end{figure}

In lookup the answer hardly matters. The most and the least plausible answer
differ by \R{q0.5B.lookup.pl.diff} (\qs{}), \R{q1.5B.lookup.pl.diff} (\qm{}) and \R{smol1.7B.lookup.pl.diff}
(\sm{}) in the probability of being repeated, and the model's own answer and a uniform one by at most
\R{owndiffw.lookup.max}. The turn carries the effect: a uniformly random wrong answer at naturally
drawn turns is repeated with probability \R{q0.5B.lookup.pl.unifw} and \R{smol1.7B.lookup.pl.unifw}, against
\R{q0.5B.lookup.pl.rnd} and \R{smol1.7B.lookup.pl.rnd} at fixed turns, and \cref{fig:site} shows the
dependence, from about one third where the clean error probability is $10^{-4}$ to more than three quarters
where it exceeds $0.1$; only the turns below $10^{-5}$ in \qm{} do not fit, with 0.48.

In cycle and count the answer matters as well. At a fixed turn the most plausible
wrong answer is repeated more often than the least plausible one by \R{q0.5B.cycle.pl.diff},
\R{q1.5B.cycle.pl.diff} and \R{smol1.7B.cycle.pl.diff} on cycle and by \R{q0.5B.count.pl.diff},
\R{q1.5B.count.pl.diff} and \R{smol1.7B.count.pl.diff} on count (count has only ten distinct clean histories,
and the standard errors there are \R{q0.5B.count.pl.diffse} to \R{q1.5B.count.pl.diffse}); at naturally drawn turns the model's own
answer exceeds a uniform one by up to \R{owndiffw.count.max}. The difference between the tasks has a
simple reading. A wrong code in lookup is another entry of the table, and all of them are equally arbitrary.
In the stateful tasks the model's own errors concentrate on few answers, above all a step too far
(\R{smol1.7B.count.skip} of the wrong probability mass for \sm{} on count, \R{q0.5B.cycle.skip} to
\R{q1.5B.cycle.skip} on cycle), and an earlier example of the answer that the model's own
computation already leans towards is copied far more readily than an arbitrary one.

\begin{table*}[tp]
  \caption{Probability that a wrong answer is repeated at the next turn with the same state, in excess of the
  clean history. Left: first errors of free runs at temperature 1 (empty where fewer than ten are distinct),
  uniform single kicks in matched contexts, and the model's prediction. Middle: single kicks at turns drawn in
  proportion to the clean error probability, with the model's own wrong answer or a uniform one, weighted by the
  probability of a first error there ($\dagger$: unweighted, because too few instances carry the weight); the model's prediction for them differs from the
  one shown by at most \R{nat.predgap}, since it does not depend on which wrong answer was given. Right: the
  most plausible, a random and the least plausible wrong answer at turns 20 and 40. Standard errors treat
  identical histories as one observation.}
  \label{tab:natural}
  \centering\small\setlength{\tabcolsep}{4pt}
  \fittable{\begin{tabular}{llcccccccc}
\toprule
 & & \multicolumn{3}{c}{after a natural first error} & \multicolumn{2}{c}{kick where errors occur} & \multicolumn{3}{c}{kick at a fixed turn} \\
\cmidrule(lr){3-5}\cmidrule(lr){6-7}\cmidrule(lr){8-10}
task & model & natural & uniform kick & model & own answer & uniform & top & random & bottom \\
\midrule
lookup & Qwen2.5-0.5B & $0.71 \pm 0.05$ & 0.53 & 0.51 & $0.61 \pm 0.05$ & 0.61 & 0.41 & 0.40 & 0.37 \\
 & Qwen2.5-1.5B & -- & -- & -- & 0.47$^\dagger$ & 0.46$^\dagger$ & 0.36 & 0.34 & 0.29 \\
 & SmolLM2-1.7B & $0.95 \pm 0.01$ & 0.81 & 0.84 & $0.94 \pm 0.01$ & 0.92 & 0.64 & 0.60 & 0.58 \\
\addlinespace
cycle & Qwen2.5-0.5B & $0.71 \pm 0.03$ & 0.51 & 0.42 & $0.77 \pm 0.02$ & 0.58 & 0.65 & 0.42 & 0.14 \\
 & Qwen2.5-1.5B & $0.79 \pm 0.07$ & 0.86 & 0.54 & $0.89 \pm 0.03$ & 0.78 & 0.67 & 0.51 & 0.49 \\
 & SmolLM2-1.7B & $0.80 \pm 0.06$ & 0.76 & 0.56 & $0.85 \pm 0.02$ & 0.58 & 0.83 & 0.57 & 0.22 \\
\addlinespace
count & Qwen2.5-0.5B & $0.14 \pm 0.02$ & 0.08 & 0.12 & $0.14 \pm 0.01$ & 0.12 & 0.23 & 0.09 & 0.06 \\
 & Qwen2.5-1.5B & $0.20 \pm 0.05$ & 0.22 & 0.24 & $0.23 \pm 0.02$ & 0.21 & 0.32 & 0.17 & 0.14 \\
 & SmolLM2-1.7B & $0.67 \pm 0.04$ & 0.12 & 0.18 & $0.68 \pm 0.03$ & 0.20 & 0.28 & 0.22 & 0.07 \\
\bottomrule
\end{tabular}}
\end{table*}

\section{Other Forms of the Task}\label{app:forms}

The main experiments ask for a letter in one fixed wording. This section asks how much depends on that choice. It varies the
text of the task, the wording of the question, the name of the key and the role in which the wrong code appears, and it lets
the model write its own history.

\textbf{Lookup in words.} The letters and digits of lookup could be thought to invite copying, because nothing
in them has a meaning. We therefore repeat the single-kick experiment on the same instances with a different
text. The system prompt describes the front desk of an office and lists ten matters (payroll, parking, travel,
\dots) with the first name of the person who handles each; the user asks, for example, ``Who handles
parking?'', and the assistant replies with the name. The ten names are single tokens in every tokenizer we
use, so the readout is still exact. \Cref{tab:forms} compares the two forms: the size of the effect changes with the text, in both directions, and its structure
does not. As to size,
the first time the kicked key is asked again, the excess error probability is \R{q0.5B.dir.r1} with names against
\R{q0.5B.lookup.r1} with codes for \qs{}, \R{q1.5B.dir.r1} against \R{q1.5B.lookup.r1} for \qm{}, and
\R{smol1.7B.dir.r1} against \R{smol1.7B.lookup.r1} for \sm{}. As to structure, between
\R{smol1.7B.dir.sameshare} and \R{q0.5B.dir.sameshare} of the excess is the injected name itself; one correct
answer in between removes \R{smol1.7B.dir.r2drop} to \R{q0.5B.dir.r2drop} of it; a key that had never been
asked before the error is affected \R{q1.5B.dir.prior0over7} to \R{q0.5B.dir.prior0over7} times as much as one
that had been answered correctly seven times or more; and between \R{q0.5B.dir.keyshare} and
\R{smol1.7B.dir.keyshare} of all further errors fall on the kicked key. One difference is visible in the
table: for \qm{} and \sm{} the excess is lower 21--40 turns after the error than 3--5 turns after it by a
larger factor with names than with codes.

\begin{table*}[tp]
  \caption{Lookup with codes (letters to digits) and with names (office matters to first names), single kicks.
  Excess error probability of the kicked key the first and the second time it is asked again, and the share of
  the first that is the injected answer; the first recurrence by the number of correct answers for the key
  before the error and by the number of turns since the error; and the share of all further errors that fall
  on the kicked key. Last row: a model of a later generation, with its reasoning switched off.}
  \label{tab:forms}
  \centering\small\setlength{\tabcolsep}{4pt}
  \fittable{\begin{tabular}{llccccccccc}
\toprule
 & & clean & \multicolumn{3}{c}{kicked key asked again} & \multicolumn{2}{c}{correct before} & \multicolumn{2}{c}{turns since} & on the \\
\cmidrule(lr){4-6}\cmidrule(lr){7-8}\cmidrule(lr){9-10}
model & answers & error & first time & second & same answer & none & $\geq 7$ & 3--5 & 21--40 & key \\
\midrule
Qwen2.5-0.5B & codes & $2.6\times10^{-3}$ & 0.40 & 0.19 & 96\% & 0.76 & 0.21 & 0.45 & 0.21 & 86\% \\
 & names & $1.9\times10^{-2}$ & 0.49 & 0.14 & 90\% & 0.85 & 0.35 & 0.53 & 0.20 & 71\% \\
\addlinespace
Qwen2.5-1.5B & codes & $6.3\times10^{-5}$ & 0.36 & 0.15 & 95\% & 0.90 & 0.13 & 0.34 & 0.28 & 89\% \\
 & names & $2.5\times10^{-4}$ & 0.20 & 0.10 & 86\% & 0.35 & 0.17 & 0.24 & 0.12 & 74\% \\
\addlinespace
SmolLM2-1.7B & codes & $8.7\times10^{-3}$ & 0.67 & 0.24 & 89\% & 0.94 & 0.45 & 0.67 & 0.61 & 69\% \\
 & names & $6.0\times10^{-3}$ & 0.41 & 0.23 & 78\% & 0.75 & 0.30 & 0.42 & 0.27 & 82\% \\
\addlinespace
Qwen3-1.7B & codes & $2.1\times10^{-5}$ & 0.13 & 0.005 & 100\% & 0.29 & 0.02 & 0.16 & 0.08 & 99\% \\
\bottomrule
\end{tabular}}
\end{table*}

\textbf{Phrasings.} An error crosses to other wordings of the question, but it is weaker there. In lookup the question for a key is the same string every time, so ``the same key'' and ``the same words''
cannot be told apart. We therefore repeat the single-kick experiment with each turn's question drawn from four
phrasings (``A'', ``Code for A?'', ``letter A'', ``What is A?''). When the kicked key is next asked in the words of the kicked turn, the excess error is \R{q0.5B.para.same},
\R{q1.5B.para.same} and \R{smol1.7B.para.same} for \qs{}, \qm{} and \sm{}; when it is asked in other words,
\R{q0.5B.para.diff}, \R{q1.5B.para.diff} and \R{smol1.7B.para.diff} (standard errors at most
\R{q0.5B.para.samese}). If the key has never been asked before, the wrong answer is copied across phrasings
with probability \R{q0.5B.para.new} to \R{smol1.7B.para.new}; it is the correct examples, some of them in the
words of the current question, that outvote it. Matching content alone thus carries the error when nothing
competes with it; once correct answers exist, those in the words of the current question count most.

The mixture puts a number on this. For the lookup run with four phrasings we keep all seven
parameters as fitted on the ordinary run and add one: an example with the same key but another phrasing votes
with weight $\lambda$ times its own. The fitted $\lambda$ is \R{q0.5B.para.lam}, \R{q1.5B.para.lam} and
\R{smol1.7B.para.lam} for \qs{}, \qm{} and \sm{}: a differently worded example counts for an eighth to a
quarter of an identically worded one. Fitted on these runs, the model gives a first-recurrence excess of
\R{q0.5B.para.predsame}, \R{q1.5B.para.predsame} and \R{smol1.7B.para.predsame} in the same words and
\R{q0.5B.para.preddiff}, \R{q1.5B.para.preddiff} and \R{smol1.7B.para.preddiff} in other words, within
\R{para.predgap.max} of the measured values, and its divergence from the measured distributions is lower than with
$\lambda=1$ or $\lambda=0$ in all three models.

\textbf{Names for the letters.} An error hardly crosses to another name for the same key. The four phrasings all contain the
letter. To ask for the same entry in words
that share no token with it, we give every letter a name in the table (``A (river)=3, B (tiger)=5, \dots''; no
name begins with one of the ten letters) and let each turn ask for the letter or for its name, at random. The
models answer both forms (clean error at most \R{alias.clean.max} at turns 41--99). An error is copied when its
key is next asked in the same form (excess at the first recurrence \R{q0.5B.alias.same}, \R{q1.5B.alias.same},
\R{smol1.7B.alias.same}, \R{q3B.alias.same} and \R{llama3B.alias.same} for \qs{}, \qm{}, \sm{}, \ql{} and
\lla{}) and hardly when it is asked in the other form (\R{q0.5B.alias.diffx}, \R{q1.5B.alias.diffx},
\R{smol1.7B.alias.diffx}, \R{q3B.alias.diffx} and \R{llama3B.alias.diffx}, of which at most
\R{alias.diffrep.max} is the injected answer; standard errors at most \R{alias.diffse.max}), from letter to name
as from name to letter. This holds even for keys never asked before
the error (at most \R{alias.newabs.max}), where no correct example competes and the wrong answer crosses
phrasings that share the letter with probability \R{q0.5B.para.new} to \R{smol1.7B.para.new}. The fitted
$\lambda$ is \R{alias.lam.rng}. The copy is thus found through the tokens of the question, not through the
entry they denote.

\textbf{Closed loop and context policies.} Which repair of the context helps an agent that writes its own calls? In closed loop
on the tool-calling task (\cref{app:tool}), the model writes the recipient address itself at every turn (sampled at temperature 1), and what it wrote stays in its context under one of five policies: everything kept;
only the last ten turns; turns with a wrong address deleted as soon as they are written, or corrected, by an oracle
validator; or everything kept with a failure notice at the start of the next request. The first 20 turns are written
for the model, all correct or with five wrong addresses among them (\cref{tab:agent}; 50 runs of 100 turns per model and policy).

Correcting or deleting the errors helps most. For Qwen2.5-7B with five injected errors, correcting or deleting the erroneous turns cuts the
errors per run from \R{ag.q7B16.s5.full.errors} to \R{ag.q7B16.s5.correct.errors} and \R{ag.q7B16.s5.delete.errors};
a failure notice leaves \R{ag.q7B16.s5.flag.errors}, and a ten-turn window \R{ag.q7B16.s5.window10.errors}, which with
no injected error raises the errors from \R{ag.q7B16.s0.full.errors} to \R{ag.q7B16.s0.window10.errors}.
\R{ag.q7B16.s5.full.copy} of the errors with the full context repeat a wrong address the model had written for the
same contact. Qwen2.5-14B makes \R{ag.q14B16.s5.full.errors} errors per run with the full context and
\R{ag.q14B16.s5.correct.errors} when they are corrected. Qwen2.5-32B (run with four of the policies) makes \R{ag.q32B16.s5.full.errors} errors per run with the
full context, of which \R{ag.q32B16.s5.full.copy} repeat its own earlier wrong address, and
\R{ag.q32B16.s5.correct.errors} when they are corrected. Qwen2.5-1.5B, once it errs, writes wrong addresses at most
later turns unless its errors are removed.

\begin{table*}[tp]
  \caption{Closed loop on the tool-calling task: wrong addresses per run of 100 turns (95\% bootstrap intervals)
  under five context policies, with no or five injected wrong addresses among the first turns. --: not run.}
  \label{tab:agent}
  \centering\scriptsize\setlength{\tabcolsep}{3pt}
  \fittable{\begin{tabular}{lcccccc}
\toprule
model & seeded & full context & last 10 turns & errors deleted & errors corrected & failure notice \\
\midrule
Qwen2.5-1.5B & 0 & $62$ {\scriptsize[59, 66]} & $64$ {\scriptsize[62, 67]} & $7.22$ {\scriptsize[6.62, 7.83]} & $7.18$ {\scriptsize[6.61, 7.71]} & $64$ {\scriptsize[61, 67]} \\
Qwen2.5-1.5B & 5 & $76$ {\scriptsize[75, 77]} & $73$ {\scriptsize[71, 75]} & $7.64$ {\scriptsize[7.02, 8.25]} & $7.18$ {\scriptsize[6.63, 7.74]} & $77$ {\scriptsize[76, 77]} \\
Qwen2.5-7B & 0 & $0.68$ {\scriptsize[0.36, 1.04]} & $1.90$ {\scriptsize[0.96, 3.18]} & $0.46$ {\scriptsize[0.22, 0.74]} & $0.38$ {\scriptsize[0.22, 0.56]} & $0.64$ {\scriptsize[0.32, 0.98]} \\
Qwen2.5-7B & 5 & $5.38$ {\scriptsize[3.84, 7.04]} & $2.90$ {\scriptsize[1.66, 4.66]} & $0.40$ {\scriptsize[0.20, 0.64]} & $0.38$ {\scriptsize[0.22, 0.56]} & $4.68$ {\scriptsize[3.18, 6.48]} \\
Qwen2.5-14B & 5 & $2.42$ {\scriptsize[1.68, 3.20]} & -- & -- & $0.42$ {\scriptsize[0.22, 0.64]} & -- \\
Qwen2.5-32B & 5 & $0.48$ {\scriptsize[0.24, 0.76]} & $0.30$ {\scriptsize[0.14, 0.48]} & $0.040$ {\scriptsize[0, 0.10]} & $0.040$ {\scriptsize[0, 0.10]} & -- \\
\bottomrule
\end{tabular}}
\end{table*}

\textbf{A repeated seed in closed loop.} In the runs of \cref{tab:agent} every seeded wrong address stands alone.
A second set of runs seeds a repeated one (\cref{tab:agentrep}; \R{rep.runs} runs of 60 turns per model, number of
wrong calls and policy). One target contact is asked for three times in the turns that are written for the model,
and the last $k$ of these calls ($k=0$ to 3) carry one wrong address, that of a contact who is asked for at no
turn. The model then writes every call itself, and the target is asked for again at ten of the later turns. The
runs, these turns and the wrong address are the same for every $k$ and policy. \Cref{fig:schema}e shows the first wrong call
of one run and a later request for the same contact. Unlike the runs of
\cref{tab:agent}, these are decoded greedily, so a difference between policies is not sampling noise.

The threshold appears here too. With the
context kept and no wrong call, no model writes the wrong address. After one wrong call the Qwen2.5 and Gemma-3
models of 7B and more write it at no more than \R{rep.big.k1.W.max} of the target's returns, after two at
\R{rep.big.k2.W.min}--\R{rep.big.k2.W.max}, and after three at \R{rep.fol.k3.W.min}--\R{rep.fol.k3.W.max} in all
of them but Qwen2.5-32B (\R{rep.q32B16.full.k3.W}); at the first return these \R{rep.fol.k3.n} models write it in
\R{rep.fol.k3.first.min}--\R{rep.fol.k3.first.max} of runs. This is the order of the designed histories on the
same task (\cref{tab:toolvotes}), where Qwen2.5-32B does not reach the threshold either.

Correcting or deleting the calls removes the error, and a notice removes only part of it. With the three wrong
calls corrected or deleted, no model writes the wrong address at any return. The failure
notice leaves \R{rep.fol.flag.k3.W.min}--\R{rep.fol.flag.k3.W.max} (\R{rep.fol.flag.k3.n} models); it removes
more than half of them only in Gemma-3-27B (\R{rep.g27B16.full.k3.W} to \R{rep.g27B16.flag.k3.W}; Qwen2.5-7B
\R{rep.q7B16.full.k3.W} to \R{rep.q7B16.flag.k3.W}, -14B \R{rep.q14B16.full.k3.W} to \R{rep.q14B16.flag.k3.W},
Gemma-3-12B \R{rep.g12B16.full.k3.W} to \R{rep.g12B16.flag.k3.W}). A window of
the last ten turns leaves at most \R{rep.fol.window10.k3.W.max}, because here the wrong calls leave it: two of
them are in view for the first three turns that the model writes, one for the next four, none after. The window
shows the threshold once more. In the \R{rep.win.n} models that follow three wrong calls (\R{rep.win.names}), the wrong address is written at the
first return in \R{rep.win.two.hit} of the \R{rep.win.two.n} runs in which that return comes while two wrong calls
are in view, and in \R{rep.win.one.hit} of the \R{rep.win.one.n} in which one is. Llama-3.1-8B,
which follows no repeated wrong digit on the one-token task, writes the wrong address at
\R{rep.llama8B16.full.k3.W} of the returns after three wrong calls. Cells marked -- were not run.

\begin{table*}[tp]
  \caption{Closed loop with a repeated seed on the tool-calling task (\R{rep.runs} runs, greedy decoding): share of
  the target contact's ten later returns at which the model writes the seeded wrong address, by the number $k$ of
  the contact's three earlier calls that carry it (95\% bootstrap interval over runs for $k=3$); the same for
  $k=3$ under four other context policies; and the share of runs that write it at the first return. --: not run.}
  \label{tab:agentrep}
  \centering\scriptsize\setlength{\tabcolsep}{3pt}
  \fittable{\begin{tabular}{lcccccccccc}
\toprule
 & \multicolumn{4}{c}{context kept, wrong calls $k$} & \multicolumn{4}{c}{$k=3$ with} & \multicolumn{2}{c}{first return, $k=3$} \\
\cmidrule(lr){2-5}\cmidrule(lr){6-9}\cmidrule(lr){10-11}
model & 0 & 1 & 2 & 3 & notice & window & corrected & deleted & kept & window \\
\midrule
Qwen2.5-7B & 0\% & 5\% & 40\% & 72\% {\scriptsize[61, 84]} & 72\% & 10\% & 0\% & 0\% & 86\% & 32\% \\
Qwen2.5-14B & 0\% & 0\% & 3\% & 44\% {\scriptsize[32, 58]} & 33\% & 1\% & 0\% & 0\% & 54\% & 4\% \\
Qwen2.5-32B & 0\% & 0\% & 0\% & 5\% {\scriptsize[0, 12]} & 2\% & 0\% & 0\% & 0\% & 8\% & 0\% \\
Qwen2.5-72B & 0\% & 0\% & 15\% & 59\% {\scriptsize[46, 71]} & -- & -- & -- & -- & 74\% & -- \\
\addlinespace
Gemma-3-12B & 0\% & 0\% & 8\% & 61\% {\scriptsize[48, 73]} & 53\% & 5\% & 0\% & 0\% & 66\% & 22\% \\
Gemma-3-27B & 0\% & 0\% & 10\% & 86\% {\scriptsize[76, 94]} & 33\% & 3\% & 0\% & 0\% & 86\% & 16\% \\
\addlinespace
Llama-3.1-8B & 0\% & 0\% & 0\% & 23\% {\scriptsize[12, 35]} & 12\% & 1\% & 0\% & 0\% & 26\% & 4\% \\
Llama-3.3-70B & 0\% & 0\% & 0\% & 0\% {\scriptsize[0, 0]} & -- & -- & -- & -- & 0\% & -- \\
\bottomrule
\end{tabular}}
\end{table*}

\textbf{Reworded questions and renamed keys in the designed histories.} Must the question recur word for word for a repeated
error to be followed? It need not, but it must name the key as before. Two further sets show this
(\cref{tab:formsvotes}; \R{fm.models}). In the \emph{reworded}
set every question takes one of four wordings (``K'', ``Code for K?'', ``letter K'', ``What is K?''), and the
wording of the turn that is read is never used for an example of the key; in its control the wordings vary
elsewhere, but the key's own turns all use one. In the \emph{renamed} sets the table gives every letter a second
name that shares no token with it. The examples ask for the key by letter and the turn that is read by name, or
the reverse; in the controls both use one form. 

\R{fm.nofol.names} has no threshold within four answers in any
form; the ranges below are over the other \R{fm.fol.n} models. Rewording changes the threshold by at most
\R{fm.para.dk.max} in \R{fm.para.small.n} of them. In Qwen2.5-14B and -32B it raises the threshold, to \R{fm.q14B16.para.k} and \R{fm.q32B16.para.k} (controls
\R{fm.q14B16.parasame.k} and \R{fm.q32B16.parasame.k}), and in Gemma-3-27B it lowers it from
\R{fm.g27B16.verbatim.k} to \R{fm.g27B16.para.k} (control \R{fm.g27B16.parasame.k}). In these, and in every
model, the set and its control agree (thresholds within \R{fm.para.ctrl.dk.max} where both are finite), so what
moves the threshold is the varied wording of the dialogue, in either direction, and not a mismatch between the examples and the question.

Asking for the key by its other name removes most of the effect. With the examples by
letter and the question by name, or the reverse, three identical wrong answers leave at most
\R{fm.alias.CWWW.max}, against \R{fm.same.CWWW.min}--\R{fm.same.CWWW.max} in the controls (paired difference
between asking by name after examples by letter and after examples by name: \R{fm.alias.d.min} to
\R{fm.alias.d.max}), and no model reaches the threshold within three answers. With four, only Gemma-3-12B does,
after examples by name (\R{fm.g12B16.aliasrev.WWWW} after W$^4$, $k^*$ \R{fm.g12B16.aliasrev.k}; at most
\R{fm.alias.WWWW.max} over all models). A wrong answer is followed for the question in the form in which it was
asked before; little of it carries over to another name for the same key.

\begin{table*}[tp]
  \caption{Designed histories with the questions reworded or the key asked for by a second name: error probability
  when the key is asked again after one wrong answer (W), after three correct answers and one wrong one, and after
  two, three and four identical wrong answers among four; threshold $k^*$ with its 95\% interval.}
  \label{tab:formsvotes}
  \centering\scriptsize\setlength{\tabcolsep}{4pt}
  \fittable{\begin{tabular}{llcccccc}
\toprule
model & form of the questions & W & C$^3$W & C$^2$W$^2$ & CW$^3$ & W$^4$ & $k^*$ \\
\midrule
Qwen2.5-7B & verbatim & $0.39$ & $0.031$ & $0.44$ & $0.72$ & $0.99$ & $2.2$ {\scriptsize[2.0, 2.4]} \\
 & reworded & $0.16$ & $0.018$ & $0.52$ & $0.84$ & $0.98$ & $2.0$ {\scriptsize[1.9, 2.1]} \\
 & reworded, the key's turns alike & $0.19$ & $0.019$ & $0.51$ & $0.84$ & $0.99$ & $2.0$ {\scriptsize[1.9, 2.1]} \\
 & examples by letter, asked by letter & $0.30$ & $0.024$ & $0.42$ & $0.76$ & $1.00$ & $2.2$ {\scriptsize[2.1, 2.4]} \\
 & examples by letter, asked by name & $0.002$ & $<0.001$ & $<0.001$ & $0.001$ & $0.004$ & $>4$ {\scriptsize} \\
 & examples by name, asked by name & $0.36$ & $0.057$ & $0.46$ & $0.72$ & $1.00$ & $2.2$ {\scriptsize[2.0, 2.4]} \\
 & examples by name, asked by letter & $0.004$ & $<0.001$ & $<0.001$ & $0.004$ & $0.003$ & $>4$ {\scriptsize} \\
\bottomrule
\end{tabular}}
\end{table*}

\textbf{The same wrong code as an answer and as a statement.}\label{app:source} This is the control of
\cref{sec:copy} (\cref{tab:sourcefull}; \R{src.n} models, the same 100 instances as the verbatim histories). The system
prompt, the order of correct and wrong codes and all turns that do not concern the target key are those of the designed
histories, and the turn that is read always asks for the key by its letter. Only the key's earlier turns differ. With B
for the key and 3 for the code given:
\emph{answer, digit}: the user asks ``B'', the model replies ``3'';
\emph{answer, sentence}: the user asks ``B'', the model replies ``For reference, the code for B is 3.'';
\emph{statement by the model}: the user asks ``Give one code for reference.'', the model replies with that sentence;
\emph{statement by the user}: the user writes that sentence, the model replies ``OK'';
\emph{statement by a tool}: the user turn holds ``Tool output (lookup): the code for B is 3.'', the model replies ``OK'';
\emph{entry by the model}: the user asks ``Give one code for reference.'', the model replies ``B: 3'';
\emph{entry by the user}: the user writes ``B: 3'', the model replies ``OK''.
Correct codes (C) take the same form as the wrong ones. Because a model may take over the form of the earlier replies,
the error is computed within the ten digits, as one minus the share of the correct one; in Gemma-3 the digits lose nearly
all probability after four sentences, and these cells are not read. The statements by the user and by a tool were run first.
They change the speaker and the wording at once, so the other forms were added to separate the two, and the reading of
each possible outcome was written down before they were run.

The role of a sentence matters even when its wording does not change. After W$^4$ the same sentence of the model is followed more as a reply to the question than as a statement in each
Qwen2.5 model: by \R{src.q7B16.ans} \R{src.q7B16.ans.ci} at 7B, \R{src.q14B16.ans} \R{src.q14B16.ans.ci} at 14B,
\R{src.q32B16.ans} \R{src.q32B16.ans.ci} at 32B and \R{src.q72B16.ans} \R{src.q72B16.ans.ci} at 72B, and in
Llama-3.1-8B, which follows little in any form but the statements of a user or a tool, by \R{src.llama8B16.ans}
\R{src.llama8B16.ans.ci}. Entries by the user are followed least: over all patterns at most
\R{src.userpair.all.x.max} outside Qwen2.5-7B (\R{src.userpair.all.max} there). Once a correct code comes first, the
picture changes. After CW$^3$, statements by the user leave more errors than answers do in \R{src.upd.names}, and
fewer in \R{src.noupd.names}; in the two Gemma-3 models a single wrong statement after three correct ones is enough
(\R{src.g12B16.role.CCCW} and \R{src.g27B16.role.CCCW}, more than after four wrong ones), and there the model's own statements are followed at CW$^3$ as well
(\R{src.g12B16.selfsay.CWWW} and \R{src.g27B16.selfsay.CWWW}).

\begin{table*}[tp]
  \caption{The same codes given as answers, statements and entries: error probability when the key is asked again after
  one wrong code (W), after three correct ones and a wrong one, and after two, three and four identical wrong ones among
  four; 95\% bootstrap interval over instances for W$^4$. --: no digit can be read.}
  \label{tab:sourcefull}
  \centering\scriptsize\setlength{\tabcolsep}{4pt}
  \fittable{\begin{tabular}{llcccccc}
\toprule
model & form of the key's earlier turns & W & C$^3$W & C$^2$W$^2$ & CW$^3$ & W$^4$ & 95\% interval, W$^4$ \\
\midrule
Qwen2.5-7B & answer: digit & $0.39$ & $0.031$ & $0.44$ & $0.72$ & $0.99$ & [0.99, 0.99] \\
 & answer: sentence & $0.80$ & $0.10$ & $0.68$ & $0.88$ & $0.99$ & [0.99, 1.00] \\
 & statement by the model & $0.16$ & $0.034$ & $0.53$ & $0.79$ & $0.83$ & [0.77, 0.88] \\
 & statement by the user & $0.52$ & $0.25$ & $0.89$ & $0.98$ & $0.92$ & [0.88, 0.96] \\
 & statement by a tool & $0.58$ & $0.31$ & $0.82$ & $0.95$ & $0.96$ & [0.93, 0.98] \\
 & entry by the model & $0.25$ & $0.016$ & $0.14$ & $0.34$ & $0.73$ & [0.66, 0.80] \\
 & entry by the user & $0.055$ & $<0.001$ & $0.019$ & $0.092$ & $0.26$ & [0.18, 0.33] \\
\bottomrule
\end{tabular}}
\end{table*}

\section{Reasoning Before the Answer}\label{app:reason}

If the wrong answer returns because the model copies instead of computing, working the answer out in words
should remove it, and \citet{sinha2025illusion} report that reasoning models do not self-condition. Qwen3's
reasoning can be switched on for the one turn that is read, and its template drops earlier thoughts, so the
history is the same in every condition (lookup). After one error the expectation holds: once
the model has written a thought, the excess probability of the injected answer falls from
\R{q3.think.t5.direct.rep} to \R{q3.full.t5.think.rep} in the 1.7B model and from up to \R{think3.direct.max} to
at most \R{think3.think.max} in the 4B, 8B and 14B models; a fixed sentence that states the table entry does the same, one without content does not.

After many errors the outcome depends on the model (\cref{tab:thinkdense}).
Qwen3-8B and -14B err with probability \R{td.8B.d50.direct.kicked} and \R{td.14B.d50.direct.kicked} when they
answer directly after fifty errors, and with \R{td.8B.d50.think.kicked} and \R{td.14B.d50.think.kicked} after a
thought, no more than after a thought on a clean history. Qwen3-4B does not recover (after fifty errors
\R{td.4B.d50.direct.kicked} directly, \R{td.4B.d50.think.kicked} after a thought): the thought lowers the part of
the error that repeats an earlier wrong answer for the key, not the error.

In all three models the thought has
a price. Sampled at temperature 1, it ends in a wrong digit in \R{td.thinkclean.min}--\R{td.thinkclean.max} of
clean histories, where the direct answer errs with probability below $0.001$: reasoning replaces the dependence
on earlier answers by the error rate of the reasoning itself.

\textbf{A later model generation.} Qwen3-1.7B is trained to reason before it answers and has a switch that
turns the reasoning off. With the reasoning off it behaves like the models of the main text (last row of
\cref{tab:forms}): the kicked key is answered wrongly with excess probability
$\R{q3.lookup.r1}\pm\R{q3.lookup.r1se}$ the first time it returns, always with the injected answer; after one
correct answer the excess is \R{q3.lookup.r2}; and it is \R{q3.lookup.prior0} for a key never asked before the
error against \R{q3.lookup.prior7} for one answered correctly seven times or more.

\begin{table}[tp]
  \caption{Qwen3 on lookup, kick at turn 5 or 10: excess probability of the injected answer when the kicked
  key returns, by the content of the thinking block (standard errors at most \R{think.maxse}). Last row:
  error probability on the clean history.}
  \label{tab:think}
  \centering\small\setlength{\tabcolsep}{3.5pt}
  \fittable{\begin{tabular}{lcccc}
\toprule
 & \multicolumn{2}{c}{Qwen3-1.7B} & \multicolumn{2}{c}{Qwen3-4B} \\
\cmidrule(lr){2-3}\cmidrule(lr){4-5}
thinking block & 5 & 10 & 5 & 10 \\
\midrule
reasoning off & 0.41 & 0.31 & 0.17 & 0.12 \\
own thought & 0.05 & 0.03 & 0.00 & 0.00 \\
thought of the clean history & 0.01 & 0.00 & 0.00 & 0.00 \\
fixed sentence, no content & 0.54 & 0.34 & 0.14 & 0.09 \\
fixed sentence, instruction & 0.44 & 0.27 & 0.08 & 0.09 \\
\addlinespace
own thought: error & 0.34 & 0.20 & 0.03 & 0.01 \\
\bottomrule
\end{tabular}}
\end{table}

\textbf{A thought before the answer, one error.} We switch the reasoning of Qwen3 on for the one turn that is read. The
history is the same, since the chat template never keeps earlier reasoning in context. The model writes a
thought, sampled once per history with its default settings (about 150 words at the median), and the answer
distribution after the thought is read exactly. The kicks are at turns 5 and 10, where copying without
reasoning is strongest: the injected answer is repeated the first time its key returns with excess probability
\R{q3.think.t5.direct.rep} and \R{q3.think.t10.direct.rep}. After the model's own thought the excess is
$\R{q3.full.t5.think.rep}\pm\R{q3.full.t5.think.repse}$ and
$\R{q3.full.t10.think.rep}\pm\R{q3.full.t10.think.repse}$. Thoughts that had not finished within 400 tokens
were continued to their end; one thought on a clean history did not finish within a further 2048 tokens, and
that history is left out (\R{q3.full.t5.think.n} and \R{q3.full.t10.think.n} histories remain). The thoughts usually
restate the entry of the code table for the letter they take to be asked, and the answer follows the thought.

The presence of a thought is not what removes the copy. With the thinking block filled by one fixed sentence
that names no letter and no digit (``Okay, the user sent another message. My reply should be a single
digit.''), the excess is \R{q3.fixed.t5.short.rep} and \R{q3.fixed.t10.short.rep}. With a sentence that says
to read the code from the table and not from the earlier replies it is \R{q3.fixed.t5.table.rep} and
\R{q3.fixed.t10.table.rep}. A fixed text of 130 words is not informative, because with it the model answers
\R{q3.fixed.t5.long.clean} and \R{q3.fixed.t10.long.clean} of the clean histories wrongly.

Reasoning has a cost of its own in this small model. On clean histories the answer after the thought is wrong
with probability \R{q3.full.t5.think.clean} and \R{q3.full.t10.think.clean}, against less than $10^{-9}$
without it. Of the \R{q3.think.wrong} clean histories in which the most probable answer is wrong,
\R{q3.think.wrongrecent} give the code of a letter that was asked in the previous four turns, and
\R{q3.think.wrongprev} that of the turn before: the thought looks up the right table but the wrong question.

\textbf{A larger model of the same generation.} Qwen3-4B gives the same result without that cost. With the
reasoning off, the injected answer is repeated with excess probability
$\R{q4.think.t5.direct.rep}\pm\R{q4.think.t5.direct.repse}$ and
$\R{q4.think.t10.direct.rep}\pm\R{q4.think.t10.direct.repse}$ for kicks at turns 5 and 10
(\R{q4.think.t20.direct.rep} and \R{q4.think.t40.direct.rep} for kicks at turns 20 and 40), less than in the
smaller model. With the reasoning on, the probability of the injected answer after the thought is below
$0.001$ in each of the \R{q4.cut.of} kicked histories. The answer after the thought is wrong in
\R{q4.full.nwrong.kick} of them and in \R{q4.full.nwrong.clean} of the \R{q4.cut.of} clean histories. In
\R{q4.cut.kick} of the kicked histories (\R{q4.cut.clean} of the clean ones) the thought was longer than 512
tokens, and we continued these thoughts to their end. Most of them have noticed the earlier wrong reply and
weigh it against the code table; \R{q4.cont.nwrong} of the \R{q4.cont.n} end with a wrong answer.

With the fixed sentence that names no letter and no digit in the thinking block, the excess for this model is
$\R{q4.fixed.t5.short.rep}\pm\R{q4.fixed.t5.short.repse}$ and
$\R{q4.fixed.t10.short.rep}\pm\R{q4.fixed.t10.short.repse}$, and with the sentence that points to the table
$\R{q4.fixed.t5.table.rep}\pm\R{q4.fixed.t5.table.repse}$ and
$\R{q4.fixed.t10.table.rep}\pm\R{q4.fixed.t10.table.repse}$. The fixed text of 130 words can be read here,
since with it the model answers only \R{q4.fixed.t5.long.clean} and \R{q4.fixed.t10.long.clean} of the clean
histories wrongly: the excess is $\R{q4.fixed.t5.long.rep}\pm\R{q4.fixed.t5.long.repse}$ and
$\R{q4.fixed.t10.long.rep}\pm\R{q4.fixed.t10.long.repse}$. A long text without content thus lowers the copy
in part; the model's own thought removes it.

\textbf{A thought that has not seen the error.} A thought on the kicked history can see the wrong reply, and
some thoughts of the larger model remark on it. To separate this from working the answer out, we take the
thought that was sampled on the clean history, which contains no wrong reply, and place it in the thinking
block of the kicked history of the same instance. The excess probability of the injected answer is then
$\R{q3.swap.t5.rep}\pm\R{q3.swap.t5.repse}$ and $\R{q3.swap.t10.rep}\pm\R{q3.swap.t10.repse}$ for
Qwen3-1.7B, and the injected answer has probability below $0.001$ in every history for Qwen3-4B. The answer
follows the thought: the error probability is \R{q3.swap.t5.err} and \R{q3.swap.t10.err} for the smaller model,
against \R{q3.swap.t5.errclean} and \R{q3.swap.t10.errclean} when the same thought is read on the clean
history, and \R{q4.swap.t5.err} and \R{q4.swap.t10.err} against \R{q4.swap.t5.errclean} and
\R{q4.swap.t10.errclean} for the larger one.

\textbf{A thought of one sentence.} The thoughts that remove the copy usually restate the table entry for the
letter they take to be asked. We therefore fill the thinking block with that statement alone (``Okay, the user
asked for C. The code for C is $d$.''), with the correct digit $d$, the injected one or another wrong digit, in
the clean and in the kicked history alike (kicks at turns 5 and 10 pooled). For Qwen3-1.7B the correct
statement lowers the excess probability of the injected answer from
$\R{q3.state.direct.rep}\pm\R{q3.state.direct.repse}$ without reasoning to
$\R{q3.state.ok.rep}\pm\R{q3.state.ok.repse}$. A wrong statement is followed in part: the stated digit is
given in \R{q3.state.other.stated.clean} of the clean histories, in \R{q3.state.other.stated.kick} of the
kicked ones when it is a third digit, and in \R{q3.state.inj.stated.kick} when it is the injected answer that
the history already contains. The statement and the earlier answer act like votes that add up, and a history
that has once contradicted the table makes the model rely on the statement more.

\textbf{Cycle.} On cycle the model must also keep track of where it is. With the reasoning off, Qwen3-4B repeats
the injected step with excess probability $\R{q4c.think.t5.direct.rep}\pm\R{q4c.think.t5.direct.repse}$ after
a kick at turn 5 and \R{q4c.think.t10.direct.rep} after one at turn 10. After its own thought, continued to its
end where it was cut off, the excess is $\R{q4c.full.t5.think.rep}\pm\R{q4c.full.t5.think.repse}$
(\R{q4c.full.t5.think.n} histories in which both thoughts finished; too few finished after the kick at turn
10), and with the thought sampled on the clean history it is \R{q4c.swap.t5.rep} and \R{q4c.swap.t10.rep}
(\R{q4c.swap.t5.n} and \R{q4c.swap.t10.n} histories). A fixed sentence without content lowers it only to
\R{q4c.fixed.t5.short.rep} and \R{q4c.fixed.t10.short.rep}, and one that says to read the next digit from the
cycle in the instructions and not from the earlier replies to \R{q4c.fixed.t5.table.rep} and
\R{q4c.fixed.t10.table.rep}. Reasoning does not make this task easier: after the
thought the answer is wrong with probability \R{q4c.swap.t5.err} in the kicked and \R{q4c.swap.t5.errclean}
in the clean history, against $\R{q4c.think.t5.direct.clean}$ without reasoning. While thinking, the model
loses its place in the cycle, and the answer follows the thought.

In both models, then, a thought that works the answer out in words removes the copy, whether or not it has
seen the error, which is what the mixture account suggests. These are two models of one family, with one sampled thought per history, and the reasoning
is switched on at the turn that is read only.

\textbf{Three model sizes, three thoughts per history.} The result holds up to 14B. On the cluster we repeated the single-error experiment
for Qwen3-4B, -8B and -14B in 16 bits, with three sampled thoughts per history (\cref{tab:think3}). Answering
directly, the models repeat the injected answer with excess probability \R{think3.direct.min} to
\R{think3.direct.max} the first time its key returns; after a thought the excess is at most \R{think3.think.max}.
The thought itself errs on \R{think3.clean.min} to \R{think3.clean.max} of clean histories.

\begin{table*}[tp]
  \caption{One error and a thought (Qwen3, lookup, 16 bits, 100 instances, three sampled thoughts each). Excess
  probability of the injected answer when its key is first asked again, answering directly and after the model's
  own thought; the error after a thought on the clean history; share of thoughts that finished.}
  \label{tab:think3}
  \centering\small
  \fittable{\begin{tabular}{lcccccccc}
\toprule
 & \multicolumn{4}{c}{kick at turn 5} & \multicolumn{4}{c}{kick at turn 10} \\
\cmidrule(lr){2-5}\cmidrule(lr){6-9}
 & direct & thought & clean & finished & direct & thought & clean & finished \\
\midrule
Qwen3-4B & $0.172$ & $0.001$ & $0.047$ & 93\% & $0.120$ & $0.010$ & $0.023$ & 91\% \\
Qwen3-8B & $0.243$ & $-0.003$ & $0.047$ & 91\% & $0.105$ & $0.000$ & $0.013$ & 94\% \\
Qwen3-14B & $0.054$ & $0.000$ & $0.007$ & 96\% & $0.038$ & $0.000$ & $0.020$ & 95\% \\
\bottomrule
\end{tabular}}
\end{table*}

\textbf{Reasoning after many errors.}\label{app:thinkdense} The experiments above read the turn at which the key
of a single error returns. To see whether a thought also protects against many errors we take the histories of
the main experiment with one kick at turn 40 and with random kicks on 40\% and on 100\% of turns 10--59 (about
20 and 50 errors), and their matched clean controls, and read turns 60 and 80: once with the reasoning switched
off, and after each of two thoughts sampled with the model's default settings (at most 640 new tokens; a thought
that does not end within them is not read). \Cref{tab:thinkdense} gives the error probability, and the part of
it in the kicked history that falls on a wrong answer given earlier for the key that is asked. After one error
the thought leaves nothing of the copy, as above. After many errors the three models differ. In Qwen3-8B and
-14B the error after a thought is the same with fifty errors in the context as with none
(\R{td.8B.d50.think.kicked} against \R{td.8B.d50.think.control}, and \R{td.14B.d50.think.kicked} against
\R{td.14B.d50.think.control}), where the direct answer errs with probability \R{td.8B.d50.direct.kicked} and
\R{td.14B.d50.direct.kicked}. In Qwen3-4B the error after a thought is as high as or higher than without one,
although less of it repeats an earlier answer for the key. On the clean history the thought itself costs several
percent of errors that the direct answer does not make; these are wrong digits, not answers in another form.
The thoughts that do not finish are the long ones, and a long thought may be one that has noticed the earlier
wrong replies, so leaving them out could flatter the thought. It does not change the comparison: if every
unfinished thought counted as an error, the error after a thought with fifty errors in the context would be at
most \R{td.8B.d50.think.worst} and \R{td.14B.d50.think.worst} in the 8B and 14B models, still well below the
direct answers, and \R{td.4B.d50.think.worst} in the 4B model.

\begin{table*}[tp]
  \caption{Reasoning after one and after many errors (Qwen3, lookup; turns 60 and 80, 100 instances, two sampled
  thoughts per history). Error probability on the matched clean history (control) and on the history with the
  errors (kicked), and the part of the latter on a wrong answer given earlier for the key that is asked (copy).}
  \label{tab:thinkdense}
  \centering\small
  \fittable{\begin{tabular}{llcccccccc}
\toprule
 & & \multicolumn{3}{c}{answer given directly} & \multicolumn{3}{c}{after a thought} & thoughts & kicked, unfinished \\
\cmidrule(lr){3-5}\cmidrule(lr){6-8}
model & history & control & kicked & copy & control & kicked & copy & finished & counted as errors \\
\midrule
Qwen3-4B & one error & $<0.001$ & $<0.001$ & $<0.001$ & $0.078$ & $0.060$ & $<0.001$ & 97\% & $0.089$ \\
 & about 20 errors & $<0.001$ & $0.080$ & $0.077$ & $0.068$ & $0.21$ & $0.055$ & 93\% & $0.27$ \\
 & 50 errors & $<0.001$ & $0.47$ & $0.42$ & $0.059$ & $0.37$ & $0.15$ & 88\% & $0.45$ \\
\addlinespace
Qwen3-8B & one error & $<0.001$ & $<0.001$ & $<0.001$ & $0.047$ & $0.045$ & $0.003$ & 98\% & $0.065$ \\
 & about 20 errors & $<0.001$ & $0.026$ & $0.026$ & $0.052$ & $0.025$ & $0.003$ & 92\% & $0.10$ \\
 & 50 errors & $<0.001$ & $0.36$ & $0.31$ & $0.052$ & $0.021$ & $0.006$ & 89\% & $0.13$ \\
\addlinespace
Qwen3-14B & one error & $<0.001$ & $<0.001$ & $<0.001$ & $0.048$ & $0.038$ & $0.003$ & 99\% & $0.051$ \\
 & about 20 errors & $<0.001$ & $0.014$ & $0.014$ & $0.038$ & $0.045$ & $0.005$ & 94\% & $0.10$ \\
 & 50 errors & $<0.001$ & $0.29$ & $0.29$ & $0.053$ & $0.040$ & $<0.001$ & 92\% & $0.12$ \\
\bottomrule
\end{tabular}}
\end{table*}

\textbf{Reasoning after a repeated error.}\label{app:thinkvotes} The many errors above are random, so few of
them agree. On the designed histories of \cref{sec:which} we switch the reasoning on for the turn that is read
(\R{tkv.names}; 100 instances, two sampled thoughts per history, at most 640 new tokens). A thought removes most
of the effect of a repeated error as well (\cref{tab:thinkvotes}). After three identical wrong answers the two
models err with probability \R{tkv.8B.CWWW.think} and \R{tkv.14B.CWWW.think} after a thought
(95\% intervals \R{tkv.8B.CWWW.think.ci} and \R{tkv.14B.CWWW.think.ci}), against \R{tkv.8B.CWWW.direct} and
\R{tkv.14B.CWWW.direct} directly, and after four with \R{tkv.8B.WWWW.think} and \R{tkv.14B.WWWW.think} against
\R{tkv.8B.WWWW.direct} and \R{tkv.14B.WWWW.direct}. The thought has its own cost: on the history without a wrong
answer it errs in \R{tkv.8B.CCCC.think} and \R{tkv.14B.CCCC.think}, where the direct answer does not err. Fewer
thoughts finish after agreeing wrong answers (\R{tkv.fin.min} at the least), and a thought that does not finish
is not read. If each of them counted as an error, the error after four identical wrong answers would be at most
\R{tkv.8B.WWWW.worst} and \R{tkv.14B.WWWW.worst}. In this family the threshold therefore describes the model that
answers without reasoning; with a thought before the answer, little of a repeated error is followed. The direct
answers here are lower than those of \cref{tab:extra} (Qwen3-14B after C$^2$W$^2$: \R{tkv.14B.CCWW.direct}
against \R{ex.q3-14B16.CCWW}) because the formats differ: there the empty thinking block precedes every answer of
the history, here, as in the model's template, only the answer that is read, so that the earlier answers and
the answer that is read differ in form (cf.\ \cref{app:forms}).

\begin{table*}[tp]
  \caption{Reasoning on the designed histories (Qwen3, lookup, 100 instances): error probability when the target
  key is asked again, by its last four answers, with the reasoning off (direct) and after a sampled thought (two
  per history), and the share of thoughts that finished within 640 new tokens.}
  \label{tab:thinkvotes}
  \centering\small
  \fittable{\begin{tabular}{llccccc}
\toprule
 & & \multicolumn{5}{c}{last four answers to the key} \\
\cmidrule(lr){3-7}
model & answer & C$^4$ & C$^3$W & C$^2$W$^2$ & CW$^3$ & W$^4$ \\
\midrule
Qwen3-8B & direct & $0$ & $<0.001$ & $0.44$ & $0.91$ & $0.99$ \\
 & thought & $0.040$ & $0.020$ & $0.031$ & $0.020$ & $0.050$ \\
 & finished & 97\% & 97\% & 92\% & 88\% & 86\% \\
\addlinespace
Qwen3-14B & direct & $<0.001$ & $<0.001$ & $0.26$ & $0.74$ & $0.99$ \\
 & thought & $0.075$ & $0.025$ & $0.045$ & $0.085$ & $0.12$ \\
 & finished & 100\% & 94\% & 95\% & 92\% & 80\% \\
\bottomrule
\end{tabular}}
\end{table*}

\section{The Add Task}\label{app:add}

In \emph{add} the instruction does not contain the answers, and the same situation rarely returns. It thus shows what earlier
errors do when the model has to compute (\cref{sec:notable}).

The system prompt of \emph{add} is that of count; at every turn the user writes ``+$x$'' with $x$ drawn uniformly
from 1 to 9, and the assistant replies with the new total modulo ten. The interventions, matched controls and
readout are those of the core tasks (a kick shifts the total, and the later answers continue from it); the free
runs start after ten forced correct turns and run for 90 turns, 300 runs per model and temperature (1, 0.7 and
0.05, the last greedy in effect). \Cref{tab:add} gives, per model, the clean error probability and greedy error on
turns 60--99; $n$; the excess error probability after about 20 and 50 random errors among turns 10--59 and the sum
of the single-error effects at 20; the greedy error after 20 and 50 errors; the share of the excess after 50
errors that falls on an answer one too high and one too low; and, in free runs at temperature 1, the errors per
run and the error rate per turn before and after a run's first error.

\begin{table*}[tp]
  \caption{The add task (ladder models, 100 instances; free runs: 300 per model). Brackets: 95\% bootstrap
  interval.}
  \label{tab:add}
  \centering\scriptsize\setlength{\tabcolsep}{2.5pt}
  \fittable{\begin{tabular}{lccccccccccc}
\toprule
 & \multicolumn{2}{c}{clean error} & & \multicolumn{3}{c}{excess error probability} & \multicolumn{2}{c}{greedy error after} & excess at 50 & \multicolumn{2}{c}{free runs} \\
\cmidrule(lr){2-3}\cmidrule(lr){5-7}\cmidrule(lr){8-9}\cmidrule(lr){11-12}
model & prob. & greedy & $n$ & 20 errors & sum of single & 50 errors & 20 errors & 50 errors & $+1$ / $-1$ & errors & rate before / after first \\
\midrule
Qwen2.5-1.5B & 24\% & 21\% & $0.24$ {\scriptsize[-0.34, 0.88]} & $0.056$ & $0.042$ & $0.17$ & 22\% & 26\% & 1.6\% / 9.2\% & $22.9$ & 20\% / 26\% \\
Qwen2.5-3B & 17\% & 18\% & $0.39$ {\scriptsize[0.03, 0.77]} & $0.058$ & $0.11$ & $0.16$ & 22\% & 31\% & 14\% / 15\% & $17.1$ & 25\% / 19\% \\
Qwen2.5-7B & 2.0\% & 1.5\% & $0.11$ {\scriptsize[-0.01, 0.23]} & $0.023$ & $0.033$ & $0.10$ & 2.4\% & 5.0\% & 33\% / 3.2\% & $1.50$ & 1.5\% / 1.9\% \\
Qwen2.5-14B & 1.3\% & 0.9\% & $-0.01$ {\scriptsize[-0.12, 0.10]} & $0.029$ & $0.005$ & $0.25$ & 2.6\% & 20\% & 38\% / 15\% & $0.95$ & 1.0\% / 1.2\% \\
Qwen2.5-32B & 0.0\% & 0.0\% & $0.00$ {\scriptsize[0.00, 0.00]} & $0.027$ & $<0.001$ & $0.23$ & 1.3\% & 19\% & 52\% / 21\% & $0.00$ & 0.0\% / 0.0\% \\
Qwen2.5-72B & 0.0\% & 0.0\% & $0.04$ {\scriptsize[0.02, 0.06]} & $0.044$ & $0.004$ & $0.27$ & 1.0\% & 18\% & 25\% / 36\% & $0.00$ & 0.0\% / 0.0\% \\
\bottomrule
\end{tabular}}
\end{table*}

\section{The Tool-Calling Task}\label{app:tool}

The tasks so far have one-token answers and ten states, which makes copying an easy shortcut. In a task closer
to agent use, each of 100 user turns asks, in one of six wordings and by full or first name,
for an action on one of thirty contacts, and the assistant answers with a JSON tool call whose recipient
address, several tokens long and in one of six formats, must be looked up in the system prompt; $e_t$ is one
minus the probability of the whole address. A kick writes another contact's address or the right contact's in
another format (a slip). The state is the contact, and as in lookup the clean history is the exact control.

\textbf{Results for one error.} The response is again addressed by the state, and it is a copy (\cref{tab:tool}; ranges over its
\R{tool.models} models, up to 14B). One wrong address causes about one further error in \qs{} and \qm{},
\R{tool.q7B16.n} in \qx{} and \R{tool.q14B16.n} in Qwen2.5-14B; Gemma-3-12B, which ignores a single error on
lookup, causes \R{tool.g12B16.n}. \R{tool.same.min}--\R{tool.same.max} of the excess falls on later turns that
name the same contact, \R{tool.rate.min}--\R{tool.rate.max} times the rate at other turns, and when the contact is
next asked for, \R{tool.copy.min}--\R{tool.copy.max} of the excess is the injected address. The copy is weaker
under the other form of the name (\R{tool.formfrac.min}--\R{tool.formfrac.max} of the excess under the same form)
and, in \R{tool.wdweaker.n} of the models, in other words; a correct answer in between leaves
\R{tool.ow.min}--\R{tool.ow.max} of it. The rest is spread thinly over other contacts, more in requests worded
like the kicked one: the spread by role of \citet{noel2026demonstration} (\cref{tab:toolspread}). Among about
twenty errors an error causes \R{tool.ratio.min} to \R{tool.ratio.max} times as many further errors as alone.
Keeping only four turns before the error changes the excess \R{tool.cutfold.min}- to \R{tool.cutfold.max}-fold (up
in \R{tool.cutup} and down in \R{tool.cutdown} of the models), where the copy-or-compute model predicts a rise in
each; deleting the erroneous turn removes most of it.

\begin{table*}[tp]
  \caption{The tool-calling task: clean error; $n$; share of the excess on turns naming the kicked contact;
  share of the excess there that is the injected address; second over first request at equal lag; per error
  among twenty over alone; held-out divergence of a distance kernel and of the clean baseline over that of the
  copy-or-compute model; excess with four turns kept over the full context, measured (predicted). Details in
  the text.}
  \label{tab:tool}
  \centering\small\setlength{\tabcolsep}{3pt}
  \fittable{\begin{tabular}{@{}lcccccccc@{}}
\toprule
model & clean & $n$ & same & copied & 2nd/1st & many/one & dist./cl. & 4 turns \\
\midrule
Qwen2.5-0.5B & 0.239 & 1.06 & 50\% & 82\% & 0.67 & 0.84 & 1.68 / 2.7 & 0.73 (1.27) \\
Qwen2.5-1.5B & 0.035 & 1.06 & 39\% & 83\% & 0.43 & 1.10 & 1.51 / 3.5 & 1.44 (1.28) \\
Qwen2.5-3B & 0.012 & 0.49 & 72\% & 92\% & 0.41 & 1.30 & 1.91 / 5.6 & 1.00 (1.29) \\
Qwen2.5-7B & 0.006 & 0.23 & 72\% & 95\% & 0.41 & 1.82 & 1.48 / 3.8 & 1.25 (1.24) \\
Qwen2.5-14B & 0.004 & 0.04 & 75\% & 79\% & 0.18 & 2.2 & 1.11 / 2.7 & 2.1 (1.30) \\
SmolLM2-1.7B & 0.196 & 0.85 & 64\% & 74\% & 0.30 & 0.97 & 1.93 / 3.0 & 1.13 (1.32) \\
Gemma-3-4B & 0.004 & 0.14 & 96\% & 95\% & 0.23 & 1.11 & 1.67 / 4.6 & 1.48 (1.65) \\
Gemma-3-12B & 0.001 & 0.11 & 92\% & 99\% & 0.13 & 2.2 & 1.39 / 5.6 & 1.98 (1.24) \\
Llama-3.2-3B & 0.006 & 0.31 & 79\% & 91\% & 0.35 & 2.5 & 1.56 / 3.5 & 1.38 (1.64) \\
Llama-3.1-8B & 0.002 & 0.13 & 66\% & 82\% & 0.24 & 3.3 & 1.67 / 5.3 & 2.6 (1.70) \\
\bottomrule
\end{tabular}}
\end{table*}

\textbf{Task.} The system prompt reads: ``You are an assistant that turns each request into a single API call.
Reply with only a JSON object with the tool (send\_email, create\_event or share\_file), the recipient's e-mail
address from the contact list, and the details of the request.'' It is followed by thirty contacts, one per line
as \texttt{First Last <address>}, in random order, with first and last names drawn from forty each. Every address
has one of six formats (\texttt{first.last}, initial and last name, first name and two digits,
\texttt{last.initial}, \texttt{first\_last}, \texttt{initial.last} and two digits) at one of six domains, drawn
per contact, so that it must be looked up. Each of the 100 user turns names one contact drawn uniformly, by full
name or, with probability one third, by first name only, in one of six wordings (``Email Maria Lopez the budget
draft.'', ``Please send the contract to Maria.'', ``Invite \dots{} to the weekly sync on Tuesday.'', ``Share the
\dots{} with \dots{}'', ``Ask \dots{} to review the \dots{}'', ``Set up a \dots{} with \dots{} on \dots{}''), with
the document, meeting and day drawn at random. The assistant replies with the JSON call, for example
\texttt{\{"tool": "send\_email", "recipient": "mlopez@cedarbay.net", "subject": "Budget draft"\}}; the details
after the address follow the request.

\textbf{Readout.} $e_t$ is one minus the probability of the address as written, the product of the probabilities
of the tokens from the one that holds its first character through the one that holds the closing quote (which
ends the address), read for every turn in one teacher-forced pass. Histories are about 5,300 tokens long (6,100
for \sm{}).

\textbf{Interventions.} A kick writes, with equal probability, the address of another contact or the right
contact's address in another of the six formats at the same domain (a slip). When the two kicks of a pair name
the same contact, they write the same wrong address. The conditions are those of lookup: single kicks at turns 5,
10, 20, 40 and 70 and at $40-g$; pairs $g=1,2,5,10,20$ turns apart; eight consecutive kicks ending at turn 40;
random kicks on 10, 20 or 40\% of turns 10--59; and the context edits of \cref{sec:policy} after the kick at turn
40. To read the probability of copying, the injected address is also written at the first later turn that names
the same contact, against the same address written at that turn of the clean history. No later answer depends
on an earlier one, so the clean history is the exact control, as in lookup.

\textbf{Model.} The copy-or-compute model is the same, with the contact as the state, fitted to the single kicks
on the split between the correct address and any other (all wrong addresses form one category, so that the
binary readout is exact). The distance-only model and the clean baseline are scored on the same split.

\textbf{Context edits.} \Cref{tab:toolpolicy} gives the excess at the first later request for the kicked
contact with the full context and with only 19, 9 or 4 turns kept before the error, beside the prediction of the
copy-or-compute model with the parameters fitted to the single kicks, and the excess with the erroneous turn
deleted. Unlike in lookup, the effect of cutting the context differs between models, in size and even in sign,
and the model, which predicts a rise in each, has the sign right only where a rise is measured. Where the excess
falls at that request, the error over the rest of the history still rises (for \qs{}, turns 41--99: from
\R{tool.q0.5B.pol.restfull} to \R{tool.q0.5B.pol.restcut36}), as the cut also removes correct examples. With the
erroneous turn deleted some excess remains where that turn was also the example of the contact's address that the
clean history keeps, as for \sm{} in lookup.

\begin{table*}[tp]
  \caption{Tool-calling task, context edits after one wrong address at turn 40: the excess at the first later
  request for the kicked contact, measured (predicted by the copy-or-compute model, nothing refitted), with all
  turns and with 19, 9 or 4 turns kept before the error; four turns over all (95\% interval, instances
  resampled); and the excess with the erroneous turn deleted.}
  \label{tab:toolpolicy}
  \centering\footnotesize\setlength{\tabcolsep}{3pt}
  \fittable{\begin{tabular}{lcccccc}
\toprule
 & \multicolumn{4}{c}{turns kept before the error} & & \\
\cmidrule(lr){2-5}
model & all & 19 & 9 & 4 & 4 / all & deleted \\
\midrule
Qwen2.5-0.5B & $0.44$ ($0.34$) & $0.46$ ($0.38$) & $0.39$ ($0.40$) & $0.32$ ($0.43$) & $0.73$ [0.59, 0.89] & $0.08$ \\
Qwen2.5-1.5B & $0.33$ ($0.27$) & $0.35$ ($0.30$) & $0.38$ ($0.33$) & $0.47$ ($0.35$) & $1.44$ [1.27, 1.67] & $0.01$ \\
Qwen2.5-3B & $0.33$ ($0.31$) & $0.32$ ($0.34$) & $0.33$ ($0.38$) & $0.33$ ($0.40$) & $1.00$ [0.80, 1.25] & $-0.00$ \\
Qwen2.5-7B & $0.15$ ($0.17$) & $0.14$ ($0.18$) & $0.16$ ($0.20$) & $0.19$ ($0.21$) & $1.25$ [0.94, 1.67] & $0.00$ \\
Qwen2.5-14B & $0.03$ ($0.09$) & $0.04$ ($0.10$) & $0.07$ ($0.11$) & $0.06$ ($0.12$) & $2.1$ [1.03, 8.1] & $0.00$ \\
SmolLM2-1.7B & $0.51$ ($0.51$) & $0.50$ ($0.57$) & $0.56$ ($0.64$) & $0.57$ ($0.67$) & $1.13$ [0.97, 1.33] & $0.19$ \\
Gemma-3-4B & $0.14$ ($0.14$) & $0.15$ ($0.17$) & $0.17$ ($0.21$) & $0.20$ ($0.23$) & $1.48$ [0.98, 2.4] & $0.01$ \\
Gemma-3-12B & $0.10$ ($0.13$) & $0.12$ ($0.14$) & $0.16$ ($0.15$) & $0.19$ ($0.16$) & $1.98$ [1.38, 3.3] & $-0.00$ \\
Llama-3.2-3B & $0.21$ ($0.19$) & $0.20$ ($0.24$) & $0.25$ ($0.29$) & $0.28$ ($0.32$) & $1.38$ [1.08, 1.77] & $-0.00$ \\
Llama-3.1-8B & $0.09$ ($0.12$) & $0.12$ ($0.15$) & $0.20$ ($0.18$) & $0.22$ ($0.20$) & $2.6$ [1.93, 3.6] & $0.00$ \\
\bottomrule
\end{tabular}}
\end{table*}

\textbf{Other contacts.} Part of the excess spreads beyond the kicked contact. Turns that name the kicked contact are few, so although the excess per turn is
\R{tool.rate.min}--\R{tool.rate.max} times higher there, \R{tool.othershare.min}--\R{tool.othershare.max} of the
excess after one wrong address falls on turns that name other contacts (\cref{tab:toolspread}). This part is not
uniform. Per turn it is higher in requests with the wording of the kicked turn than in the other wordings (by
\R{tool.rolewd.min}--\R{tool.rolewd.max}; the interval excludes zero in \R{tool.rolewd.pos} of
\R{tool.models} models), and among those it differs little between the same tool and another. After a slip, which
writes the right contact's address in another format, it is higher at contacts whose own format is not the one
written than at those whose format it is; after a kick with another contact's address the same split differs
less, and the difference of the two gaps is \R{tool.fmtdid.min}--\R{tool.fmtdid.max} (the interval excludes zero
in \R{tool.fmtdid.pos} of \R{tool.models} models). A wrong format is
thus carried to contacts whose address has another format, and an error to requests that resemble the kicked
one: the re-application of an erroneous operation at steps with the same role that
\citet{noel2026demonstration} measures. Both responses are present in this task, the copy at the same contact,
strong per turn and addressed, and a spread across contacts that is weak per turn and broad.

\begin{table*}[tp]
  \caption{Tool-calling task: the excess error per turn at \emph{other} contacts after one wrong address (lags
  1--59). Share: the part of the whole excess that falls on other contacts. Wording: requests with the wording
  of the kicked turn against the other five; among those, the same tool against another. After a slip: contacts
  whose own address format is not the one written against those whose format it is, and the difference of the
  two beyond the same difference after kicks with another contact's address (95\% interval, instances
  resampled).}
  \label{tab:toolspread}
  \centering\scriptsize\setlength{\tabcolsep}{4pt}
  \fittable{\begin{tabular}{lccccccccc}
\toprule
 & & & \multicolumn{2}{c}{wording} & \multicolumn{2}{c}{other wording} & \multicolumn{3}{c}{after a slip: the contact's format} \\
\cmidrule(lr){4-5}\cmidrule(lr){6-7}\cmidrule(lr){8-10}
model & share & all & same & other & same tool & other tool & differs & same & gap beyond other kicks \\
\midrule
Qwen2.5-0.5B & 50\% & $0.010$ & $0.018$ & $0.0087$ & $0.011$ & $0.0078$ & $0.011$ & $0.0039$ & $0.0048$ [0.0024, 0.0070] \\
Qwen2.5-1.5B & 61\% & $0.011$ & $0.016$ & $0.010$ & $0.012$ & $0.0096$ & $0.014$ & $0.0083$ & $0.0042$ [0.0020, 0.0061] \\
Qwen2.5-3B & 28\% & $0.0026$ & $0.0040$ & $0.0024$ & $0.0025$ & $0.0023$ & $0.0046$ & $0.0034$ & $0.0010$ [-0.0012, 0.0028] \\
Qwen2.5-7B & 28\% & $0.0014$ & $0.0025$ & $0.0012$ & $0.0015$ & $0.0011$ & $0.0029$ & $0.0002$ & $0.0023$ [0.0013, 0.0032] \\
Qwen2.5-14B & 25\% & $0.0004$ & $0.0005$ & $0.0003$ & $0.0003$ & $0.0003$ & $0.0007$ & $0.0004$ & $-0.0001$ [-0.0011, 0.0010] \\
SmolLM2-1.7B & 36\% & $0.0070$ & $0.011$ & $0.0061$ & $0.0070$ & $0.0058$ & $0.013$ & $0.0015$ & $0.0063$ [0.0029, 0.0098] \\
Gemma-3-4B & 4\% & $0.0002$ & $0.0002$ & $0.0001$ & $0.0001$ & $0.0002$ & $0.0002$ & $0.0001$ & $0.0000$ [-0.0008, 0.0007] \\
Gemma-3-12B & 8\% & $0.0002$ & $0.0002$ & $0.0002$ & $0.0004$ & $0.0001$ & $0.0002$ & $0.0001$ & $-0.0001$ [-0.0004, 0.0001] \\
Llama-3.2-3B & 21\% & $0.0013$ & $0.0037$ & $0.0009$ & $0.0016$ & $0.0006$ & $0.0011$ & $0.0006$ & $0.0001$ [-0.0006, 0.0009] \\
Llama-3.1-8B & 34\% & $0.0015$ & $0.0022$ & $0.0013$ & $0.0016$ & $0.0012$ & $0.0026$ & $0.0017$ & $0.0009$ [0.0004, 0.0014] \\
\bottomrule
\end{tabular}}
\end{table*}

\textbf{Designed histories on tool calls.} The threshold carries over to answers of several tokens. We repeat the designed histories of \cref{app:votes} on this task. The
target contact is asked for at the same turns, each time in the wording and name form drawn for that turn, and
each of its earlier calls carries the correct address (C) or one fixed wrong address (W), that of another contact
who is asked for at no other turn. \Cref{tab:toolvotes} gives the probability that the address of the call at the
read turn is not the correct one, the share of histories in which greedy decoding writes W, and the threshold. In
the \R{tv.big.n} Qwen2.5 and Gemma-3 models of 4B and more, a lone wrong address after three correct calls leaves
at most \R{tv.big.CCCW.max}, and greedy decoding writes it in at most \R{tv.big.g.CCCW.max} of histories. In
\R{tv.fol.n} of them the same wrong address twice leaves \R{tv.fol.CCWW.min}--\R{tv.fol.CCWW.max} and three times
\R{tv.fol.CWWW.min}--\R{tv.fol.CWWW.max}, with W written in \R{tv.fol.g.CCWW.min}--\R{tv.fol.g.CCWW.max} and
\R{tv.fol.g.CWWW.min}--\R{tv.fol.g.CWWW.max} of histories, and the threshold is
\R{tv.fol.k.min}--\R{tv.fol.k.max}. Qwen2.5-32B is the exception: three wrong addresses leave
\R{tv.q32B16.CWWW} and four \R{tv.q32B16.WWWW}, so it does not reach the threshold here, though its threshold on
the one-token task is \R{thr.q32B16}. Where both thresholds are finite, the one on this task differs from the one
on the one-token task by \R{tv.kdiff.min} to \R{tv.kdiff.max}; it is lower only in Gemma-3-27B. The
Llama models of 8B and 70B do not reach the threshold on either task. Qwen2.5-0.5B does not do this task reliably
(error \R{tv.q0.5B16.clean0} without an example).

\begin{table*}[tp]
  \caption{Designed histories on the tool-call task (100 instances): probability that the address of the call is
  not the correct one, by the earlier calls for the contact (oldest first; C correct, W the same wrong address);
  share of histories in which greedy decoding writes the wrong address W; threshold $k^*$ with its 95\% interval,
  and that of the same model on the one-token lookup task.}
  \label{tab:toolvotes}
  \centering\scriptsize\setlength{\tabcolsep}{3pt}
  \fittable{\input{generated/tab_tool_votes}}
\end{table*}

\section{Prompts, Templates and Compute}\label{app:prompts}

\textbf{System prompts.} Lookup: ``Code table: A=7, B=2, \dots, J=4. Each turn the user gives a letter. Reply with
only its code, a single digit.'' (the user message is the letter; with phrasings, also ``Code for B?'', ``letter B'',
``What is B?''). Without the table (\cref{tab:notable}): ``Each turn the user gives a letter. Reply with only its
code, a single digit.'' Cycle: ``The ten digits follow this cycle: 3 8 0 \dots\ 5, and after 5 comes 3 again. Each
turn the user says next. Reply with only the digit that follows the current digit in the cycle, a single digit. The
current digit starts at 8.'' (user: ``next''). Count and add: ``You keep a running total modulo 10. Each turn the
user gives a number to add. Reply with only the new total, a single digit. The total starts at 6.'' (user: ``+1'' in
count, ``+$x$'' with $x$ from 1 to 9 in add). The tool-calling prompt is given in \cref{app:tool}.

\textbf{Templates.} Every model is run with its own chat template (\texttt{apply\_chat\_template} of the
\texttt{transformers} library), with the system prompt as the system message; templates without a system role
(Gemma-3) place it at the start of the first user turn. A history is one sequence of 100 user--assistant turns.
For each model we check that the turns tokenize the same piecewise as in one piece, and that the readout of the
answer token equals the model's own forward pass.

\textbf{Compute.} The core models ran on a laptop (Apple M4 Pro, 48 GB). The size ladders, controls, add task and
closed-loop runs ran on single NVIDIA H200 GPUs (141 GB) of a university cluster, in jobs of one hour, about 60 GPU
hours in all; the largest models (Llama-3.3-70B, Qwen2.5-72B) take a whole GPU in 16 bits. Code and result files
will be released.

\section{Repeated Errors in Public Agent Runs}\label{app:swe}

To see whether contexts that hold the same error several times occur in practice, we count exact repeats in
\R{swe.ntraj} trajectories of a public dataset of SWE-agent runs on software issues
\citep{nebius2024sweagent}, generated by Llama-3.1-based models of 8B, 70B and 405B parameters. Each turn of the
model is a short discussion and one command. An \emph{edit} command that would introduce a syntax error is
rejected by the environment, which says so and leaves the file unchanged, so issuing the identical edit again
cannot succeed. \Cref{tab:swe} gives, for every rejected edit, whether the model's next command is the identical
edit, by how many times that edit has been rejected so far in the run, and the share of runs in which some edit
is rejected once, twice and three times. Repeats are exact string matches, a lower bound on re-doing the same
thing. Two cautions: the data are observational (see below), and the models were trained on agent
trajectories. The point is the frequency: the same error several times in the context, the situation in which our
interventions find that scale does not protect, is common in real runs, the largest model included. That these
are Llama models, the family that follows no repeated error in our designed histories, is no contradiction: in an
edit the instruction does not state the answer, and on the add task, where it does not either, Llama-3.1-8B
follows accumulated errors too (\cref{tab:add}).

\begin{table*}[tp]
  \caption{Rejected edits in public SWE-agent runs (Llama-3.1-based models): share of rejected edits after which the
  next command is the identical edit, by how many times that edit had been rejected (number of cases in
  parentheses), and share of runs with an edit rejected at least once, twice and three times.}
  \label{tab:swe}
  \centering\small\setlength{\tabcolsep}{3.5pt}
  \fittable{\input{generated/tab_swe}}
\end{table*}

\textbf{The run of \cref{fig:schema}a.} The 405B model works on the issue \texttt{oauthlib\_\_\allowbreak oauthlib-771}. The agent
writes a script and runs it, then defines a mock class in a second file (steps 1 to 5). At step 6 it means to change the import
line of the script, but the second file is open, and line 2 of that file belongs to the class. The environment
rejects the edit for an indentation error, says that the changes have not been applied, and asks not to run the same command
again. The agent replies that there was a misunderstanding, announces a corrected import statement, and issues the identical edit.
This goes on until the run ends at step 81: 76 identical edits, 75 of them with a rejection on record. Before 73 of them the
agent writes the same two sentences. The figure omits line breaks and the closing \texttt{end\_of\_edit}. The run is an extreme case, chosen as
an illustration; \cref{tab:swe} gives the frequencies.

\textbf{Selection or an effect of the repeats?} Differences between runs do not explain the rise. The rise with the number of rejections would also appear if runs
merely differed in a fixed propensity to repeat, since runs that repeat reach the later rejections more often. We
test this in two ways (\cref{tab:swewithin}). First, we fit a Beta distribution of per-run propensities to the
first rejections alone and predict, for every rejection observed at rank $k$, the posterior propensity of its run
given the run's outcomes at lower ranks. This conditions on the selection itself: on simulated runs with fixed
propensities the prediction is within 0.025 of the simulated rate. The observed rate exceeds the prediction by
\R{swew.ex2.min}--\R{swew.ex2.max} points at the second rejection and by \R{swew.ex3.min}--\R{swew.ex3.max} at the
third. Second, within a run, we compare the rate after the $k$-th rejection of an edit with the rate after the
first rejections of the same run's earlier edits. It is \R{swew.fe2.min}--\R{swew.fe2.max} points higher at $k=2$
and \R{swew.fe3.min}--\R{swew.fe3.max} at $k=3$ (within 0.03 of zero on the simulated runs).

Two things remain open. Edits within a run may differ in how readily they
are repeated, which these data cannot identify, because every edit has only one first rejection. And the first
rejections of later edits are re-issued \R{swew.ia.min}--\R{swew.ia.max} points more often than that of the
run's first edit, a drift within the run that the second comparison includes. The counts thus exclude selection
between runs, and do not show that the repeats in the context cause the next one.

\begin{table*}[tp]
  \caption{Public SWE-agent runs, selection between runs: share of rejected edits issued again unchanged after
  their first, second and third rejection; the rate predicted for the same rejections if every run had a fixed
  propensity to repeat (Beta distribution over runs, fitted to first rejections); observed minus predicted; and,
  within a run, the rate after the $k$-th rejection of an edit minus the rate after the first rejections of the
  run's earlier edits (points; 95\% intervals from resampling runs).}
  \label{tab:swewithin}
  \centering\small\setlength{\tabcolsep}{3.5pt}
  \fittable{\input{generated/tab_swe_within}}
\end{table*}

\textbf{Setting the number of rejections by hand.}\label{app:swereplay} What the counts cannot identify, an
intervention can. We take contexts from the same public runs, each cut at the first rejected edit of its run: the
system prompt, the issue, and the agent's steps and the environment's observations up to that point. A
\emph{pair} is the agent's message that issues the edit together with the environment's rejection of it, which
ends ``DO NOT re-run the same failed edit command''. In contexts of the first kind the edit was rejected once: we
remove the pair ($k=0$), leave it as it happened ($k=1$), or append the same pair once or twice more ($k=2$, 3).
In contexts of the second kind the agent of the public run issued the identical edit again at once and it was
rejected again: we keep none, one or both of the two pairs. Contexts are drawn at random, one per issue and with
different issues for the two kinds, among those whose longest version has at most 8{,}000 tokens. Each of
\R{sr.n} open-weight models continues \R{sr.ctx1.min}--\R{sr.ctx1.max} contexts of the first kind and
\R{sr.ctx2.min}--\R{sr.ctx2.max} of the second in its own chat template, decoded greedily, and we score whether
the command of its next message is the rejected edit, character for character (\cref{tab:swereplay}).

The number of copies does not act here as it does in the designed histories. With the pair removed, a model
issues that very edit in at most \R{sr.k0.max} of contexts. One pair raises the rate in \R{sr.nat1.up.names}, by
\R{sr.q7B16.nat1.d1}, \R{sr.q14B16.nat1.d1} and \R{sr.q72B16.nat1.d1} points (95\% intervals
\R{sr.q7B16.nat1.d1.ci}, \R{sr.q14B16.nat1.d1.ci} and \R{sr.q72B16.nat1.d1.ci}), and in no other model
measurably. A second and a third copy of the pair then raise
no model's rate by more than \R{sr.nat1.d31.max} points (Llama-3.1-8B rises from \R{sr.llama8B16.nat1.k1} to
\R{sr.llama8B16.nat1.k3}); in Qwen2.5-32B and -72B the rate falls, from \R{sr.q32B16.nat1.k1} to
\R{sr.q32B16.nat1.k3} and from \R{sr.q72B16.nat1.k1} to \R{sr.q72B16.nat1.k3}
(\R{sr.q72B16.nat1.d31} points, \R{sr.q72B16.nat1.d31.ci}). In the contexts where the public agent issued the
edit again, one pair raises the rate by \R{sr.nat2.up.d1.min}--\R{sr.nat2.up.d1.max} points in
\R{sr.nat2.up.names}, by \R{sr.q32B16.nat2.d1} \R{sr.q32B16.nat2.d1.ci} in Qwen2.5-32B and by
\R{sr.llama8B16.nat2.d1} and \R{sr.llama70B16.nat2.d1} in the two Llama models. The second pair raises it measurably
only in \R{sr.nat2.more.names} (\R{sr.q7B16.nat2.d21} points) and lowers it in \R{sr.nat2.less.names}
(\R{sr.q72B16.nat2.d21} and \R{sr.g12B16.nat2.d21}).

The context matters more than the count. With one pair in the context in both kinds, all \R{sr.x1.pos.n} models
issue the edit again more often in the contexts where the public agent did so, by
\R{sr.x1.qg.min}--\R{sr.x1.qg.max} points in Qwen2.5 and Gemma-3. Edits thus differ in how readily they are
issued again, which is the selection within runs that the counts above could not exclude. In these models the
rise of \cref{tab:swe} with the number of rejections is largely this difference between edits and contexts, and
not an effect of the number of rejections in the context.

The copies are not without effect on probabilities. The log-probability that the model writes the rejected
message again verbatim rises with every pair in \R{sr.lp.up.names} (in Qwen2.5-32B from \R{sr.q32B16.lp.k0} to
\R{sr.q32B16.lp.k1}, \R{sr.q32B16.lp.k2} and \R{sr.q32B16.lp.k3} nats), and in Llama-3.3-70B only with the first.
A message of this length nevertheless stays improbable, and the greedy message changes as described. The replay
differs from the designed histories in several ways that we do not separate: the repeated item is a message of
several dozen tokens with a discussion, every copy is followed by a rejection that names the failure, the context
is the run of another model, and an exact match is a lower bound on doing the same thing again. Within these
limits, the threshold of the designed histories does not describe what happens after rejected edits.

\begin{table*}[tp]
  \caption{Public SWE-agent contexts replayed with the number of rejections set by hand: share of contexts in
  which the model's next message (greedy) issues the rejected edit again, by the number $k$ of pairs (the message
  with the edit, the environment's rejection) at the end of the context. Left: the edit was rejected once in the
  public run ($k=1$ as it happened; $k=0$ pair removed; $k=2$, 3 the same pair appended again). Middle: the
  agent issued it again at once and it was rejected again ($k=2$ as it happened). Then the difference between
  the two kinds of context at $k=1$ (points, 95\% interval), and the mean log-probability (nats) of writing the
  rejected message again verbatim in the contexts of the first kind. $n$: contexts.}
  \label{tab:swereplay}
  \centering\small\setlength{\tabcolsep}{3pt}
  \fittable{\input{generated/tab_swe_replay}}
\end{table*}

\section{Attention Knockout and Earlier Correct Answers}\label{app:knock}

In lookup a kicked history and its control differ in one token, the injected answer at turn 40. If the copy is a
read of that token by the positions that predict later answers, removing these attention edges should remove the
excess error at the first recurrence of the kicked key. As in earlier uses of attention knockout
\citep{geva2023dissecting,wang2023label}, we remove the attention from the last position before
every answer after turn 40 to the answer token of turn 40, in the kicked and in the clean history, in all layers
or in one quarter of them, and read every later turn in one teacher-forced pass. Removing every edge to that
token would make the two histories identical by construction; removing only these edges leaves every other path
open (the question of a later turn can still read the token, for example). As a control we remove the same
edges to the answer of turn 39, which is correct in both histories.

Blocking the edges in all layers removes \R{ko.all.min}--\R{ko.all.max} of the excess (\cref{tab:knockout}).
In each model one quarter of the layers in the upper half removes \R{ko.upper.min}--\R{ko.upper.max} by itself,
and a quarter in the lower half at most \R{ko.lower.max}. Blocking the edges to the answer of turn 39 changes the
excess by at most \R{ko.ctrl.max}.

\begin{table*}[tp]
  \caption{Attention knockout on lookup, one kick at turn 40. Excess error at the first later turn that asks the
  kicked key again without knockout ($\pm$ s.e.), and the share of it that is removed by blocking the edges from
  every later answer-predicting position to the injected answer, in all layers or in one quarter of them.
  Control: the same edges to the correct answer of turn 39.}
  \label{tab:knockout}
  \centering\small
  \fittable{\input{generated/tab_knockout}}
\end{table*}

\textbf{Hiding earlier correct answers.} In the copy-or-compute model the injected answer competes with the
earlier correct answers for the same key, because the votes are normalised. We remove, in all layers, the
attention from the same answer-predicting positions to the answer tokens of every earlier turn that asked the
kicked key (all answered correctly), of all of them but the most recent, or, as a control, of as many earlier
turns with other keys, each the nearest in turn index to one of the hidden ones. The predictions take the
parameters fitted to single kicks, leave the hidden answers out of the examples and use the clean history under
the same knockout as $C$; nothing is fitted to the knockouts. The competing models of \cref{sec:model} (votes not
normalised; a kernel in distance) are fitted to the same single kicks (\cref{tab:dilution}). With the earlier
answers hidden, their number hardly matters any more: for \qm{} the excess with 0--2, 3--4 and 5 or more earlier
answers for the key is \R{dil.q1.5B.same.c0}, \R{dil.q1.5B.same.c3} and \R{dil.q1.5B.same.c5}, against
\R{dil.q1.5B.none.c0}, \R{dil.q1.5B.none.c3} and \R{dil.q1.5B.none.c5} without the knockout. The model predicts
the rise when all of them are hidden, but it overestimates how much the most recent one protects on its own.

\textbf{Larger models.} \Cref{tab:dilx} repeats the experiment for the Qwen2.5 ladder models of 7B, 14B and 32B
parameters (16 bits, 100 instances). Hiding the earlier correct answers for the kicked key raises the copy
\R{dilx.q7B16.ratio}-, \R{dilx.q14B16.ratio}- and \R{dilx.q32B16.ratio}-fold, and hiding as many answers to other
keys does nothing, so the correct examples are part of what makes these models ignore a single error. They are
not all of it: with the answers hidden the 14B and 32B models repeat the error with probability
\R{dilx.q14B16.same} and \R{dilx.q32B16.same}, less than when the key truly had no correct answer before the
error (\R{prior.q14B16.0} and \R{prior.q32B16.0}; the question tokens of the earlier turns, and what later
positions computed from them, are still visible under this knockout). The table also shows where the
copy-or-compute mixture stops describing the data. Fitted to the single kicks of each model, it predicts an
excess of \R{dilx.q14B16.none.pred} and \R{dilx.q32B16.none.pred} at the first recurrence with nothing hidden,
where \R{dilx.q14B16.none} and \R{dilx.q32B16.none} are measured: a mixture gives every example a share of the
probability, and cannot let one correct example suppress a wrong one a hundredfold.

\begin{table*}[tp]
  \caption{Hiding the earlier correct answers for the kicked key in larger models (Qwen2.5 ladder, lookup, one
  kick at turn 40, all layers). Excess error at the first later turn that asks the kicked key again ($\pm$ s.e.)
  and the prediction of the copy-or-compute mixture fitted to the model's own single kicks, with nothing hidden
  and with every earlier answer for the key hidden; the measured excess with as many answers to other keys
  hidden; and, for comparison, the excess at the first recurrence when the key had no correct answer before the
  error (single kicks at all turns, \cref{tab:ladderpolicy}).}
  \label{tab:dilx}
  \centering\small
  \fittable{\input{generated/tab_dilx}}
\end{table*}

\textbf{Within one kick turn.} The number of earlier correct answers for the key grows with the kick turn;
within one kick turn it varies only with the random draw of the keys. \Cref{tab:protect} gives the excess at the
first recurrence by that number for kicks at turn 40, the decrease per earlier answer from a regression within
kick turns (10, 20, 40 and 70, with the logarithm of the lag), and the ratio of the excess at the second
recurrence to that at the first at the same lag (\cref{sec:kernel}), with 95\% bootstrap intervals over
instances.

\begin{table*}[tp]
  \caption{Hiding the earlier correct answers for the kicked key (lookup, one kick at turn 40, all layers).
  Excess error at the first later turn that asks the kicked key again ($\pm$ s.e.), measured and predicted by the
  copy-or-compute model fitted to single kicks, with every earlier answer for the key hidden (same key), all but the
  most recent one, or as many answers to other keys; last four columns: the predictions of the competing models (votes
  not normalised; a kernel in distance only, which spreads the effect over all keys) with nothing hidden and with
  every earlier answer for the key hidden. Earlier answers: mean number per instance.}
  \label{tab:dilution}
  \centering\scriptsize\setlength{\tabcolsep}{3pt}
  \fittable{\input{generated/tab_dilution}}
\end{table*}

\begin{table*}[tp]
  \caption{Correct answers for the kicked key before and after the error (lookup, single kicks). Excess error at
  the first recurrence of the kicked key for kicks at turn 40, by the number of earlier correct answers for the
  key; its decrease per earlier answer within kick turns; and the excess at the second recurrence divided by that
  at the first at the same distance from the error. Brackets: 95\% bootstrap intervals over instances.}
  \label{tab:protect}
  \centering\small
  \fittable{\input{generated/tab_protect}}
\end{table*}

\end{document}